\documentclass{article}
\usepackage{amsthm}
\newtheorem{proposition}{Proposition}
\newtheorem{corollary}{Corollary}

\usepackage[T1]{fontenc}

\usepackage{microtype}
\usepackage{graphicx}
\usepackage{booktabs}

\usepackage{hyperref}

\usepackage[preprint]{icml2026}

\usepackage{amsmath}
\usepackage{amssymb}
\usepackage{mathtools}
\usepackage{tabularx}
\usepackage{newunicodechar}
\usepackage{xcolor}
\usepackage{longtable}
\usepackage{array}
\usepackage{calc}

\newcommand{\apphead}[2]{\refstepcounter{subsubsection}\label{#1}\textbf{\thesubsubsection\ #2}}
\newcolumntype{Y}[1]{>{\raggedright\arraybackslash\hsize=#1\hsize}X}

\newunicodechar{−}{\textminus}
\newunicodechar{–}{\textendash}
\newunicodechar{—}{\textemdash}
\newunicodechar{§}{\S}
\newunicodechar{×}{\texttimes}
\newunicodechar{±}{\textpm}
\newunicodechar{→}{\ensuremath{\rightarrow}}
\newunicodechar{≥}{\ensuremath{\geq}}
\newunicodechar{≤}{\ensuremath{\leq}}
\newunicodechar{≈}{\ensuremath{\approx}}
\newunicodechar{≲}{\ensuremath{\lesssim}}
\newunicodechar{π}{\ensuremath{\pi}}
\newunicodechar{η}{\ensuremath{\eta}}
\newunicodechar{ρ}{\ensuremath{\rho}}
\newunicodechar{Σ}{\ensuremath{\Sigma}}
\newunicodechar{Δ}{\ensuremath{\Delta}}
\newunicodechar{‘}{`}
\newunicodechar{’}{'}
\newunicodechar{“}{``}
\newunicodechar{”}{''}
\newunicodechar{…}{\ldots{}}

\icmltitlerunning{Diagnose Before You Distill}

\newunicodechar{†}{\ensuremath{\dagger}}
\newunicodechar{‡}{\ensuremath{\ddagger}}
\newunicodechar{α}{\ensuremath{\alpha}}
\newunicodechar{τ}{\ensuremath{\tau}}
\newunicodechar{μ}{\ensuremath{\mu}}
\newunicodechar{λ}{\ensuremath{\lambda}}
\newunicodechar{β}{\ensuremath{\beta}}
\newunicodechar{γ}{\ensuremath{\gamma}}
\newunicodechar{θ}{\ensuremath{\theta}}
\newunicodechar{ω}{\ensuremath{\omega}}
\newunicodechar{‖}{\ensuremath{\|}}
\newunicodechar{·}{\ensuremath{\cdot}}
\newunicodechar{∞}{\ensuremath{\infty}}
\newunicodechar{≠}{\ensuremath{\neq}}
\newunicodechar{∼}{\ensuremath{\sim}}
\newunicodechar{⁻}{\ensuremath{^-}}
\newunicodechar{¹}{\ensuremath{^1}}
\newunicodechar{³}{\ensuremath{^3}}
\newunicodechar{⁴}{\ensuremath{^4}}
\newunicodechar{∝}{\ensuremath{\propto}}
\newunicodechar{≡}{\ensuremath{\equiv}}
\newunicodechar{⇒}{\ensuremath{\Rightarrow}}
\newunicodechar{←}{\ensuremath{\leftarrow}}
\newunicodechar{∑}{\ensuremath{\sum}}
\newunicodechar{χ}{\ensuremath{\chi}}
\newunicodechar{ν}{\ensuremath{\nu}}
\newunicodechar{κ}{\ensuremath{\kappa}}
\newunicodechar{ψ}{\ensuremath{\psi}}
\newunicodechar{φ}{\ensuremath{\phi}}
\newunicodechar{∂}{\ensuremath{\partial}}
\newunicodechar{∇}{\ensuremath{\nabla}}
\newunicodechar{√}{\ensuremath{\surd}}
\newunicodechar{₃}{\ensuremath{_3}}
\newunicodechar{₄}{\ensuremath{_4}}
\newunicodechar{₆}{\ensuremath{_6}}
\newunicodechar{⁵}{\ensuremath{^5}}
\newunicodechar{⁶}{\ensuremath{^6}}
\newunicodechar{⁷}{\ensuremath{^7}}
\newunicodechar{⁸}{\ensuremath{^8}}
\newunicodechar{⁹}{\ensuremath{^9}}
\newunicodechar{⁰}{\ensuremath{^0}}
\newunicodechar{₅}{\ensuremath{_5}}
\newunicodechar{ᵀ}{\ensuremath{^\top}}
\newunicodechar{⊤}{\ensuremath{\top}}
\newunicodechar{∗}{\ensuremath{*}}
\newunicodechar{≫}{\ensuremath{\gg}}
\newunicodechar{≪}{\ensuremath{\ll}}
\newunicodechar{σ}{\ensuremath{\sigma}}
\newunicodechar{ε}{\ensuremath{\varepsilon}}
\newunicodechar{δ}{\ensuremath{\delta}}
\newunicodechar{₀}{\ensuremath{_0}}
\newunicodechar{₁}{\ensuremath{_1}}
\newunicodechar{₂}{\ensuremath{_2}}
\newunicodechar{²}{\ensuremath{^2}}
\newunicodechar{′}{\ensuremath{'}}
\newunicodechar{∅}{\ensuremath{\varnothing}}
\newunicodechar{∈}{\ensuremath{\in}}
\newunicodechar{∉}{\ensuremath{\notin}}
\newunicodechar{∩}{\ensuremath{\cap}}
\newunicodechar{∪}{\ensuremath{\cup}}
\renewcommand{\today}{December 9, 2026}
\begin{document}

\twocolumn[
  \icmltitle{Diagnose Before You Distill: Few-Step World-Action Models Without Training}

\begin{icmlauthorlist}
  \icmlauthor{Zihan Su}{harvard}
\end{icmlauthorlist}

\icmlaffiliation{harvard}{Harvard University, Cambridge, MA, USA}

\icmlcorrespondingauthor{Zihan Su}{zihansu@fas.harvard.edu}

\vspace{0.05in}
\begin{center}
  \normalsize Harvard University
\end{center}

\vskip 0.2in
]

\printAffiliationsAndNotice{}

\begin{abstract}
World-action models (WAMs) use iterative denoising to predict future observations and generate robot actions. Distillation accelerates inference, but how much of the performance lost under step reduction can be recovered without additional training? Across four WAMs on RoboTwin 2.0, two steps per denoiser reduce average task success by at most 2.9 percentage points. On LIBERO, even single-step configurations lose at most 1.4 points. Larger losses emerge at one step on RoboTwin. Through controlled experiments, we identify three failure mechanisms in LingBot-VA and Fast-WAM: video-to-action conditioning mismatch, excessive single-step classifier-free guidance, and velocity miscalibration at the pure-noise endpoint. Training-free corrections recover up to 96\% of the lost performance without additional network evaluations. Corrected LingBot-VA achieves 88.6\% task success in randomized scenes with a $10.3\times$ inference speedup over its released configuration, outperforming the Flash-WAM distilled student by 4.6 percentage points. The same conditioning correction improves the student itself by 4.3 points. Our results motivate diagnosing inference-time failures before distillation and show that correcting these failures can also benefit distilled models.
\end{abstract}

\section{Introduction}

World-action models (WAMs) combine future prediction with robot action generation \citep{lingbotva2026, xwam2026, fastwam2026, motus2025}. The high latency of iterative denoising limits their use in real-time control. Recent work addresses this limitation through step truncation, consistency training, caching, and distillation \citep{flashwam2026, anystep2026, realtimewam2026, oswam2026, directwam2026, efficientwam2026, wamcache2026}.

Existing one-step WAMs largely rely on distillation or additional training \citep{flashwam2026, realtimewam2026, oswam2026, onestepwam2026, directwam2026, dido2026, apm2026}. However, the performance loss from direct step reduction varies substantially across studies. When reducing Fast-WAM from ten action steps to two on RoboTwin, WAM-Cache \citep{wamcache2026} and AnyStep-WAM \citep{anystep2026} report drops of 1.4 and 7.7 percentage points, respectively, while our paired evaluation finds a drop of 1.8 points. Poor performance under direct step reduction therefore does not establish the need for additional training: the loss may come from correctable failures in the inference process rather than from an intrinsic limit of few-step sampling.

\begin{figure*}[t]
    \centering
    \includegraphics[width=\textwidth]{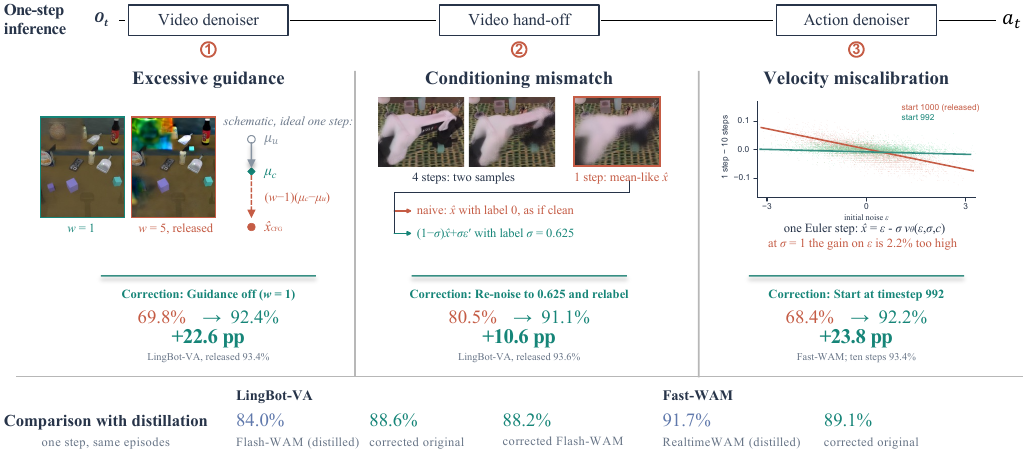}
    \caption{\textbf{Diagnose before you distill.}
Top: three single-step failure mechanisms in a sequential
video-action WAM, together with their training-free
corrections. Fast-WAM generates no video at inference
and exhibits only the third mechanism.
Middle: task success before and after correction in the
controlled mechanistic experiments: excessive guidance
in LingBot-VA (500 clean-scene episodes), video-to-action
conditioning mismatch in LingBot-VA (999 randomized-scene
episodes), and velocity miscalibration in Fast-WAM
(500 clean-scene episodes).
Bottom: comparison with distilled students across the
48 evaluated tasks, pooled across experimental batches
(2,399 randomized-scene episodes for LingBot-VA and
2,400 clean-scene episodes for Fast-WAM).}
    \label{fig:1}
\end{figure*}

We conduct paired closed-loop evaluations on RoboTwin 2.0 \citep{robotwin2025} and LIBERO \citep{libero2023}, and use theoretical analysis and controlled interventions to identify and correct failure mechanisms without additional training. We present three main findings, with key results illustrated in Figure~\ref{fig:1}.

First, two steps per denoiser preserve most of the original performance. Across four WAMs on RoboTwin 2.0 tasks, average task success drops by at most 2.9 percentage points. On LIBERO, even single-step configurations lose at most 1.4 points. Larger losses emerge at one step on RoboTwin, motivating further analysis of single-step failures.

Second, we identify three failure mechanisms in LingBot-VA and Fast-WAM. In LingBot-VA, single-step video predictions are passed to the action denoiser as clean inputs, creating a conditioning mismatch that can be corrected by re-noising and relabelling. Excessive classifier-free guidance at a single video step further reduces task success. In both models, velocity miscalibration at the pure-noise endpoint leaves residual noise in single-step actions, which can be reduced by adjusting the starting timestep. These training-free corrections recover up to 96\% of the performance loss without additional network evaluations.

Third, inference-time corrections can reduce the need for additional training and improve distilled models. Corrected LingBot-VA achieves a $10.3\times$ inference speedup over its released configuration and outperforms Flash-WAM by 4.6 percentage points in randomized scenes. Applying the same conditioning correction to Flash-WAM further improves its success rate by 4.3 points. Distillation still provides additional gains in Fast-WAM.

\section{Related Work}

\textbf{Efficient world-action models.}
Recent work accelerates WAM inference through distillation and consistency training \citep{flashwam2026, realtimewam2026, oswam2026, onestepwam2026, directwam2026, dido2026, apm2026}, adaptive denoising budgets \citep{anystep2026}, and caching \citep{wamcache2026}; other work retrains smaller models \citep{lightwam2026, efficientwam2026}. These methods improve inference efficiency, but the performance loss under direct step reduction does not necessarily establish the need for additional training.

\textbf{Few-step inference.}
Previous studies show that few denoising steps can preserve task performance in diffusion and flow-matching robot policies \citep{pan2025much, whenonestep2026, reflex2026}. Concurrent work, CliffStop \citep{cliffstop2026}, selects denoising budgets and schedules through offline replay, similarly finding that WAMs retain most of their performance with few denoising steps. While these studies primarily examine how far inference can be accelerated, we investigate why performance degrades at one step and how much of this degradation can be recovered through inference-time corrections.

\textbf{Noise-conditioned generation.}
Cascaded diffusion and Diffusion Forcing condition generation on noise-augmented inputs with corresponding noise labels \citep{ho2022cascaded, chen2024diffusionforcing}. The LingBot-VA paper stops video denoising part way, so that the action denoiser reads a partially denoised video; its released code runs the video to the end and passes it labelled clean \citep{lingbotva2026}. Other studies change how far the video is denoised at inference \citep{fasterwam2026, dit4dit2026, dido2026, deva2026, sants2026, temporalratio2026, mimicvideo2025, hilowam2026}; this changes the conditioning input and its noise label together, making their individual effects difficult to distinguish (Table H5, Appendix~\ref{app:L}). We isolate these effects through controlled interventions and identify a conditioning mismatch in single-step video denoising.

\textbf{Guidance and noise calibration.}
Prior work in image generation shows that classifier-free guidance at high noise levels can degrade sample quality \citep{kynkaanniemi2024guidance}, and that adjusting timesteps or predicted noise can reduce discrepancies between training and inference \citep{li2024timeshift, ning2024epsilon}. OSWAM trains its one-step action to start from a mix of a coarse action estimate and noise at level 0.5 \citep{oswam2026}. Rather than introducing new sampling principles, we identify their specific effects on closed-loop robot performance and quantify the performance recoverable without additional training (further related work: Appendix~\ref{app:U.3}).

\section{Experimental Setup}

\paragraph{Models.}
We study four WAMs with different inference architectures.
LingBot-VA \citep{lingbotva2026} denoises video and actions sequentially, using generated video latents to condition action generation.
Motus \citep{motus2025} jointly denoises video and actions.
X-WAM \citep{xwam2026} does not decode video latents at inference time, while Fast-WAM \citep{fastwam2026} bypasses future video generation entirely.
On RoboTwin, LingBot-VA uses 25 video steps and 50 action steps by default, Motus uses 10 joint steps, and X-WAM and Fast-WAM use 10 action steps.
We additionally examine OpenWAM-$\alpha$, LD4WAM, and EasyWAM \citep{openwam2026, ld4wam2026, easywam2026} to assess the applicability of our findings across models.
\paragraph{Benchmarks.}
We evaluate on RoboTwin 2.0 \citep{robotwin2025} and LIBERO \citep{libero2023}.
On RoboTwin, we conduct controlled experiments on 20
randomly selected tasks with 50 fixed scene--instruction
pairs per task under both clean and randomized settings.
We extend the main comparisons to 28 additional tasks,
covering 48 of the benchmark's 50 tasks in total (Appendix~\ref{app:X}).
On LIBERO, we evaluate Fast-WAM across all four task suites with 1,000 episodes per setting, and LingBot-VA on LIBERO-Long with 500 episodes per setting.
\paragraph{Evaluation protocol.}
We compare inference configurations on the same tasks, scene seeds, and instructions.
We report paired differences in task success with 95\% confidence intervals for paired proportions \citep{newcombe1998paired}.
Statistical tests use a significance level of 0.05 with Holm correction within each comparison family.
Decision rules were specified before the corresponding experiments. Results without prespecified decision rules are marked with $\ddagger$ and treated as descriptive.
Inference latency is measured as server inference time per second of executed robot motion.
Experiments are conducted on NVIDIA A100 and H200 GPUs without compilation (one earlier ten-task experiment in Appendix~\ref{app:I} also used H100).
Detailed evaluation protocols and statistical tests are provided in Appendix~\ref{app:A}.

\section{Performance of Few-Step Inference}

Across four WAMs on RoboTwin 2.0, reducing inference to two steps per denoiser incurs limited average performance degradation (Table~\ref{tab:1}). Fast-WAM, X-WAM, and LingBot-VA lose at most 2.3 percentage points across clean and randomized scenes, while Motus loses at most 2.9 points. The paired 95\% confidence intervals exclude a loss of 5 points in all eight pooled comparisons; seven of them also exclude zero, so a small loss remains. All eight prespecified non-inferiority comparisons in the
extended evaluation also meet the 5-point margin. Performance degradation varies across tasks, with larger losses observed on some difficult tasks (Appendix~\ref{app:X}). Thus, substantial step reduction is possible with limited average performance loss and without additional training.

On LIBERO, all tested reduced-step configurations lose at most 1.4 percentage points relative to their released configurations (Table~\ref{tab:1}b). Reducing from two steps to one causes little further degradation. However, two-step Fast-WAM does not meet the prespecified non-inferiority criterion of 2 percentage points. In contrast to RoboTwin, we observe no substantial single-step failures on LIBERO. We therefore focus our subsequent mechanistic analysis on RoboTwin.

\begin{table}[t]
\caption{Performance under step reduction: paired differences in task success against the released configuration, in percentage points with 95\% intervals. (a) RoboTwin 2.0, two steps per denoiser, on 48 tasks pooled across batches‡ (1,900 to 2,400 paired episodes per cell; each task set with its prespecified tests: Table C6): Fast-WAM and X-WAM go from ten action steps to two, Motus from ten joint steps to two, and LingBot-VA from 25 guided video steps and 50 action steps to two unguided video steps and two action steps. (b) LIBERO: Fast-WAM with two and one action steps (four suites, 1,000 paired episodes); LingBot-VA with two and one unguided video steps and two action steps (LIBERO-Long, 500). All settings: Table C2 and Figure I1.}
\label{tab:1}
\vskip 0.05in
\footnotesize
\centering
\begin{tabular}{@{}l@{\hspace{1.6em}}r@{\hspace{0.35em}}r@{,\hspace{0.3em}}l@{\hspace{1.8em}}r@{\hspace{0.35em}}r@{,\hspace{0.3em}}l@{\hspace{0.5em}}}
\toprule
\textit{(a) RoboTwin 2.0} & \multicolumn{3}{c}{Clean} & \multicolumn{3}{c}{Randomized} \\
\cmidrule(lr){2-4}\cmidrule(l){5-7}
Fast-WAM   & −1.8 & [−3.0 & −0.7] & −2.2 & [−3.5 & −1.0] \\
X-WAM      & −2.1 & [−3.5 & −0.8] & −2.3 & [−3.8 & −0.9] \\
LingBot-VA & +0.2 & [−1.3 & +1.7] & −2.0 & [−3.4 & −0.6] \\
Motus      & −2.9 & [−4.4 & −1.5] & −2.4 & [−3.9 & −1.0] \\
\midrule
\textit{(b) LIBERO} & \multicolumn{3}{c}{Two steps} & \multicolumn{3}{c}{One step} \\
\cmidrule(lr){2-4}\cmidrule(l){5-7}
Fast-WAM   & −1.2 & [−2.4 & −0.2] & −1.4 & [−2.7 & −0.2]\rlap{‡} \\
LingBot-VA & −0.6 & [−2.7 & +1.5] & +0.2 & [−1.7 & +2.2] \\
\bottomrule
\end{tabular}
\end{table}

Most latency savings are achieved with two steps per denoiser. On RoboTwin, reducing Fast-WAM from ten action steps to two decreases inference time from 0.376 to 0.131 seconds per second of robot motion, while one step takes 0.098 seconds: two steps capture 88\% of the latency reduction achieved by one step. LingBot-VA goes from 2.10 to 0.224 seconds with two steps per denoiser, against 0.203 seconds with one video step and two action steps, which is 99\% of that reduction. Further step reduction therefore offers limited additional latency savings but can incur substantial performance losses.

\section{Diagnosing One-Step Failures}

While two steps per denoiser preserve most of the original performance, a single step can substantially reduce task success on RoboTwin. A single video step lowers LingBot-VA's task success from 93.6\% to 80.5\% in randomized scenes, and a single action step lowers it by 26.0 percentage points in LingBot-VA and 25.0 points in Fast-WAM in clean scenes. Through controlled interventions, we identify three failure mechanisms in these models and derive corresponding training-free corrections.

\subsection{Video-to-Action Conditioning Mismatch}

We first investigate the effect of reducing video denoising steps in LingBot-VA. In randomized scenes, reducing inference to one video step and two action steps decreases task success from 93.6\% to 80.5\%. To locate the source of this loss, we progressively modify the released configuration. Reducing video steps from 25 to 4 and action steps from 50 to 2 costs only 1.5 percentage points. Disabling classifier-free guidance increases success by 0.6 points, while further reducing video steps from 4 to 1, with action steps fixed at 2, costs 12.2 points. The same reduction costs only 1--4 points in clean scenes.

We then investigate whether this loss arises from poorer video predictions. At fixed observation states, the difference between one-step and four-step video predictions, relative to the variability among four-step predictions, does not increase in randomized scenes compared with clean scenes. However, replacing four-step video predictions with one-step predictions changes predicted arm positions 1.23 times as much in randomized scenes as in clean scenes, while changing the initial noise does not produce larger changes. This suggests that increased sensitivity to single-step video predictions contributes to the performance loss.

To understand this sensitivity, we examine how the action denoiser receives video predictions. During training, LingBot-VA conditions action generation on either clean video latents or noise-augmented latents labelled with their corresponding noise levels \citep{lingbotva2026}. During inference, however, the released implementation labels fully denoised video outputs as clean, even when generated in a single step. Proposition~\ref{prop:one_step} characterizes the output of one-step flow matching \citep{lipman2023flow}, while Corollary~\ref{cor:two_step} describes the intermediate state in two-step denoising.

\begin{proposition}[One-step flow matching]
\label{prop:one_step}
Let a conditional flow-matching model be trained on
\[
x_\sigma = (1-\sigma)x_0 + \sigma\epsilon,
\qquad \epsilon \sim \mathcal{N}(0,I),
\]
to predict the velocity $v=\epsilon-x_0$, where $\epsilon$ is independent of $(x_0,c)$ and $c$ denotes the conditioning information.
Consider the ideal conditional velocity field
\[
v^*(x,\sigma,c)
=
\mathbb{E}[\epsilon-x_0\mid x_\sigma=x,c].
\]
A single Euler step from $\sigma=1$ to $\sigma=0$ using $v^*$ yields
\[
\hat{x}=\mathbb{E}[x_0\mid c],
\]
independently of the initial noise $\epsilon$.
\end{proposition}

\begin{corollary}[Intermediate state in two-step denoising]
\label{cor:two_step}
Under the assumptions of Proposition~\ref{prop:one_step}, consider two Euler steps through an intermediate noise level $\tau\in(0,1)$.
The first step yields
\[
x_\tau=(1-\tau)\hat{x}+\tau\epsilon,
\]
where $\hat{x}=\mathbb{E}[x_0\mid c]$.
Thus, the second step receives the conditional mean mixed with noise at level $\tau$, together with the corresponding noise label.
\end{corollary}

Proofs are provided in Appendix~\ref{app:B}.

LingBot-VA approximately exhibits the properties predicted by Proposition~\ref{prop:one_step}.
Across different initial noises, the variance of one-step video predictions is only 6--11\% of that of four-step predictions.
Moreover, their squared distance from the mean of four-step predictions is 0.29 times the variance of four-step predictions.
These results suggest that a single video step produces an estimate closer to the conditional mean than an individual sample.
However, the released implementation passes this estimate to the action denoiser with a clean noise label ($\sigma_c=0$), creating a mismatch between the conditioning input and its label.

\begin{figure*}[t]
\centering
\includegraphics[width=0.90\textwidth]{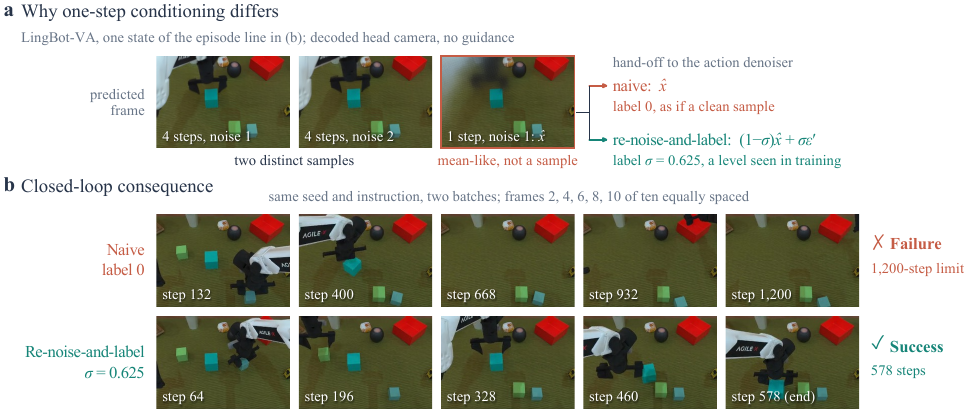}
\caption{Video-to-action conditioning in LingBot-VA with one video step. Top: the released code passes the one-step estimate to the action denoiser with noise label 0; re-noise-and-label mixes it with fresh noise and labels it with the added level. Bottom: one randomized episode under both (same seed and instruction, ``Grab large block, medium block, small block, and arrange them in size order at the center''; head camera; every second of ten equally spaced frames, cropped in height), picked by a rule fixed in advance.}
\label{fig:2}
\end{figure*}

Motivated by Corollary~\ref{cor:two_step}, we propose re-noise-and-label to correct this conditioning mismatch. Instead of passing the one-step video estimate $\hat{x}$ as clean, we construct
\[
\tilde{x}=(1-\sigma)\hat{x}+\sigma\epsilon',
\qquad \epsilon'\sim\mathcal{N}(0,I),
\]
using fresh independent noise, and pass $\tilde{x}$ to the action denoiser with noise label $\sigma$ (Figure~\ref{fig:2}). We set $\sigma=0.625$, the median of the noise augmentation levels used in training, before any re-noising experiments in randomized scenes (Appendix~\ref{app:K.3}). This correction requires neither additional training nor additional network evaluations.

\begin{table*}[t]
\caption{Re-noise-and-label in LingBot-VA with one unguided video step and two action steps. (a) Task success on the same episodes with the released configuration, one video step, one video step with re-noise-and-label (corrected) and two video steps (batches of the settings: Appendix~\ref{app:A}). Brackets: 95\% Newcombe intervals; intervals that also resample tasks are in Appendix~\ref{app:A.1}. Last row, ‡: ``not worse by 5 points'' is prespecified; that the released configuration is better is descriptive (Appendix~\ref{app:K.7}). (b) Re-noising and relabelling varied independently on 999 randomized paired episodes of one batch (Appendix~\ref{app:K.10}).}
\label{tab:2}
\vskip 0.05in
\footnotesize
\centering
\begin{tabular}{@{}l@{\hspace{0.7em}}l@{\hspace{0.6em}}r@{\hspace{1.2em}}r@{\hspace{0.9em}}r@{\hspace{0.9em}}r@{\hspace{0.9em}}r@{\hspace{2.9em}}r@{\hspace{0.35em}}r@{,\hspace{0.3em}}l@{\hspace{1.4em}}r@{\hspace{0.35em}}r@{,\hspace{0.3em}}l@{\hspace{0.5em}}}
\toprule
 & & & \multicolumn{4}{c}{Task success (\%)} & \multicolumn{6}{c}{Difference (pp)} \\
\cmidrule(lr){4-7}\cmidrule(l){8-13}
\textit{(a)} Scenes & Tasks & Pairs & Released & One step & \textbf{Corrected} & Two steps & \multicolumn{3}{c}{Corrected − one step} & \multicolumn{3}{c}{Corrected − released} \\
\midrule
Randomized & 20 & 999   & 93.6 & 80.5 & \textbf{91.1} & 92.2 & +10.6 & [+7.9 & +13.3] & −2.5 & [−4.7 & −0.3] \\
Clean      & 20 & 1,000 & 93.5 & 92.3 & \textbf{92.9} & 93.4\rlap{\,{\scriptsize(500)}} & +0.6 & [−1.3 & +2.5] & −0.6 & [−2.6 & +1.4] \\
\addlinespace[3pt]
Randomized & 28 further & 1,400 & 89.7 & 77.7 & \textbf{86.8} & 87.4 & +9.1 & [+6.9 & +11.2] & −2.9 & [−4.9 & −1.0] \\
Clean      & 18 further & 900   & 98.3 & 96.2 & \textbf{96.4} & 96.9 & +0.2 & [−1.3 & +1.7] & −1.9 & [−3.2 & −0.7]\rlap{‡} \\
\bottomrule
\end{tabular}

\vskip 0.10in
\begin{tabular}{@{}c@{\hspace{1.6em}}c@{\hspace{2.0em}}r@{\hspace{2.2em}}r@{\hspace{0.35em}}r@{,\hspace{0.3em}}l@{}}
\toprule
\textit{(b)} Re-noised to 0.625 & Labelled 0.625 & Success (\%) & \multicolumn{3}{c}{Difference from the first row (pp)} \\
\midrule
--- & --- & 80.9 & \multicolumn{3}{c}{---} \\
$\checkmark$ & --- & 5.4 & −75.5 & [−78.0 & −72.6] \\
--- & $\checkmark$ & 87.6 & +6.7 & [+4.0 & +9.4] \\
$\checkmark$ & $\checkmark$ & \textbf{91.3} & +10.4 & [+7.9 & +13.0] \\
\bottomrule
\end{tabular}
\end{table*}

Re-noise-and-label improves task success from 80.5\% to 91.1\% in randomized scenes (+10.6 points, 95\% CI [7.9, 13.3]), recovering 81\% of the performance loss (Table~\ref{tab:2}). The improvement is reproduced in a separate experimental batch (+10.4 points) and on 28 additional tasks (+9.1 points). To isolate the effects of re-noising and relabelling, we vary them independently (Appendix~\ref{app:K.10}). Relabelling alone improves success from 80.9\% to 87.6\%, while combining both raises it to 91.3\%. In contrast, re-noising without changing the clean label reduces success to 5.4\% (Table~\ref{tab:2}b). These results show that the noise label plays a central role in the conditioning mismatch and that re-noising is beneficial only when accompanied by the appropriate label.

Corollary~\ref{cor:two_step} further suggests that re-noising a one-step estimate should produce a conditioning input similar to the intermediate state of two-step denoising. At $\sigma=0.833$, the two approaches achieve success rates of 92.0\% and 92.1\%, respectively, with statistical equivalence within 3 percentage points (Table D4, Appendix~\ref{app:K.10}). The correction does not simply make the action denoiser ignore the video: replacing the predicted video with that of another episode reduces success from 80.0\% to 16.0\% on the five hardest tasks at $\sigma=0.833$ (Appendix~\ref{app:M}). Its benefit is limited in clean scenes and in other WAMs where single-step video denoising causes little performance loss (Appendix~\ref{app:V.1}). Why randomized scenes amplify the conditioning mismatch remains unclear.

\subsection{Excessive Guidance in Video Denoising}

We further investigate the effect of classifier-free guidance (CFG) \citep{ho2022classifier} on single-step video denoising in LingBot-VA. In clean scenes, applying the released guidance scale of 5 to a single video step reduces task success from 92.4\% to 69.8\%. In contrast, CFG has little observed effect with two or 25 video steps. Reducing the guidance scale from 5 to 2 recovers 22.4 percentage points, suggesting that the performance loss arises from the interaction between strong guidance and single-step denoising.

Following Proposition~\ref{prop:one_step}, a single Euler step with guidance scale $w$ under an ideal velocity field yields
\[
\begin{aligned}
\hat{x}_{\mathrm{CFG}}
={}& \mathbb{E}[x_0\mid c] \\
&+(w-1)\big(
\mathbb{E}[x_0\mid c]
-\mathbb{E}[x_0\mid\varnothing]
\big).
\end{aligned}
\]
CFG extrapolates beyond the conditional mean, with no subsequent denoising steps to correct the prediction. Previous work has shown that guidance at high noise levels can degrade image generation \citep{kynkaanniemi2024guidance}. Consistent with this observation, the change in video predictions induced by CFG is 2.4 times as large with one denoising step as with four steps (Appendix~\ref{app:J}).

Disabling CFG recovers 96\% of the performance loss relative to the released configuration, without additional training. The improvement is reproduced on ten additional tasks, where disabling single-step guidance improves task success by 19.5 percentage points (Appendix~\ref{app:I}). While these results establish the detrimental effect of strong CFG on single-step inference, whether the resulting changes in video predictions directly cause action failures remains unclear.

\subsection{Velocity Miscalibration in Action Denoising}

We now investigate single-step action denoising in Fast-WAM and LingBot-VA. In clean scenes, reducing action denoising to one step decreases task success by 25.0 and 26.0 percentage points, respectively. According to Proposition~\ref{prop:one_step}, an ideal single-step prediction is independent of its initial noise. However, single-step actions in both models retain a component of this noise.

At fixed observation states, we analyze action predictions across repeated initial noise samples. In Fast-WAM, the single-step output is well approximated by
\[
\hat{x}(\epsilon)
\approx
\bar{x}_{\mathrm{multi}}+b+A\epsilon,
\]
where $\bar{x}_{\mathrm{multi}}$ approximates the conditional mean using multi-step predictions, $b$ is a systematic offset, and $A\epsilon$ is a linear component of the initial noise. This linear component accounts for 88.5\% of the noise-dependent variation, with $A\approx-0.0218I$. LingBot-VA exhibits a similar coefficient of $-0.0148$, which decreases in magnitude to $-0.0004$ with two action steps. Since the initial noise is independent across action timesteps, this residual noise introduces jitter into the executed trajectory (Appendix~\ref{app:H.3}).

To quantify the effect of residual noise, we conduct two complementary interventions in Fast-WAM on the same 500 episodes. Adding the identified noise component to ten-step actions reduces task success from 93.4\% to 79.6\%, while removing it from single-step actions improves success from 68.4\% to 85.0\%. Under our predefined analysis, residual noise accounts for 65\% of the single-step performance loss (95\% CI [58\%, 74\%]). Simply setting the initial noise to zero is less effective, yielding success rates of 73.8\% in Fast-WAM and 37.3\% in LingBot-VA (Appendix~\ref{app:H}).

To understand the origin of residual noise, consider a single Euler update starting from $x=\epsilon$:
\[
\hat{x}=\epsilon-\sigma v_\theta(\epsilon,\sigma,c).
\]
The initial noise is cancelled when the velocity gain on the noise component equals $1/\sigma$. At the pure-noise endpoint ($\sigma=1$), this gain exceeds its ideal value by 2.2\% in Fast-WAM and 1.5\% in LingBot-VA. Both models assign zero training loss weight to this endpoint. At nearby timesteps with nonzero training weights, the residual noise is substantially reduced. In Fast-WAM, only 4--5\% of the original noise component remains at the tested timesteps from 992 down to 928, while in LingBot-VA, 4\% remains at timestep 950 (Appendix~\ref{app:H.1}).

These observations motivate two training-free corrections. The first directly cancels the estimated residual noise:
\[
\hat{x}_{\mathrm{corrected}}=\hat{x}-A\epsilon.
\]
The second adjusts the starting timestep to a nearby, better-calibrated level. In Fast-WAM, we start at timestep 992 while retaining the original noise input. In LingBot-VA, we start at $\sigma=0.95$ with input $0.95\epsilon$. Unlike noise cancellation, adjusting the starting timestep also reduces the systematic offset in Fast-WAM, from 0.0199 to approximately 0.007 in normalized units. Neither correction requires additional training or network evaluations.

\begin{figure*}[t]
\centering
\includegraphics[width=\textwidth]{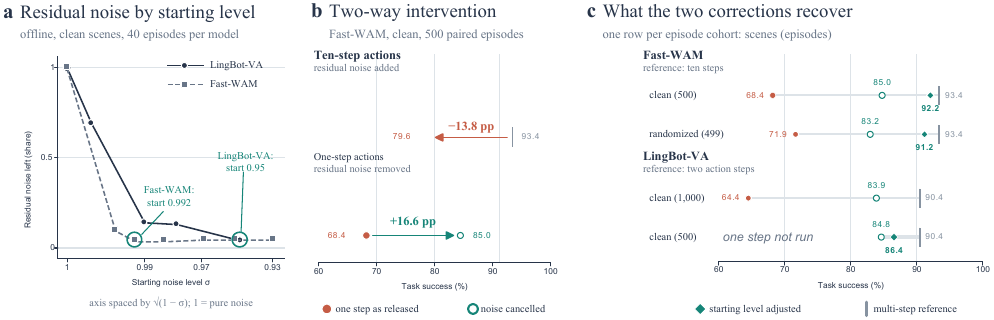}
\caption{Residual noise in single-step actions. (a) Share of the residual noise left, by the noise level at which the single action step starts (offline, clean scenes; Appendix~\ref{app:H.1}); circles mark the starting levels used in closed loop. (b) Two-way intervention in Fast-WAM on the same 500 clean-scene episodes: the one-step noise added to ten-step actions, and removed from one-step actions, with the paired differences (intervals: Table F6). (c) Task success with one action step as released, with the noise cancelled and with the starting level adjusted, against the multi-step reference (ten action steps in Fast-WAM, two in LingBot-VA, which runs one unguided video step in every setting and is shown separately on its 1,000 and its 500 episodes). Paired differences with intervals: Table F2; all success rates: Table F1.}
\label{fig:3}
\end{figure*}

Adjusting the starting timestep recovers 95\% and 90\% of the single-step performance loss in Fast-WAM on clean and randomized scenes, respectively, compared with 66\% and 52\% for noise cancellation in the corresponding smaller evaluation batches (Figure~\ref{fig:3}c; Table F1, Appendix~\ref{app:H}). On 28 additional tasks, adjusting the starting timestep improves single-step success by 16.6 percentage points in both clean and randomized scenes. Across all 48 evaluated tasks, the adjusted single-step configuration remains 3.2 points below the ten-step reference in both settings, with larger remaining gaps on difficult tasks (Appendix~\ref{app:X}). In LingBot-VA, noise cancellation recovers 19.5 of the 26.0 lost points in clean scenes. Adjusting the starting timestep improves success by a further 6.0 points over noise cancellation in randomized scenes with re-noise-and-label. However, the adjusted single-step configuration remains 4.0 and 5.4 points below two-step actions in clean and randomized scenes, respectively.

Although the offline calibration results are consistent with insufficient training supervision at the pure-noise endpoint, we do not establish a causal relationship between endpoint loss weighting and velocity miscalibration. Moreover, timesteps with similar training weights can exhibit different calibration properties across models (Appendix~\ref{app:H.1}).

\section{Comparison with Distilled and Retrained Models}

Having identified and corrected several failure mechanisms in few-step inference, we examine how training-free configurations compare with distilled and retrained WAMs. We select models based on predefined criteria, including publicly available code and checkpoints and comparable denoising budgets. All models are evaluated using their strongest released inference configurations (Appendix~\ref{app:O}).

\begin{figure}[t]
\centering
\includegraphics[width=\columnwidth]{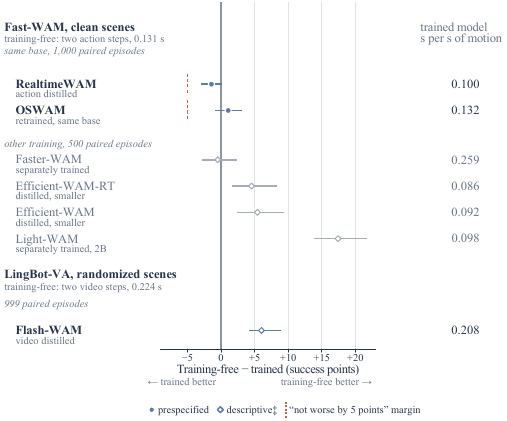}
\caption{Two training-free steps against distilled and retrained WAMs, each run from its authors' released weights on the same episodes: training-free minus trained task success with paired 95\% intervals. Filled markers: prespecified comparisons, ``not worse by 5 points'' (dashed line); hollow markers: descriptive‡. Upper rows: Fast-WAM's two action steps in clean scenes (0.131 s of inference per second of executed robot motion; RealtimeWAM and OSWAM on 1,000 paired episodes, the next four on 500). Last row: LingBot-VA's two video steps in randomized scenes (0.224 s; 999). Right: inference time of the trained model. Comparisons with separately trained or smaller models are between models, not methods (Appendix~\ref{app:O}).}
\label{fig:4}
\end{figure}

\begin{table}[t]
\caption{One step with a training-free correction against the distilled student of the same model on the same episodes, on 48 tasks pooled across batches‡. Difference: correction minus student, in percentage points with paired 95\% intervals; in the last row, corrected student minus corrected original. Each task set separately: Table C6. The Flash-WAM student in clean scenes: Appendix~\ref{app:O}.}
\label{tab:4}
\vskip 0.05in
\footnotesize
\centering
\setlength{\tabcolsep}{0pt}%
\begin{tabular*}{\columnwidth}{@{}l@{\extracolsep{\fill}}r@{\extracolsep{\fill}}r@{\extracolsep{\fill}}r@{\extracolsep{0pt}\hspace{0.25em}}r@{,\hspace{0.2em}}l@{\hspace{0.5em}}}
\toprule
One-step setting & Success & Time & \multicolumn{3}{c}{Difference} \\
 & (\%) & (s) & \multicolumn{3}{c}{(pp)} \\
\midrule
\multicolumn{6}{@{}l}{\rule{0pt}{2.6ex}\textit{Fast-WAM, clean scenes, 2,400 paired episodes}} \\
Starting level adjusted (992) & 89.1 & 0.098 & \multicolumn{3}{c}{} \\
RealtimeWAM student & 91.7 & 0.100 & \textbf{−2.5} & [−3.8 & −1.3] \\
\addlinespace[3pt]
\multicolumn{6}{@{}l}{\rule{0pt}{2.6ex}\textit{LingBot-VA, randomized scenes, 2,399 paired episodes}} \\
Re-noise-and-label & 88.6 & 0.203 & \multicolumn{3}{c}{} \\
Flash-WAM student & 84.0 & 0.208 & \textbf{+4.6} & [+3.1 & +6.2] \\
Student + re-noise-and-label & 88.2 & 0.203 & −0.4 & [−1.8 & +1.0] \\
\bottomrule
\end{tabular*}
\end{table}

\textbf{Two-step inference.}
Fast-WAM with two action steps performs within the predefined non-inferiority margin of 5 percentage points relative to RealtimeWAM and OSWAM (Figure~\ref{fig:4}). RealtimeWAM nevertheless reduces inference time from 0.131 to 0.100 seconds. Compared with four separately trained models, two-step Fast-WAM achieves comparable or higher task success, although the smaller models offer additional speed and parameter savings. In randomized scenes, two-step video denoising in LingBot-VA outperforms the Flash-WAM student by 6.5 percentage points, with inference times of 0.224 and 0.208 seconds, respectively.

\textbf{One-step inference.}
The additional benefit of distillation varies across models. In Fast-WAM, RealtimeWAM achieves 91.7\% task success, compared with 89.1\% for the training-free starting timestep correction, at comparable inference times. RealtimeWAM reports approximately 129 GPU hours of additional training (Appendix~\ref{app:L}). On LIBERO, the corresponding difference is only 0.5 points (95\% CI [$-0.9$, $+1.9$]). In contrast, LingBot-VA with re-noise-and-label achieves 88.6\% success in randomized scenes, outperforming the Flash-WAM student by 4.6 points at comparable inference time.

\textbf{Correcting distilled models.}
We further examine whether distillation resolves the failure mechanisms identified in Section~5. Flash-WAM retains the video-to-action conditioning mismatch: its single-step video predictions are still passed to the action denoiser with a clean noise label. Applying re-noise-and-label without retraining improves its task success from 84.0\% to 88.2\%, an increase of 4.3 points. After correction, the observed performance gap between the student and the original model is small ($-0.4$ points, 95\% CI [$-1.8$, $+1.0$]). This demonstrates that distillation can leave inference-time failure mechanisms unresolved and that training-free corrections can also benefit distilled models.

Two steps per denoiser already capture most of the measured latency savings without additional training. More importantly, in LingBot-VA and Fast-WAM part of the performance loss at one step can be removed by correcting inference-time failures. Distillation should therefore be evaluated against corrected few-step baselines rather than against direct step truncation alone.
\section{Discussion and Limitations}

\textbf{Noise conditioning in few-step inference.}
Two of the identified failure mechanisms highlight the importance of noise conditioning. In video-to-action conditioning mismatch, a single-step video estimate is passed to the action denoiser with a clean noise label. In endpoint velocity miscalibration, action generation starts at a noise level where both Fast-WAM and LingBot-VA receive no direct training supervision. Although these mechanisms are distinct, both can be mitigated by adjusting the noise levels or labels used during inference, and the corresponding corrections can be combined (Table F1). This connection remains an interpretation: we do not vary training, and the input that re-noise-and-label passes to the action denoiser is itself not one seen in training (Appendix~\ref{app:K.3}).

\textbf{Diagnose before distilling.}
Two steps per denoiser preserve most of the original performance on average and capture most of the measured latency savings, although larger performance losses emerge on difficult tasks. More importantly, the single-step performance loss is not entirely an intrinsic limitation of single-step generation. In LingBot-VA and Fast-WAM, a substantial fraction of this loss can be recovered by correcting specific inference-time failures: re-noising and relabelling a single-step video that conditions another denoiser, removing strong guidance from a single step, and starting a single action step at a trained noise level. We therefore recommend diagnosing these failures before introducing additional training, and evaluating distilled models against corrected few-step baselines rather than direct step truncation alone.

\textbf{Unresolved failure mechanisms.}
Our analysis does not explain all single-step failures. X-WAM and Motus lose 6.0 and 5.8 percentage points, respectively, under single-step inference, and we have not identified the underlying causes. It also remains unclear why randomized scenes amplify the video-to-action conditioning mismatch in LingBot-VA, or why other WAMs with similar conditioning mechanisms exhibit little performance degradation (Appendix~\ref{app:S}). Additional experiments, including an open-loop probe on the states visited by the released configuration, suggest that the first inference call contributes to the single-step video loss, but whether it is the main cause is not settled (Appendix~\ref{app:G}). Whether the noise label mainly controls how much the action denoiser relies on the video also remains open \citep{rafc2026}. The extended evaluation also reveals substantial task-level
variation in the effectiveness of inference-time corrections.
In Fast-WAM, endpoint calibration leaves larger residual
performance gaps on difficult tasks, whereas applying
re-noise-and-label to Flash-WAM yields larger observed gains
on the difficult-task subset (Appendix~\ref{app:X}).

\textbf{Limitations.}
All experiments are conducted in simulation, and the identified failure mechanisms are demonstrated primarily on RoboTwin 2.0, as reduced-step inference incurs little performance loss on LIBERO. The conditioning correction is validated mainly within the LingBot-VA model family, including its distilled student; the Motus experiment uses a modified conditioning architecture rather than its released configuration, and on OpenWAM-$\alpha$ and LD4WAM, where a single video step loses nothing, the correction yields no measurable gain and sizeable losses are not excluded (Appendix~\ref{app:V.1}). Our comparison with distilled LingBot-VA models is limited to Flash-WAM. Several comparisons use matched episodes across experimental batches rather than independently replicated runs within the same batch. Moreover, Fast-WAM's starting timestep of 992 differs from the candidate selected by the prespecified offline rule (Appendix~\ref{app:H}). Each configuration is evaluated once per episode using fixed model noise seeds.

\clearpage
\section*{Acknowledgements}
This work was supported by the EU Horizon Europe projects ELIAS (No. 101120237) and ELLIOT (No. 101214398), and by the FIS project GUIDANCE (No. FIS2023-03251). The authors gratefully acknowledge CINECA and the EuroHPC Joint Undertaking for providing access to the Leonardo supercomputer at CINECA, Italy. Most computations in this paper were run on Leonardo; a smaller part was run on the FASRC Cannon cluster supported by the FAS Division of Science Research Computing Group at Harvard University.

\bibliography{references}

\begin{thebibliography}{62}
\providecommand{\natexlab}[1]{#1}
\providecommand{\url}[1]{\texttt{#1}}
\expandafter\ifx\csname urlstyle\endcsname\relax
  \providecommand{\doi}[1]{doi: #1}\else
  \providecommand{\doi}{doi: \begingroup \urlstyle{rm}\Url}\fi

\bibitem[Agarwal et~al.(2021)Agarwal, Schwarzer, Castro, Courville, and
  Bellemare]{agarwal2021precipice}
Agarwal, R., Schwarzer, M., Castro, P.~S., Courville, A., and Bellemare, M.~G.
\newblock Deep reinforcement learning at the edge of the statistical precipice.
\newblock In \emph{Advances in Neural Information Processing Systems}, 2021.

\bibitem[Akbari et~al.(2026)Akbari, Zhang, Akbari, Zhao, Chen, Chen, Zhang,
  Yuan, and Wang]{flashwam2026}
Akbari, A., Zhang, C., Akbari, A., Zhao, L., Chen, Y., Chen, W., Zhang, X.,
  Yuan, G., and Wang, Y.
\newblock {Flash-WAM}: Modality-aware distillation for world action models.
\newblock \emph{arXiv preprint arXiv:2606.05254}, 2026.

\bibitem[Anonymous(2026)]{corewam2026}
Anonymous.
\newblock {CoRe-WAM}: Condition-aligned distillation and recurrent action
  refinement for efficient world-action models, 2026.
\newblock Under review at ICLR 2027, OpenReview zoVwWYXOts.

\bibitem[Aranguri et~al.(2025)Aranguri, Biroli, M{\'e}zard, and
  Vanden-Eijnden]{aranguri2025noise}
Aranguri, S., Biroli, G., M{\'e}zard, M., and Vanden-Eijnden, E.
\newblock Optimizing noise schedules of generative models in high dimensions.
\newblock \emph{arXiv preprint arXiv:2501.00988}, 2025.

\bibitem[Bi et~al.(2025)Bi, Tan, Xie, Wang, Huang, Liu, Zhao, Feng, Xiang,
  Rong, Zhao, Liu, Su, Ma, Su, and Zhu]{motus2025}
Bi, H., Tan, H., Xie, S., Wang, Z., Huang, S., Liu, H., Zhao, R., Feng, Y.,
  Xiang, C., Rong, Y., Zhao, H., Liu, H., Su, Z., Ma, L., Su, H., and Zhu, J.
\newblock {Motus}: A unified latent action world model.
\newblock \emph{arXiv preprint arXiv:2512.13030}, 2025.

\bibitem[Chen et~al.(2024)Chen, Mart{\'\i}~Mons{\'o}, Du, Simchowitz, Tedrake,
  and Sitzmann]{chen2024diffusionforcing}
Chen, B., Mart{\'\i}~Mons{\'o}, D., Du, Y., Simchowitz, M., Tedrake, R., and
  Sitzmann, V.
\newblock Diffusion forcing: Next-token prediction meets full-sequence
  diffusion.
\newblock In \emph{Advances in Neural Information Processing Systems}, 2024.

\bibitem[Chen et~al.(2025)Chen, Chen, Chen, Cai, Liu, Li, Liang, Lin, Ge, Gu,
  Deng, Guo, Nian, Xie, Chen, Su, Xu, Liu, Hu, Gao, Wang, Liang, Qin, Yang,
  Luo, and Mu]{robotwin2025}
Chen, T., Chen, Z., Chen, B., Cai, Z., Liu, Y., Li, Z., Liang, Q., Lin, X., Ge,
  Y., Gu, Z., Deng, W., Guo, Y., Nian, T., Xie, X., Chen, Q., Su, K., Xu, T.,
  Liu, G., Hu, M., Gao, H.-a., Wang, K., Liang, Z., Qin, Y., Yang, X., Luo, P.,
  and Mu, Y.
\newblock {RoboTwin} 2.0: A scalable data generator and benchmark with strong
  domain randomization for robust bimanual robotic manipulation.
\newblock \emph{arXiv preprint arXiv:2506.18088}, 2025.

\bibitem[Ding et~al.(2026)Ding, He, Quan, and Yang]{wamcache2026}
Ding, K., He, Y., Quan, R., and Yang, Y.
\newblock {WAM-Cache}: Staleness-bounded {KV} reuse for efficient world action
  models.
\newblock \emph{arXiv preprint arXiv:2610.11401}, 2026.

\bibitem[Everaert et~al.(2024)Everaert, Fitsios, Bocchio, Arpa, S{\"u}sstrunk,
  and Achanta]{everaert2024signal}
Everaert, M.~N., Fitsios, A., Bocchio, M., Arpa, S., S{\"u}sstrunk, S., and
  Achanta, R.
\newblock Exploiting the signal-leak bias in diffusion models.
\newblock In \emph{IEEE/CVF Winter Conference on Applications of Computer
  Vision (WACV)}, pp.\  4025--4034, 2024.

\bibitem[Fan et~al.(2026)Fan, Xue, Ma, Sun, Qin, Schindler, and
  Zhao]{cliffstop2026}
Fan, H., Xue, X., Ma, Y., Sun, G., Qin, H., Schindler, K., and Zhao, Z.
\newblock {CliffStop}: How many steps do {WAMs} need?
\newblock \emph{arXiv preprint arXiv:2612.02072}, 2026.

\bibitem[Fan et~al.(2025)Fan, Zheng, Yeh, and Liu]{cfgzero2025}
Fan, W., Zheng, A.~Y., Yeh, R.~A., and Liu, Z.
\newblock {CFG-Zero*}: Improved classifier-free guidance for flow matching
  models.
\newblock \emph{arXiv preprint arXiv:2503.18886}, 2025.

\bibitem[Fei et~al.(2025)Fei, Wang, Shi, Dai, Cai, Qian, Ji, He, Zhang, Fei,
  Fu, Gong, and Qiu]{liberoplus2025}
Fei, S., Wang, S., Shi, J., Dai, Z., Cai, J., Qian, P., Ji, L., He, X., Zhang,
  S., Fei, Z., Fu, J., Gong, J., and Qiu, X.
\newblock {LIBERO-Plus}: In-depth robustness analysis of vision-language-action
  models.
\newblock \emph{arXiv preprint arXiv:2510.13626}, 2025.

\bibitem[Guo et~al.(2026)Guo, Li, Li, Chen, Sun, Su, Wang, Zhang, Li, and
  Liu]{xwam2026}
Guo, J., Li, Q., Li, P., Chen, Z., Sun, N., Su, Y., Wang, H., Zhang, Y., Li,
  X., and Liu, H.
\newblock Unified {4D} world action modeling from video priors with
  asynchronous denoising.
\newblock \emph{arXiv preprint arXiv:2604.26694}, 2026.

\bibitem[Ho \& Salimans(2022)Ho and Salimans]{ho2022classifier}
Ho, J. and Salimans, T.
\newblock Classifier-free diffusion guidance.
\newblock \emph{arXiv preprint arXiv:2207.12598}, 2022.

\bibitem[Ho et~al.(2022)Ho, Saharia, Chan, Fleet, Norouzi, and
  Salimans]{ho2022cascaded}
Ho, J., Saharia, C., Chan, W., Fleet, D.~J., Norouzi, M., and Salimans, T.
\newblock Cascaded diffusion models for high fidelity image generation.
\newblock \emph{Journal of Machine Learning Research}, 23\penalty0
  (47):\penalty0 1--33, 2022.

\bibitem[Jin et~al.(2026)Jin, Shi, and Gu]{jin2026stagewise}
Jin, C., Shi, Q., and Gu, Y.
\newblock Stage-wise dynamics of classifier-free guidance in diffusion models.
\newblock In \emph{International Conference on Learning Representations}, 2026.

\bibitem[Khoshnazar et~al.(2026)Khoshnazar, Dehghani~Tezerjani, Gao, Qu,
  Gandyra, Zhan, Naeem, Melnik, Schafer, Yang, and Beetz]{rafc2026}
Khoshnazar, M., Dehghani~Tezerjani, M., Gao, Z., Qu, D., Gandyra, M., Zhan, Y.,
  Naeem, M., Melnik, A., Schafer, J., Yang, Q., and Beetz, M.
\newblock Reliability-aware future conditioning for temporally robust robot
  manipulation.
\newblock \emph{arXiv preprint arXiv:2610.11956}, 2026.

\bibitem[Kim et~al.(2026)Kim, Saha, Sung, and Park]{kim2026demystifying}
Kim, J., Saha, R., Sung, M., and Park, Y.
\newblock Demystifying transition matching: When and why it can beat flow
  matching.
\newblock In \emph{International Conference on Artificial Intelligence and
  Statistics}, 2026.
\newblock arXiv:2510.17991.

\bibitem[Kress-Gazit et~al.(2024)Kress-Gazit, Hashimoto, Kuppuswamy, Shah,
  Horgan, Richardson, Feng, and Burchfiel]{kressgazit2024robot}
Kress-Gazit, H., Hashimoto, K., Kuppuswamy, N., Shah, P., Horgan, P.,
  Richardson, G., Feng, S., and Burchfiel, B.
\newblock Robot learning as an empirical science: Best practices for policy
  evaluation.
\newblock \emph{arXiv preprint arXiv:2409.09491}, 2024.

\bibitem[Kynk{\"a}{\"a}nniemi et~al.(2024)Kynk{\"a}{\"a}nniemi, Aittala,
  Karras, Laine, Aila, and Lehtinen]{kynkaanniemi2024guidance}
Kynk{\"a}{\"a}nniemi, T., Aittala, M., Karras, T., Laine, S., Aila, T., and
  Lehtinen, J.
\newblock Applying guidance in a limited interval improves sample and
  distribution quality in diffusion models.
\newblock In \emph{Advances in Neural Information Processing Systems}, 2024.

\bibitem[Li et~al.(2026{\natexlab{a}})Li, Guo, Ye, Zhang, Chi, Sun, Li, Lou,
  Wang, Lu, Guo, and Zhang]{efficientwam2026}
Li, J., Guo, T., Ye, Y., Zhang, R., Chi, X., Sun, Q., Li, Y., Lou, Y., Wang,
  J., Lu, Z., Guo, M., and Zhang, S.
\newblock {Efficient-WAM}: A {1B}-parameter world-action model with low-cost
  future imagination.
\newblock \emph{arXiv preprint arXiv:2606.10040}, 2026{\natexlab{a}}.

\bibitem[Li et~al.(2026{\natexlab{b}})Li, Zhang, Luo, Yang, Wang, Han, Yu, Gao,
  Xue, Zhu, Shen, and Xu]{lingbotva2026}
Li, L., Zhang, Q., Luo, Y., Yang, S., Wang, R., Han, F., Yu, M., Gao, Z., Xue,
  N., Zhu, X., Shen, Y., and Xu, Y.
\newblock Causal world modeling for robot control.
\newblock \emph{arXiv preprint arXiv:2601.21998}, 2026{\natexlab{b}}.

\bibitem[Li et~al.(2024)Li, Qu, Yao, Sun, and Moens]{li2024timeshift}
Li, M., Qu, T., Yao, R., Sun, W., and Moens, M.-F.
\newblock Alleviating exposure bias in diffusion models through sampling with
  shifted time steps.
\newblock In \emph{International Conference on Learning Representations}, 2024.
\newblock arXiv:2305.15583.

\bibitem[Li et~al.(2026{\natexlab{c}})Li, Cheng, Wang, Wang, Xu, Weng, Wang,
  and Wang]{lightwam2026}
Li, Z., Cheng, D., Wang, Y., Wang, S., Xu, X., Weng, L., Wang, J., and Wang, J.
\newblock {Light-WAM}: Efficient world action models with state-fusion action
  decoding.
\newblock \emph{arXiv preprint arXiv:2606.08242}, 2026{\natexlab{c}}.

\bibitem[Lin et~al.(2024)Lin, Liu, Li, and Yang]{lin2024common}
Lin, S., Liu, B., Li, J., and Yang, X.
\newblock Common diffusion noise schedules and sample steps are flawed.
\newblock In \emph{IEEE/CVF Winter Conference on Applications of Computer
  Vision (WACV)}, pp.\  5404--5411, 2024.

\bibitem[Lin et~al.(2026)Lin, Sun, Nasser, Jin, Li, Srinivasa, and
  Lai]{reflex2026}
Lin, Z., Sun, Z., Nasser, R., Jin, J., Li, X., Srinivasa, J., and Lai, F.
\newblock {Reflex}: Fast robot policy serving by reusing and correcting past
  actions.
\newblock \emph{arXiv preprint arXiv:2611.00524}, 2026.

\bibitem[Lipman et~al.(2023)Lipman, Chen, Ben-Hamu, Nickel, and
  Le]{lipman2023flow}
Lipman, Y., Chen, R. T.~Q., Ben-Hamu, H., Nickel, M., and Le, M.
\newblock Flow matching for generative modeling.
\newblock In \emph{International Conference on Learning Representations}, 2023.

\bibitem[Liu et~al.(2023)Liu, Zhu, Gao, Feng, Liu, Zhu, and Stone]{libero2023}
Liu, B., Zhu, Y., Gao, C., Feng, Y., Liu, Q., Zhu, Y., and Stone, P.
\newblock {LIBERO}: Benchmarking knowledge transfer for lifelong robot
  learning.
\newblock In \emph{Advances in Neural Information Processing Systems}, 2023.

\bibitem[Liu et~al.(2026)Liu, He, Chen, Zhou, Su, Tang, Wang, and
  Chen]{apm2026}
Liu, J., He, J., Chen, Y., Zhou, B., Su, H., Tang, P., Wang, J., and Chen, C.
\newblock Distilling world action models for efficient bimanual manipulation
  via anchored path matching.
\newblock \emph{arXiv preprint arXiv:2611.22592}, 2026.

\bibitem[Lv et~al.(2026)Lv, Du, Feng, Yong, Gu, Yang, Gong, Ren, Zhang, and
  Wang]{realtimewam2026}
Lv, C., Du, J., Feng, S., Yong, Y., Gu, S., Yang, S., Gong, R., Ren, S., Zhang,
  T., and Wang, W.
\newblock {RealtimeWAM}: One-step asynchronous world action models.
\newblock \emph{arXiv preprint arXiv:2610.06617}, 2026.

\bibitem[Lyu et~al.(2026)Lyu, Bai, Xiao, Liao, Tan, Tang, Shi, Peng, Ji, Wang,
  Chen, Wang, Wang, and Zhao]{dido2026}
Lyu, J., Bai, S., Xiao, R., Liao, Z., Tan, W., Tang, Z., Shi, R., Peng, C., Ji,
  Y., Wang, Y., Chen, B., Wang, P., Wang, Z., and Zhao, X.
\newblock {DIDO}: Distilling interaction-centric dynamics into one-step
  denoising for world action models.
\newblock \emph{arXiv preprint arXiv:2609.15570}, 2026.

\bibitem[Ma et~al.(2026)Ma, Zheng, Wang, Jiang, Cui, Liang, and
  Yang]{dit4dit2026}
Ma, T., Zheng, J., Wang, Z., Jiang, C., Cui, A., Liang, J., and Yang, S.
\newblock {DiT4DiT}: Jointly modeling video dynamics and actions for
  generalizable robot control.
\newblock \emph{arXiv preprint arXiv:2603.10448}, 2026.

\bibitem[McNemar(1947)]{mcnemar1947note}
McNemar, Q.
\newblock Note on the sampling error of the difference between correlated
  proportions or percentages.
\newblock \emph{Psychometrika}, 12\penalty0 (2):\penalty0 153--157, 1947.

\bibitem[Mishra et~al.(2026)Mishra, Chen, Xu, Liu, Chen, and
  Mao]{temporalratio2026}
Mishra, U.~A., Chen, Y., Xu, D., Liu, Y., Chen, X., and Mao, J.
\newblock Understanding and mitigating the video-action generalization gap via
  {Temporal Ratio}.
\newblock \emph{arXiv preprint arXiv:2607.08127}, 2026.

\bibitem[Newcombe(1998)]{newcombe1998paired}
Newcombe, R.~G.
\newblock Improved confidence intervals for the difference between binomial
  proportions based on paired data.
\newblock \emph{Statistics in Medicine}, 17\penalty0 (22):\penalty0 2635--2650,
  1998.

\bibitem[Newman et~al.(2026)Newman, Zhu, and Russakovsky]{newman2026reason}
Newman, K., Zhu, T., and Russakovsky, O.
\newblock Video models reason early: Exploiting plan commitment for maze
  solving.
\newblock \emph{arXiv preprint arXiv:2603.30043}, 2026.

\bibitem[Ning et~al.(2024)Ning, Li, Su, Salah, and Ertugrul]{ning2024epsilon}
Ning, M., Li, M., Su, J., Salah, A.~A., and Ertugrul, I.~O.
\newblock Elucidating the exposure bias in diffusion models.
\newblock In \emph{International Conference on Learning Representations
  (ICLR)}, 2024.
\newblock arXiv:2308.15321.

\bibitem[{OpenMOSS}(2026)]{easywam2026}
{OpenMOSS}.
\newblock {EasyWAM}.
\newblock GitHub repository \url{https://github.com/OpenMOSS/EasyWAM}, commit
  94dbc31; checkpoint OpenMOSS-Team/EasyWAM-MoT-IDM-Cosmos25 (CC BY-NC 4.0),
  2026.
\newblock No paper; cited as software.

\bibitem[Pai et~al.(2025)Pai, Achenbach, Montesinos, Forrai, Mees, and
  Nava]{mimicvideo2025}
Pai, J., Achenbach, L., Montesinos, V., Forrai, B., Mees, O., and Nava, E.
\newblock {mimic-video}: Video-action models for generalizable robot control
  beyond {VLAs}.
\newblock \emph{arXiv preprint arXiv:2512.15692}, 2025.

\bibitem[Pan et~al.(2025)Pan, Anantharaman, Huang, Jin, Pfrommer, Yuan,
  Permenter, Qu, Boffi, Shi, and Simchowitz]{pan2025much}
Pan, C., Anantharaman, G., Huang, N.-C., Jin, C., Pfrommer, D., Yuan, C.,
  Permenter, F., Qu, G., Boffi, N., Shi, G., and Simchowitz, M.
\newblock Much ado about noising: Dispelling the myths of generative robotic
  control.
\newblock \emph{arXiv preprint arXiv:2512.01809}, 2025.

\bibitem[Sadat et~al.(2025)Sadat, Hilliges, and Weber]{sadat2025apg}
Sadat, S., Hilliges, O., and Weber, R.~M.
\newblock Eliminating oversaturation and artifacts of high guidance scales in
  diffusion models.
\newblock In \emph{International Conference on Learning Representations
  (ICLR)}, 2025.

\bibitem[Shen et~al.(2026)Shen, Liang, Lu, Jiang, Wang, Wei, Liu, Yang, Yu,
  You, Hao, He, Xie, and Wu]{ld4wam2026}
Shen, Z., Liang, J., Lu, J., Jiang, F., Wang, Y., Wei, C., Liu, J., Yang, J.,
  Yu, Q., You, J., Hao, C., He, G., Xie, C., and Wu, R.
\newblock {LD4WAM}: Learning latent dynamics from human videos for world action
  models.
\newblock \emph{arXiv preprint arXiv:2608.22403}, 2026.

\bibitem[Sheng et~al.(2026)Sheng, Jiang, Yang, Bai, and
  Tang]{sheng2026corrector}
Sheng, C., Jiang, Z., Yang, L., Bai, N., and Tang, Z.
\newblock Does a learned corrector beat a simple retreat? {Evidence} from a
  frozen {VLA}.
\newblock \emph{arXiv preprint arXiv:2610.06921}, 2026.

\bibitem[Snyder et~al.(2025)Snyder, Hancock, Badithela, Dixon, Miller, Ambrus,
  Majumdar, Itkina, and Nishimura]{snyder2025step}
Snyder, D., Hancock, A.~J., Badithela, A., Dixon, E., Miller, P., Ambrus,
  R.~A., Majumdar, A., Itkina, M., and Nishimura, H.
\newblock Is your imitation learning policy better than mine? {Policy}
  comparison with near-optimal stopping.
\newblock In \emph{Proceedings of Robotics: Science and Systems (RSS)}, 2025.

\bibitem[Su et~al.(2026)Su, Chen, Geng, Zhang, Yuan, Rong, Yu, Huang, and
  Chen]{onestepwam2026}
Su, R., Chen, P., Geng, H., Zhang, S., Yuan, Z., Rong, Y., Yu, C., Huang, H.,
  and Chen, T.
\newblock {1Step-WAM}: Your world action model but faster using 1-step action
  generation.
\newblock \emph{arXiv preprint arXiv:2610.15625}, 2026.

\bibitem[Sujit et~al.(2026)Sujit, Nunziante, Dossa, and
  Arulkumaran]{whenonestep2026}
Sujit, S., Nunziante, L., Dossa, R. F.~J., and Arulkumaran, K.
\newblock When one step is enough: An empirical study of {Euler} integration in
  flow-matching policies.
\newblock In \emph{Conference on Robot Learning}, 2026.
\newblock arXiv:2610.30735.

\bibitem[Sun et~al.(2026)Sun, Zhuge, Liu, Gu, Dai, Bing, Gan, and
  Tian]{sants2026}
Sun, Y., Zhuge, G., Liu, K., Gu, J., Dai, S., Bing, X., Gan, Z., and Tian, C.
\newblock {SANTS}: A state-adaptive scheduler for world action models.
\newblock \emph{arXiv preprint arXiv:2605.27947}, 2026.

\bibitem[Sundaralingam et~al.(2023)Sundaralingam, Hari, Fishman, Garrett,
  Van~Wyk, Blukis, Millane, Oleynikova, Handa, Ramos, Ratliff, and
  Fox]{curobo2023}
Sundaralingam, B., Hari, S. K.~S., Fishman, A., Garrett, C., Van~Wyk, K.,
  Blukis, V., Millane, A., Oleynikova, H., Handa, A., Ramos, F., Ratliff, N.,
  and Fox, D.
\newblock {cuRobo}: Parallelized collision-free minimum-jerk robot motion
  generation.
\newblock \emph{arXiv preprint arXiv:2310.17274}, 2023.

\bibitem[Tang et~al.(2026)Tang, Wang, Cheng, and Saukh]{firststepbias2027}
Tang, W., Wang, D., Cheng, Y., and Saukh, O.
\newblock A first-step bias restores lost diversity in diffusion model
  distillation.
\newblock \emph{arXiv preprint arXiv:2610.37110}, 2026.

\bibitem[Wang et~al.(2026{\natexlab{a}})Wang, Wang, Yang, Li, Chen, Wang, and
  Qi]{anystep2026}
Wang, R., Wang, X., Yang, D., Li, Y., Chen, C., Wang, Z., and Qi, X.
\newblock {AnyStep-WAM}: Budget-aligned distillation and adaptive inference for
  world action models.
\newblock \emph{arXiv preprint arXiv:2609.33748}, 2026{\natexlab{a}}.

\bibitem[Wang et~al.(2026{\natexlab{b}})Wang, Guo, Ding, Fang, Lai, Dong, Wan,
  Chen, Gao, and Xu]{hilowam2026}
Wang, X., Guo, Y., Ding, Z., Fang, J., Lai, Z., Dong, J., Wan, W., Chen, J.,
  Gao, Y., and Xu, M.
\newblock {HiLo-WAM}: Decoupling long-horizon task evolution and local dynamics
  in world action models.
\newblock \emph{arXiv preprint arXiv:2611.05023}, 2026{\natexlab{b}}.

\bibitem[Wang et~al.(2026{\natexlab{c}})Wang, Huang, Li, Zhang, Liang, Jin,
  Chen, Chi, Zhou, Yu, Wang, Rui, Yao, Yuan, Shen, Zhu, Zhu, Gao, Chi, He,
  Zhang, Dong, Shao, and Zhao]{openwam2026}
Wang, Y., Huang, S., Li, M., Zhang, C., Liang, J., Jin, W., Chen, Y., Chi, X.,
  Zhou, D., Yu, Q., Wang, Y.-K., Rui, Y., Yao, S., Yuan, Z., Shen, Z., Zhu, K.,
  Zhu, Z., Gao, N., Chi, X., He, G., Zhang, S., Dong, H., Shao, L., and Zhao,
  H.
\newblock {OpenWAM}: An open, modular exploration towards systematic
  world-action model pretraining.
\newblock \emph{arXiv preprint arXiv:2609.07398}, 2026{\natexlab{c}}.

\bibitem[Wu et~al.(2024)Wu, Si, Jiang, Huang, and Liu]{wu2024freeinit}
Wu, T., Si, C., Jiang, Y., Huang, Z., and Liu, Z.
\newblock {FreeInit}: Bridging initialization gap in video diffusion models.
\newblock In \emph{European Conference on Computer Vision (ECCV)}, 2024.

\bibitem[Yang et~al.(2026)Yang, Zhong, Zhu, Bai, Yin, Han, Qin, Jiang, Sheng,
  Ma, Liu, Sun, Lyu, Liu, Dong, and Tang]{wamopd2026}
Yang, L., Zhong, Z., Zhu, H., Bai, N., Yin, Q., Han, Z., Qin, J., Jiang, Z.,
  Sheng, C., Ma, H., Liu, J., Sun, J., Lyu, D., Liu, B., Dong, Y., and Tang, Z.
\newblock {WAM-OPD}: Joint video-action supervision for world action model
  post-training with on-policy distillation.
\newblock \emph{arXiv preprint arXiv:2608.22364}, 2026.

\bibitem[Ye et~al.(2026)Ye, Ge, Zheng, Gao, Yu, Kurian, Indupuru, Tan, Zhu,
  Xiang, Malik, Lee, Liang, Ranawaka, Gu, Xu, Wang, Hu, Narayan, Bjorck, Wang,
  Kim, Niu, Zheng, Xie, Wu, Wang, Julian, Xu, Du, Chebotar, Reed, Kautz, Zhu,
  Fan, and Jang]{dreamzero2026}
Ye, S., Ge, Y., Zheng, K., Gao, S., Yu, S., Kurian, G., Indupuru, S., Tan,
  Y.~L., Zhu, C., Xiang, J., Malik, A., Lee, K., Liang, W., Ranawaka, N., Gu,
  J., Xu, Y., Wang, G., Hu, F., Narayan, A., Bjorck, J., Wang, J., Kim, G.,
  Niu, D., Zheng, R., Xie, Y., Wu, J., Wang, Q., Julian, R., Xu, D., Du, Y.,
  Chebotar, Y., Reed, S., Kautz, J., Zhu, Y., Fan, L., and Jang, J.
\newblock World action models are zero-shot policies.
\newblock \emph{arXiv preprint arXiv:2602.15922}, 2026.

\bibitem[Yuan et~al.(2026)Yuan, Dong, Liu, and Zhao]{fastwam2026}
Yuan, T., Dong, Z., Liu, Y., and Zhao, H.
\newblock {Fast-WAM}: Do world action models need test-time future imagination?
\newblock \emph{arXiv preprint arXiv:2603.16666}, 2026.

\bibitem[Zhang et~al.(2026{\natexlab{a}})Zhang, Chen, Hu, Wang, Chen, He, and
  Zhang]{oswam2026}
Zhang, G., Chen, L., Hu, X., Wang, P., Chen, J., He, C., and Zhang, L.
\newblock {OSWAM}: An effective world action model with one-step action
  generation.
\newblock \emph{arXiv preprint arXiv:2610.35850}, 2026{\natexlab{a}}.

\bibitem[Zhang et~al.(2026{\natexlab{b}})Zhang, Khose, Kareer, Song, Jain, and
  Hoffman]{deva2026}
Zhang, M., Khose, S., Kareer, S., Song, Y., Jain, U., and Hoffman, J.
\newblock {DeVA}: Decoupled video-action model with physical guidance for robot
  policy learning.
\newblock \emph{arXiv preprint arXiv:2607.24159}, 2026{\natexlab{b}}.

\bibitem[Zhao et~al.(2023)Zhao, Bai, Rao, Zhou, and Lu]{zhao2023unipc}
Zhao, W., Bai, L., Rao, Y., Zhou, J., and Lu, J.
\newblock {UniPC}: A unified predictor-corrector framework for fast sampling of
  diffusion models.
\newblock In \emph{Advances in Neural Information Processing Systems}, 2023.

\bibitem[Zhao et~al.(2026)Zhao, Jiang, Shi, Liu, Huang, Su, Sui, and
  Wang]{fasterwam2026}
Zhao, W., Jiang, H., Shi, X., Liu, L., Huang, F., Su, Z., Sui, W., and Wang, X.
\newblock {Faster-WAM}: Efficient inference-time future conditioning for robust
  world action models.
\newblock \emph{arXiv preprint arXiv:2608.04404}, 2026.

\bibitem[Zheng et~al.(2026)Zheng, Jiang, Peng, Lu, Zhang, Wang, and
  Wan]{directwam2026}
Zheng, S., Jiang, Z., Peng, Y., Lu, W., Zhang, S., Wang, X., and Wan, S.
\newblock De-diffusing {WAMs}: Action-sufficient direct prediction for robot
  control.
\newblock \emph{arXiv preprint arXiv:2610.28122}, 2026.

\bibitem[Zhou et~al.(2026)Zhou, Wu, Zhou, Huo, Gao, Zhu, Zhang, and
  Chen]{simuguard2026}
Zhou, A., Wu, J., Zhou, X., Huo, Y., Gao, H., Zhu, D., Zhang, Z., and Chen, Y.
\newblock When the simulator fails, not the policy: Auditing contact artifacts
  in simulated robot benchmarks.
\newblock \emph{arXiv preprint arXiv:2610.41857}, 2026.

\end{thebibliography}
\bibliographystyle{icml2026}

\newpage
\appendix
\onecolumn
\raggedbottom
\setcounter{section}{0}

\section{Experimental Protocol}\label{app:A}

\textbf{Marks.} In the appendix, † marks a comparison whose arms come from different batches (one batch is one submission of jobs), and ‡ a descriptive result, one without a decision rule fixed in advance. An identical LingBot-VA rerun flips 3.2\% of outcomes {[}1.8, 4.8{]} within a batch; across batches the same setting flips 6.6--9.2\% of outcomes in clean scenes and 11.4\% and 15.6\% in the two randomized reruns, and its success differs by up to 2.0 points in clean scenes and in randomized scenes by 0.2--0.7 points on 999 lines and by 2.0 points on the 499 lines of one batch (Table A1, Appendix~\ref{app:A.4}), which bounds how far a † result can be read.

\textbf{Models and samplers.} Step counts refer to each model's own sampler (Euler steps for LingBot-VA and Fast-WAM, the UniPC multistep solver \citep{zhao2023unipc} for X-WAM). Fast-WAM and X-WAM run guidance 1.0, and Motus has no guidance to switch on. X-WAM stops once the actions are done, so its future-frame latents advance only 10 steps (2 in its two-step setting) of a 50-step schedule and stay above noise level 0.95. X-WAM's end-effector poses are converted to joint trajectories by cuRobo \citep{curobo2023}.

\textbf{Benchmark and episode lists.} The 20 main tasks were drawn at random from the 28 RoboTwin 2.0 tasks we had not used in earlier experiments. These tasks are easier than the full set: the Fast-WAM paper reports 94.35 on them and 91.88 on all 50. LingBot-VA's few-step setting (one unguided video step, two action steps) was chosen from earlier runs on other tasks before the 20 tasks were drawn.

\textbf{Pairing, intervals and tests.} Besides the Newcombe intervals \citep{newcombe1998paired}, differences are tested with a bootstrap stratified by task (10,000 resamples) and exact McNemar tests \citep{mcnemar1947note}. These intervals resample seeds within the tasks and do not cover variation across tasks (Appendix~\ref{app:A.1}).

\textbf{Decision rules.} A margin reading such as ``not worse by 5 points'' holds when the one-sided lower bound at the level Holm assigns exceeds −5; this bound can be tighter than the two-sided 95\% interval. The 5-point margin of the first registrations was fixed before running, without a formal cost model, and with about 1,000 pairs it is met only when the observed cost is below about 2 points; later registrations state their own margins. A registered reading holds only if every test the registration names passes after Holm.

\textbf{Registration, review and unblinding.} A registration is an internal document, not deposited in a public registry, that states the question, the arms, the episode lists, the comparisons with their decision rules and the analysis scripts. Several registrations reuse arms whose results were known before the registration was written; only their new arms were run after freezing. Analysis scripts were frozen with checksums before unblinding (in the first re-test registration the checksum was recorded after the runs).

\textbf{Recorded deviations.} At the mechanism registration's blind read, the success rates of the two arms borrowed from the noise-level sweep (Appendix~\ref{app:K.9}) were already known, and a partial success rate of the re-noising-only arm had been seen while job progress was being checked. For the 28 further tasks, σ = 0.625 was fixed after the noise sweep had been seen; the draft rule (take the best-scoring level) would have chosen 0.833 and was dropped (Appendix~\ref{app:K.3}). In the first-call registration (Appendix~\ref{app:G}), one line reached the 900 s limit in both arms and counts as a failure in both; a control fixed before unblinding that removes it gives +13.1 {[}+0.9, +24.8{]} on 99 pairs, the same reading.

\textbf{First-frame checks.} Every RoboTwin comparison checks each episode's first camera frame: the first randomized-scene registration required at most 2 grey levels (mean absolute difference per pixel, 0--255) from the recorded first frame of the same line, and from the decomposition onward each first frame must lie nearer to the deployed run's first frame of the same line than to that of any other line of the task (the nearest-line rule). One ten-step X-WAM episode failed the check in clean scenes (999 pairs), and one randomized line with an unstable clutter placement is excluded in every group.

\textbf{GPU types.} No paired RoboTwin comparison crosses GPU types, since changing the GPU type redraws outcomes; the earlier ten-task-protocol runs (Appendix~\ref{app:I}) ran five tasks on H100-80GB and five on A100-40GB GPUs, all arms of a task on one GPU type.

\textbf{Batches and details behind the tables and figures of the main text.} \emph{Table 2.} Randomized, 20 tasks: deployed and one step from the first randomized run, the other arms from their own batches. Clean, 20 tasks: deployed from the step-sweep batch, one step rerun in the batch of re-noise-and-label. Further tasks: released, one step and corrected in one batch; two steps from the later batch of Appendix~\ref{app:X}. \emph{Table F1.} Fast-WAM on RoboTwin: the start label 992 is paired with earlier batches. Fast-WAM, LIBERO: the paired episodes of Table C2 (Appendix~\ref{app:T}). LingBot-VA, randomized: the start label on the first 25 lines of each list (499), paired with the other arms of that row. Timings in the caption are uncompiled. \emph{Details given elsewhere.} Table C2, its timing and the later registration of LingBot-VA's one action step: Appendices~\ref{app:T} and~\ref{app:A.4}. The line shown in Figure 2: \ref{app:K.6}. Section 4, losses per task at two steps: Appendix~\ref{app:W}. Table 1(a) and Table 3, the 20 main and the 28 further tasks separately: Appendix~\ref{app:X}. Section 5.1, the probe at fixed states: Appendix~\ref{app:G}. Section 5.3, the share of the one-step loss that a trained start label recovers and the parts of the gap that cancellation leaves: Appendix~\ref{app:H}. Section 6, Flash-WAM's released recipe and Fast-WAM's two action steps at the RealtimeWAM student's speed: Appendix~\ref{app:O}.

\subsection{Intervals that also resample tasks (main comparisons)}\label{app:A.1}

For the main comparisons we also computed, post hoc and descriptively, intervals that resample the tasks: tasks, each with all its paired lines, are drawn with replacement 20,000 times (fixed seed), and the 2.5\% and 97.5\% percentiles of the recomputed paired difference form the interval.

The task-resampled 95\% intervals for LingBot-VA in randomized scenes are these. Re-noise-and-label minus one step: +10.6 {[}+5.8, +16.2{]} on the 20 tasks (999 pairs) and +9.1 {[}+5.5, +13.1{]} on the 28 further tasks (1,400). Re-noise-and-label minus deployed: −2.5 {[}−4.5, −0.6{]} and −2.9 {[}−5.7, −0.4{]}. On the 20 tasks (999 pairs), re-noise-and-label minus the Flash-WAM student: +5.4 {[}+1.3, +9.9{]}; the student with re-noise-and-label minus the student: +5.9 {[}+2.0, +10.4{]}; the student with re-noise-and-label minus re-noise-and-label: +0.5 {[}−1.2, +2.1{]}. These intervals are 0.82 to 1.92 times as wide as the Newcombe intervals. All four gains keep their sign. The gap to deployed stays within 5 points on the 20 tasks but not on the 28 further tasks, where the task-resampled lower bound is −5.7: the registered reading ``below deployed by less than 5 points'' for those tasks holds only for the variation between episodes.

For the first re-test batch (clean scenes) and the first randomized-scene registration, with the 20 tasks drawn with replacement 10,000 times (descriptive), task-resampled intervals were 1.0--2.8 times as wide as the Newcombe intervals, widest where losses concentrate on few tasks. The readings stay, except that LingBot-VA's few-step loss in clean scenes reaches zero ({[}−7.4, 0.0{]}) and that, under a t-interval over the 20 per-task differences, X-WAM's clean-scene lower bound for two action steps moves from −4.9 to −5.0.

\subsection{Batches}\label{app:A.2}

Different batches ran on different nodes and days. The decomposition, two video steps and the first re-noise-and-label run reuse the deployed and one-step runs of the first randomized-scene registration; later registrations add same-batch reruns of a reference setting and state with each comparison where arms still come from different batches. Table A1 (Appendix~\ref{app:A.4}) gives each rerun setting's success by batch; within the batch shared by the mechanism and noise-level registrations the gain of re-noise-and-label is +10.4 (999 lines).

\subsection{Further detail: models, benchmark and protocol}\label{app:A.4}

\textbf{Table A1.} LingBot-VA settings that ran in more than one batch: success on the lines of each batch. The randomized lines are the 999 common to all randomized runs.

\begin{longtable}[]{@{}
  >{\raggedright\arraybackslash}p{(\linewidth - 8\tabcolsep) * \real{0.2000}}
  >{\raggedright\arraybackslash}p{(\linewidth - 8\tabcolsep) * \real{0.2000}}
  >{\raggedright\arraybackslash}p{(\linewidth - 8\tabcolsep) * \real{0.2000}}
  >{\raggedright\arraybackslash}p{(\linewidth - 8\tabcolsep) * \real{0.2000}}
  >{\raggedright\arraybackslash}p{(\linewidth - 8\tabcolsep) * \real{0.2000}}@{}}
\toprule\noalign{}
\begin{minipage}[b]{\linewidth}\raggedright
Setting
\end{minipage} & \begin{minipage}[b]{\linewidth}\raggedright
Scenes
\end{minipage} & \begin{minipage}[b]{\linewidth}\raggedright
Batch
\end{minipage} & \begin{minipage}[b]{\linewidth}\raggedright
Lines
\end{minipage} & \begin{minipage}[b]{\linewidth}\raggedright
Success
\end{minipage} \\
\midrule\noalign{}
\endhead
\bottomrule\noalign{}
\endlastfoot
Deployed (25 guided video steps, 50 action steps) & clean & first re-test & 1,000 (first 25 lines: 500) & 94.7\% (94.4\%) \\
& clean & step sweep & 1,000 (first 25 lines of each list: 500) & 93.5\% (93.4\%) \\
One-step setting (one unguided video step, two action steps) & clean & first re-test & 1,000 (first 25 lines: 500) & 91.1\% (90.4\%) \\
& clean & step sweep & first 25 lines: 500 & 92.4\% \\
& clean & clean re-noise-and-label registration & 1,000 (first 25 lines: 500) & 92.3\% (92.0\%) \\
& clean & action-leak registration & 1,000 (first 25 lines: 500) & 90.4\% (91.0\%) \\
One-step setting & randomized & first randomized run & 999 & 80.5\% \\
& randomized & mechanism and noise-level registrations (one batch) & 999 & 80.9\% \\
& randomized & action-step registration (one batch) & first 25 lines: 499 & 82.0\% (first randomized run on these lines: 80.0\%) \\
Re-noise-and-label (σ = 0.625) & randomized & randomized re-noise-and-label registration & 999 & 91.1\% \\
& randomized & mechanism and noise-level registrations (one batch) & 999 & 91.3\% \\
& randomized & fully one-step registration (one batch; this setting is its reference arm) & 999 & 91.8\% \\
\end{longtable}

\textbf{Inference time on LIBERO (Table C2).} Fast-WAM rows: the median time of one action-inference call, timed with GPU synchronization inside the evaluation process, divided by the 0.5 s of motion that a call nominally executes. LingBot-VA rows: per episode, the mean time of one inference call plus the mean time of one cache write-back, divided by the 0.8 s of motion per call, and then the median over episodes; measured at the client, it also includes the round trip to the policy server, the packing of the images and the server's writing of a diagnostic record, which the RoboTwin timings do not. This quantity was defined after registration and before any outcome was read.

\section{Theoretical Analysis: Proposition 1, the hand-off bound, and one and two Euler steps for a Gaussian target}\label{app:B}

Proposition 1 and Corollary 1 are stated in the main text and proved below; the notation here is the same, with history c (past frames, instruction, and for the action pathway the cached video) and one-step output \(\hat x\) = \(\mathbb E[x_0\mid c]\). Real networks deviate from this mean (§5.1, Appendix~\ref{app:Q}); the proposition is motivation for why a one-step estimate should not be labelled as a clean frame, not an established cause.

\emph{Proof of Proposition 1.} At \(\sigma=1\) the input \(x_1=\varepsilon\) is independent of \(x_0\) given \(c\), so \(v^*(\varepsilon,1,c)=\varepsilon-\mathbb E[x_0\mid c]\) and \(\hat x=\varepsilon-v^*(\varepsilon,1,c)=\mathbb E[x_0\mid c]\). The squared \(W_2\) distance from a point mass at the mean is the expected squared distance to the mean, \(\operatorname{tr}\operatorname{Var}(x_0\mid c)\). \(\square\)

\emph{Proof of Corollary 1.} \(x_\tau=\varepsilon+(\tau-1)\,v^*(\varepsilon,1,c)=(1-\tau)\,\mathbb E[x_0\mid c]+\tau\varepsilon\), and \(\mathbb E[x_0\mid c]\) does not depend on \(\varepsilon\). \(\square\)

\textbf{The hand-off.} In training, LingBot-VA's video history is left clean with probability one half and otherwise noise-augmented at levels \(\sigma_c\in(0,0.833]\) (after the released code's timestep shift) and labelled with its level \citep{lingbotva2026}. A one-step video written as clean is neither: it is an estimate of the mean, labelled \(\sigma_c=0\). Re-noising it, \(\tilde x=(1-\sigma)\hat x+\sigma\varepsilon'\) with fresh ε′, and labelling it σ gives an input whose distance to the training input at that label, \((1-\sigma)x_0+\sigma\varepsilon'\), is, coupling the same ε′, at most \[W_2\le(1-\sigma)\sqrt{\operatorname{tr}\operatorname{Var}(x_0\mid c)},\] at the price of a signal-to-noise ratio \((1-\sigma)^2/\sigma^2\) (0.36 at σ = 0.625). Derivation: under this coupling the difference of the two inputs is \((1-\sigma)\)(\(x_0\) − \(\hat x\)), whose mean squared norm is \((1-\sigma)\)² \(\operatorname{tr}\operatorname{Var}(x_0\mid c)\) when \(\hat x\) = \(\mathbb E[x_0\mid c]\); the Wasserstein-2 distance is at most its square root. The bound is a heuristic: it concerns the input distribution of one conditioning chunk, not the clean history that accompanies it; training noise-augments the whole conditioning chunk, the correction only the current chunk; and it says nothing about how the network responds to the distance that remains. A simpler explanation, that a non-zero label merely tells the action to rely less on the video, predicts the same pattern of gains and is not excluded.

\textbf{Gaussian target.} Take \(x_0\) \textbar{} c \textasciitilde{} N(m, s² I) in d dimensions. One exact Euler step returns m whatever ε is (Proposition 1), at Wasserstein-2 distance s √d from the target. Two exact steps through an intermediate level τ first reach \(x_\tau\) = (1 − τ) m + τ ε (Corollary 1). In training, the input at level τ is Gaussian with mean (1 − τ) m and variance (1 − τ)² s² + τ² per coordinate, so the second step returns the posterior mean

E{[}\(x_0\) \textbar{} \(x_\tau\){]} = m + c ε, c = τ (1 − τ) s² / ((1 − τ)² s² + τ²).

Writing r = τ / (1 − τ), c = r s² / (s² + r²), which is at most s / 2, with equality when r = s. The two-step output N(m, c² I) is therefore at Wasserstein-2 distance (s − c) √d ≥ (s / 2) √d from the target: two exact steps restore at most half of the target's standard deviation, and only when the intermediate level matches the target's spread.

\textbf{Related results.} For a Gaussian target and the exact velocity, deterministic N-step Euler flow matching gives a covariance strictly below the target's for every finite N \textgreater{} 1 \citep{kim2026demystifying}, and the probability-flow ODE of a variance-preserving interpolant discretized with o(√d) uniform steps in high dimension d sends all the weight of a two-mode Gaussian mixture with unequal weights to the heavier mode \citep{aranguri2025noise}. Both are limit statements about exact velocity fields, not about trained WAMs.

\section{Additional Few-Step Evaluation}

\subsection{Step sweeps, including Motus}\label{app:I}

\textbf{Two steps per denoiser on the 20 main tasks: where each number comes from.} Section 4 and Table 1(a) pool these tasks with the 28 further tasks (Table C6, Appendix~\ref{app:X}). On the 20 main tasks in clean scenes, two action steps change Fast-WAM by −1.3 {[}−3.1, +0.4{]} (1,000 pairs, first re-test batch; registered reading ``not worse by 5 points'') and X-WAM −2.1 {[}−4.2, −0.1{]} (999 pairs, a later batch; ``lower, by less than 5 points''); their randomized-scene differences, and LingBot-VA's two video steps against deployed in randomized scenes, are in Appendix~\ref{app:G}. LingBot-VA's clean-scene rates are in the step sweep below, and Motus's joint two steps in clean and randomized scenes in Appendix~\ref{app:N}. One action step changes Fast-WAM by −25.0 {[}−29.4, −20.6{]} (500 pairs, descriptive) and X-WAM −6.0 {[}−8.4, −3.7{]} (999 pairs; registered reading: ten steps clearly better). Figure I1 maps all settings.

\textbf{LingBot-VA, registered step sweep} (clean scenes; the first 25 lines of each task's list, 500 episodes per setting; ten settings, every line valid in all of them; registered comparisons). Guidance 5 at one video step against none (two action steps): −22.6 {[}−26.7, −18.5{]} (500 pairs; registered reading: no guidance clearly better). Two instead of 50 action steps with the released video setting, −0.3 {[}−2.0, +1.4{]}, and our reconstruction of the LingBot-VA paper's recipe (three video updates stopping at s = 0.625, guidance 5, ten action steps), +1.6 {[}−0.1, +3.3{]}, both against the released configuration on all 50 lines of each task (1,000 pairs) and both ``not worse by 5 points''; the recipe takes 0.52 instead of 2.27 s of inference per second of action, and we keep the released configuration as the reference because the released code runs it. On the common lines (the released configuration, rerun, scores 93.4\%): without guidance, one, two and 25 video steps (two action steps) 92.4\%, 93.4\% and 92.2\%; one video step with guidance 2 92.2\% and with guidance 5 69.8\%; two video steps with guidance at both 92.0\% and only at the second 93.0\%; 25 guided video steps with two action steps 93.0\%; the paper recipe 94.4\%. The guidance contrasts on these lines (descriptive): guidance 2 vs none at one video step −0.2 {[}−2.7, +2.3{]}; guidance 5 vs 2 at one step −22.4 {[}−26.6, −18.3{]}; at two video steps, guidance at both vs none −1.4 {[}−4.4, +1.6{]}; guidance off at 25 video steps −0.8 {[}−3.7, +2.1{]}; two vs one unguided video step +1.0 {[}−1.8, +3.8{]}.

\textbf{The first re-test batch on the same lines} (clean scenes, first 25 lines, 500 pairs each, descriptive). Against the deployed setting (94.4\% on these lines): the few-step setting −4.0 {[}−7.0, −1.1{]}; two guided video steps with two action steps −2.0 {[}−4.8, +0.7{]} (92.4\%); zero video steps (two action steps; Appendix~\ref{app:J}) −11.0 {[}−14.7, −7.4{]}; and one guided video step with one action step −41.6 {[}−46.2, −36.8{]} (52.8\%), the largest loss from reducing steps that we measured.

\textbf{Guided one-step video in the earlier ten-task protocol.} On ten further tasks (scenes paired, instructions sampled per arm; registered), one LingBot-VA video step with guidance (two action steps) changes success by −23.5 {[}−29.6, −17.6{]} against the deployed setting (238 pairs), while the same step without guidance changes success by −4.5 {[}−8.7, −0.7{]} (243 pairs, mostly one task, handover\_\allowbreak{}mic); the direct guided-vs-unguided contrast is −19.5 {[}−25.3, −13.9{]} (241 pairs; each contrast pairs the seeds both arms ran, so the pair sets differ).

\textbf{Fast-WAM and X-WAM} (descriptive). In clean scenes Fast-WAM repeats every episode on a rerun, and its new and earlier runs share the environment, so all settings are paired with ten steps (93.4\% on the first 25 lines): one step 68.4\% (−25.0 {[}−29.4, −20.6{]}), two 92.8\% (−0.6 {[}−2.9, +1.7{]}), three 95.0\% (+1.6 {[}−0.4, +3.8{]}), four 95.6\% (+2.2 {[}+0.4, +4.2{]}), five 95.0\% (+1.6 {[}−0.6, +3.9{]}); at two steps, time shift 1 instead of the released 5 changes success by +0.2 {[}−2.1, +2.5{]}. X-WAM is paired with a ten-step rerun from the same batch (91.8\%): three steps 89.2\% (−2.6 {[}−5.6, +0.3{]}), four 90.6\% (−1.2 {[}−3.8, +1.4{]}), six 90.8\% (−1.0 {[}−3.7, +1.6{]}); the earlier run's one and two steps succeed on 86.6\% and 89.6\% of these lines. Inference per second of action rises from 0.095 s (one step) to 0.372 s (ten) for Fast-WAM and from 0.38 s (three) to 0.80 s (ten) for X-WAM.

\begin{figure}[!htbp]\centering \includegraphics[width=0.85\textwidth]{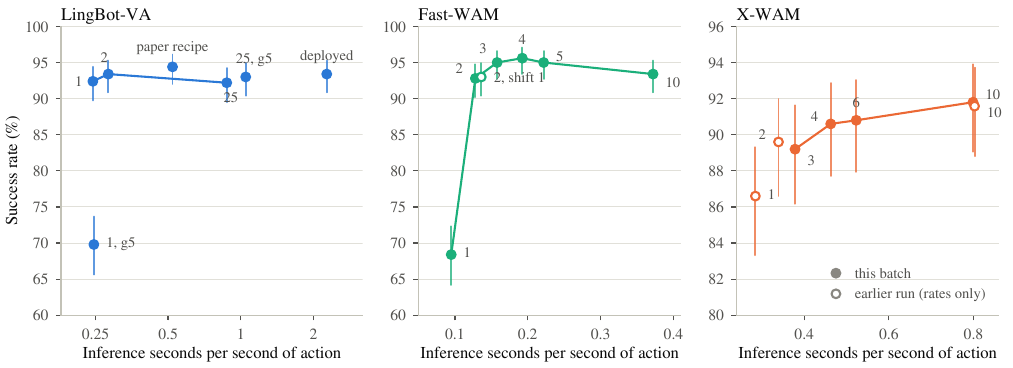}\par\vspace{4pt}\begin{minipage}{\textwidth}\small \textbf{Figure C1.} Step sweep, clean scenes, the first 25 lines of each task's list: success rate against inference seconds per second of action, with 95\% Wilson intervals of each rate (500 episodes per setting). LingBot-VA (logarithmic time axis; median over five jobs): labels are video steps, with two action steps unless noted; g5 = guidance 5; connected: no guidance; deployed = 25 video steps, guidance 5, 50 action steps; paper recipe = our reconstruction. Fast-WAM and X-WAM: labels are action steps. Fast-WAM: all settings on the same paired episodes (deterministic model); hollow: two steps at time shift 1. X-WAM: filled, this batch (paired with its ten-step rerun); hollow, an earlier run (rates only).\end{minipage}\end{figure}

\textbf{Motus.} The Motus sampler, the registered step comparisons in clean and randomized scenes and the paired comparisons among the settings of Table C1 are in Appendix~\ref{app:N}.

\textbf{Table C1.} Motus, clean scenes, the first 25 lines of each task's list (500 episodes valid in all six settings; descriptive).

\begin{longtable}[]{@{}
  >{\raggedright\arraybackslash}p{(\linewidth - 2\tabcolsep) * \real{0.7200}}
  >{\raggedright\arraybackslash}p{(\linewidth - 2\tabcolsep) * \real{0.2800}}@{}}
\toprule\noalign{}
\begin{minipage}[b]{\linewidth}\raggedright
Setting (calls)
\end{minipage} & \begin{minipage}[b]{\linewidth}\raggedright
Success
\end{minipage} \\
\midrule\noalign{}
\endhead
\bottomrule\noalign{}
\endlastfoot
Deployed, rerun with another set of initial noises (10) & 90.8\% (454) \\
Deployed (10) & 88.0\% (440) \\
No video denoising: the video stays pure noise and is labelled as pure noise; action two steps (2) & 87.8\% (439) \\
Video and action jointly, two steps (2) & 86.2\% (431) \\
Video one step, labelled nearly clean; action two steps (2) & 83.2\% (416) \\
Video and action jointly, one step (1) & 82.2\% (411) \\
\end{longtable}

\subsection{LIBERO}\label{app:T}

\textbf{Design} (registered). Fast-WAM runs the four LIBERO suites, 40 tasks with 25 initial states each (1,000 episodes per setting), in five settings: the released ten action steps, two, one, one from the start label L*, and the RealtimeWAM student. LingBot-VA runs LIBERO-Long, 10 tasks with 50 initial states each (500), in three settings. The settings of a model run the same episodes with the same seeds and are paired; weights and evaluation code are the released ones, on NVIDIA H200 GPUs. Before anything else was read, the released setting of each model had to come within 2 points of its published success: Fast-WAM 97.3\% against 97.6\%, LingBot-VA 97.8\% against 98.5\%; both passed. The margin of the tests is 2 points. The start label was chosen before the closed loop by the offline rule of Appendix~\ref{app:H}, applied to LIBERO states: 992.

\textbf{Table C2.} LIBERO: each setting against the released setting of the same model on the same episodes. Inference time is seconds per second of executed robot motion on one NVIDIA H200; it compares settings within one model only and is not on the scale of the A100 timings of the RoboTwin sections (Appendix~\ref{app:A}).

\begin{longtable}[]{@{}
  >{\raggedright\arraybackslash}p{(\linewidth - 8\tabcolsep) * \real{0.1300}}
  >{\raggedright\arraybackslash}p{(\linewidth - 8\tabcolsep) * \real{0.3600}}
  >{\raggedright\arraybackslash}p{(\linewidth - 8\tabcolsep) * \real{0.1100}}
  >{\raggedright\arraybackslash}p{(\linewidth - 8\tabcolsep) * \real{0.2400}}
  >{\raggedright\arraybackslash}p{(\linewidth - 8\tabcolsep) * \real{0.1600}}@{}}
\toprule\noalign{}
\begin{minipage}[b]{\linewidth}\raggedright
Model
\end{minipage} & \begin{minipage}[b]{\linewidth}\raggedright
Setting
\end{minipage} & \begin{minipage}[b]{\linewidth}\raggedright
Success
\end{minipage} & \begin{minipage}[b]{\linewidth}\raggedright
Difference from released {[}95\% interval{]}
\end{minipage} & \begin{minipage}[b]{\linewidth}\raggedright
Inference time
\end{minipage} \\
\midrule\noalign{}
\endhead
\bottomrule\noalign{}
\endlastfoot
Fast-WAM & released, 10 action steps & 97.3\% & --- & 0.619 s \\
Fast-WAM & 2 action steps & 96.1\% & −1.2 {[}−2.4, −0.2{]} & 0.210 s \\
Fast-WAM & 1 action step & 95.9\% & −1.4 {[}−2.7, −0.2{]}‡ & 0.160 s \\
LingBot-VA & released: 20 video steps, guidance 5, 50 action steps & 97.8\% & --- & 2.554 s \\
LingBot-VA & 2 unguided video steps, 2 action steps & 97.2\% & −0.6 {[}−2.7, +1.5{]} & 0.325 s \\
LingBot-VA & 1 unguided video step, 2 action steps & 98.0\% & +0.2 {[}−1.7, +2.2{]} & 0.298 s \\
\end{longtable}

\textbf{Table C3.} Fast-WAM on LIBERO: success overall and by suite (1,000 and 250 episodes), and inference time as in Table C2.

\begin{longtable}[]{@{}
  >{\raggedright\arraybackslash}p{(\linewidth - 12\tabcolsep) * \real{0.3400}}
  >{\raggedright\arraybackslash}p{(\linewidth - 12\tabcolsep) * \real{0.1050}}
  >{\raggedright\arraybackslash}p{(\linewidth - 12\tabcolsep) * \real{0.1050}}
  >{\raggedright\arraybackslash}p{(\linewidth - 12\tabcolsep) * \real{0.1050}}
  >{\raggedright\arraybackslash}p{(\linewidth - 12\tabcolsep) * \real{0.1050}}
  >{\raggedright\arraybackslash}p{(\linewidth - 12\tabcolsep) * \real{0.1050}}
  >{\raggedright\arraybackslash}p{(\linewidth - 12\tabcolsep) * \real{0.1350}}@{}}
\toprule\noalign{}
\begin{minipage}[b]{\linewidth}\raggedright
Setting
\end{minipage} & \begin{minipage}[b]{\linewidth}\raggedright
All
\end{minipage} & \begin{minipage}[b]{\linewidth}\raggedright
Long
\end{minipage} & \begin{minipage}[b]{\linewidth}\raggedright
Goal
\end{minipage} & \begin{minipage}[b]{\linewidth}\raggedright
Object
\end{minipage} & \begin{minipage}[b]{\linewidth}\raggedright
Spatial
\end{minipage} & \begin{minipage}[b]{\linewidth}\raggedright
Inference
\end{minipage} \\
\midrule\noalign{}
\endhead
\bottomrule\noalign{}
\endlastfoot
released, 10 action steps & 97.3\% & 94.8\% & 96.4\% & 99.6\% & 98.4\% & 0.619 s \\
2 action steps & 96.1\% & 92.0\% & 95.2\% & 99.6\% & 97.6\% & 0.210 s \\
1 action step & 95.9\% & 91.6\% & 95.6\% & 99.2\% & 97.2\% & 0.160 s \\
1 action step from start label 992 & 96.3\% & 93.2\% & 96.0\% & 99.6\% & 96.4\% & 0.160 s \\
RealtimeWAM student, 1 action step & 96.8\% & 94.0\% & 97.2\% & 99.2\% & 96.8\% & 0.159 s \\
\end{longtable}

\emph{Fast-WAM} (three tests in order, Holm's correction at 0.05). Two steps not worse than ten by 2 points: does not hold, −1.2 {[}−2.4, −0.2{]}, score test p = 0.080. Of the 28 episodes on which the two differ, 20 succeed only with ten steps (exact one-sided p = 0.018, uncorrected), and the reading fixed in advance is ``two steps are worse; whether by more than 2 points is undetermined''. One step worse than two: not reached, −0.2 {[}−1.6, +1.2{]}; the reading is ``no drop measured for one step'', and the test of the start label is then not read. Descriptively, the start label minus one step is +0.4 {[}−0.9, +1.7{]}; against ten steps, one step is −1.4 {[}−2.7, −0.2{]}, the start label −1.0 {[}−2.2, +0.1{]} and the student −0.5 {[}−1.7, +0.7{]}; the student minus one step is +0.9 {[}−0.5, +2.4{]}, minus the start label +0.5 {[}−0.9, +1.9{]} and minus two steps +0.7 {[}−0.6, +2.1{]}.

\emph{LingBot-VA.} Two video steps with two action steps not worse than released: undetermined, −0.6 {[}−2.7, +1.5{]}, p = 0.090. One video step with two action steps: not worse than released by 2 points, +0.2 {[}−1.7, +2.2{]}, p = 0.014; it is not shown worse (exact p = 0.67). A limit stated in advance: these weights use an action time shift of 0.05, so two action steps go from noise level 1 to 0.048 and then to 0, which is nearly one step. The result is of this setting and cannot be split into a video side and an action side, and it does not carry over to RoboTwin, where the shift is 1.0.

\emph{One action step in LingBot-VA} (registered after the three results above had been read and before its arms ran). One video step with one action step, and a rerun of one video step with two action steps as its reference: 500 paired episodes each, in one batch on NVIDIA A100-SXM-64GB GPUs. The rerun first had to come within 2 points of the original arm on the H200s: 97.6\% against 98.0\%, passed; the two differ on 16 of 500 episodes (−0.4 {[}−2.2, +1.3{]}†‡). One action step minus two: 0.0 {[}−2.0, +2.0{]}, with 11 episodes won only by one step and 11 only by two. ``Not worse by 2 points'' holds (p = 0.024, one-sided at 0.05) and ``worse'' does not (p = 0.58). Inference per second of robot motion is 0.395 s against 0.442 s. Had one step been 1 point worse, the test would have read ``not worse'' with probability 0.19--0.31, so this arm could show a large loss and could not exclude a small one.

\subsection{Measured time against success}\label{app:Q.5}

For LingBot-VA in randomized scenes, the six settings were run one after another on one GPU, three timed episodes per setting; one pooled value per setting, with no measure of spread. The remaining rows come from the timing logs of the first re-test, one batch per model:

\textbf{Table C4.} Server inference time per second of executed robot motion (one A100-SXM-64GB, uncompiled) and success of the same setting.

\begin{longtable}[]{@{}
  >{\raggedright\arraybackslash}p{(\linewidth - 6\tabcolsep) * \real{0.2700}}
  >{\raggedright\arraybackslash}p{(\linewidth - 6\tabcolsep) * \real{0.4300}}
  >{\raggedright\arraybackslash}p{(\linewidth - 6\tabcolsep) * \real{0.1500}}
  >{\raggedright\arraybackslash}p{(\linewidth - 6\tabcolsep) * \real{0.1500}}@{}}
\toprule\noalign{}
\begin{minipage}[b]{\linewidth}\raggedright
Model, scenes
\end{minipage} & \begin{minipage}[b]{\linewidth}\raggedright
Setting
\end{minipage} & \begin{minipage}[b]{\linewidth}\raggedright
Seconds
\end{minipage} & \begin{minipage}[b]{\linewidth}\raggedright
Success
\end{minipage} \\
\midrule\noalign{}
\endhead
\bottomrule\noalign{}
\endlastfoot
LingBot-VA, randomized (same GPU) & deployed (25 + 50 steps, guidance 5) & 2.10 & 93.6\% \\
& two video steps + two action steps & 0.224 & 92.2\% \\
& one video step + two action steps & 0.203 & 80.5\% \\
& re-noise-and-label (same steps) & 0.203 & 91.1\% \\
& Flash-WAM student, released recipe & 0.208 & 85.7\% \\
& Flash-WAM student + re-noise-and-label & 0.203 & 91.6\% \\
Fast-WAM, clean & ten action steps & 0.376 & 94.3\% \\
& two action steps & 0.131 & 93.0\% \\
& RealtimeWAM student (one step) & 0.100 & 94.4\% \\
\end{longtable}

\subsection{Per-task view: where fewer steps lose, and what the remedies recover}\label{app:W}

Table C5 summarizes comparisons of the main text task by task (descriptive). Each task has 50 lines (100 for the ten hard tasks in clean scenes), so a single task's difference carries a standard error of about 4 to 7 points. At two steps, at most 5 points are lost by 18 of 20 tasks in Fast-WAM, 15 in X-WAM and 16 in LingBot-VA. The exception is the one-step video in randomized scenes, where the loss is broad: 39 of 48 tasks lose, 22 of them 10 points or more.

\textbf{Table C5.} Per-task summary, in points. ``Higher / same / lower'': number of tasks whose difference is above, at or below 0. For X-WAM, one ten-step line of place\_\allowbreak{}dual\_\allowbreak{}shoes failed the first-frame check, so its rates are per arm.

\begin{longtable}[]{@{}
  >{\raggedright\arraybackslash}p{(\linewidth - 12\tabcolsep) * \real{0.24}}
  >{\raggedright\arraybackslash}p{(\linewidth - 12\tabcolsep) * \real{0.07}}
  >{\raggedright\arraybackslash}p{(\linewidth - 12\tabcolsep) * \real{0.08}}
  >{\raggedright\arraybackslash}p{(\linewidth - 12\tabcolsep) * \real{0.08}}
  >{\raggedright\arraybackslash}p{(\linewidth - 12\tabcolsep) * \real{0.13}}
  >{\raggedright\arraybackslash}p{(\linewidth - 12\tabcolsep) * \real{0.10}}
  >{\raggedright\arraybackslash}p{(\linewidth - 12\tabcolsep) * \real{0.30}}@{}}
\toprule\noalign{}
\begin{minipage}[b]{\linewidth}\raggedright
Comparison
\end{minipage} & \begin{minipage}[b]{\linewidth}\raggedright
Tasks
\end{minipage} & \begin{minipage}[b]{\linewidth}\raggedright
Mean
\end{minipage} & \begin{minipage}[b]{\linewidth}\raggedright
Median
\end{minipage} & \begin{minipage}[b]{\linewidth}\raggedright
Higher / same / lower
\end{minipage} & \begin{minipage}[b]{\linewidth}\raggedright
Tasks at −10 or below
\end{minipage} & \begin{minipage}[b]{\linewidth}\raggedright
Worst three
\end{minipage} \\
\midrule\noalign{}
\endhead
\bottomrule\noalign{}
\endlastfoot
Fast-WAM, 2 action steps − 10 (clean) & 20 & −1.3 & 0 & 4 / 10 / 6 & 2 & stamp\_\allowbreak{}seal −16, place\_\allowbreak{}mouse\_\allowbreak{}pad −14, stack\_\allowbreak{}blocks\_\allowbreak{}three −4 \\
X-WAM, 2 action steps − 10 (clean) & 20 & −2.1 & −1 & 5 / 5 / 10 & 2 & place\_\allowbreak{}a2b\_\allowbreak{}right −18, place\_\allowbreak{}mouse\_\allowbreak{}pad −10, place\_\allowbreak{}dual\_\allowbreak{}shoes −9.7 \\
LingBot-VA, 2 video steps − deployed (randomized) & 20 & −1.4 & 0 & 6 / 7 / 7 & 2 & move\_\allowbreak{}stapler\_\allowbreak{}pad −22, blocks\_\allowbreak{}ranking\_\allowbreak{}size −14, place\_\allowbreak{}a2b\_\allowbreak{}right −6 \\
X-WAM, 1 action step − 10 (clean) & 20 & −6 & −3 & 3 / 5 / 12 & 7 & place\_\allowbreak{}dual\_\allowbreak{}shoes −25.7, place\_\allowbreak{}a2b\_\allowbreak{}right −20, stamp\_\allowbreak{}seal −18 \\
LingBot-VA, 1 video step − deployed (clean: the 20 + 18 tasks of Table 2 and the ten hard tasks, lines 0--99; 2,900 lines; the 20-task block is paired across batches) & 48 & −2 & −1 & 12 / 12 / 24 & 5 & put\_\allowbreak{}bottles\_\allowbreak{}dustbin −36, handover\_\allowbreak{}mic −14, scan\_\allowbreak{}object −13 \\
LingBot-VA, 1 video step − deployed (randomized) & 48 & −12.5 & −8 & 3 / 6 / 39 & 22 & blocks\_\allowbreak{}ranking\_\allowbreak{}size −58, put\_\allowbreak{}bottles\_\allowbreak{}dustbin −58, open\_\allowbreak{}microwave −40 \\
LingBot-VA, re-noise-and-label − deployed (randomized) & 48 & −2.8 & −2 & 12 / 9 / 27 & 8 & open\_\allowbreak{}microwave −22, turn\_\allowbreak{}switch −18, put\_\allowbreak{}bottles\_\allowbreak{}dustbin −14 \\
Fast-WAM, start label 992 − 10 steps (clean) & 20 & −3.2 & −3 & 3 / 5 / 12 & 3 & place\_\allowbreak{}mouse\_\allowbreak{}pad −20, stack\_\allowbreak{}blocks\_\allowbreak{}three −12, place\_\allowbreak{}dual\_\allowbreak{}shoes −10 \\
\end{longtable}

\subsection{The main comparisons on 28 further tasks}\label{app:X}

\textbf{Design} (registered; one registration, frozen before the jobs ran). The settings behind Table~\ref{tab:1}(a) and Table~\ref{tab:4} were rerun unchanged on the 28 further tasks of Appendix~\ref{app:K.7}, ten hard tasks and eighteen others, with 50 lines per task and scene from lists frozen earlier. The new arms are ten, two and one action steps and the start label 992 for Fast-WAM; ten and two steps for X-WAM and for Motus; two unguided video steps with two action steps for LingBot-VA; the RealtimeWAM student; and the Flash-WAM student with and without re-noise-and-label. LingBot-VA's released, one-step and re-noise-and-label arms are those of Appendix~\ref{app:K.7} (for the hard ten in clean scenes, lines 0--49 of the earlier hard-task batch), so its comparisons pair across batches. Tests use the 5-point margin and Holm's correction within each model and scene type. Two clean-scene tests use the eighteen other tasks only (900 pairs): Fast-WAM repeats every episode on a rerun and its ten and two steps had already been run on the hard ten in clean scenes, and LingBot-VA's released arm had already been read there on 100 lines. Every listed episode is valid in every arm (1,400 per arm and scene type). The time limit per episode was 3,600 s (X-WAM 7,200 s) against 900 s (4,749 s) on the 20 main tasks; no episode timed out, and no success took longer than the earlier limit. All new runs used A100-SXM-64GB.

\textbf{Table C6.} The main comparisons on the 20 main tasks, on the 28 further tasks and pooled, as paired differences in points with 95\% Newcombe intervals. ``20 main tasks'': the cells reported for these tasks elsewhere in the paper (964 to 1,000 pairs, 500 where marked). ``28 further tasks'': 1,400 pairs, or the eighteen other tasks only where marked (18; 900 pairs); the registered readings are given below the table. ``Hard ten / other eighteen'': the difference within each group of the further tasks. ``All 48'': both task sets pooled across batches, lists and time limits (descriptive). ‡: descriptive.

\begin{longtable}[]{@{}
  >{\raggedright\arraybackslash}p{(\linewidth - 10\tabcolsep) * \real{0.22}}
  >{\raggedright\arraybackslash}p{(\linewidth - 10\tabcolsep) * \real{0.12}}
  >{\raggedright\arraybackslash}p{(\linewidth - 10\tabcolsep) * \real{0.17}}
  >{\raggedright\arraybackslash}p{(\linewidth - 10\tabcolsep) * \real{0.19}}
  >{\raggedright\arraybackslash}p{(\linewidth - 10\tabcolsep) * \real{0.14}}
  >{\raggedright\arraybackslash}p{(\linewidth - 10\tabcolsep) * \real{0.16}}@{}}
\toprule\noalign{}
\begin{minipage}[b]{\linewidth}\raggedright
Comparison
\end{minipage} & \begin{minipage}[b]{\linewidth}\raggedright
Scenes
\end{minipage} & \begin{minipage}[b]{\linewidth}\raggedright
20 main tasks
\end{minipage} & \begin{minipage}[b]{\linewidth}\raggedright
28 further tasks
\end{minipage} & \begin{minipage}[b]{\linewidth}\raggedright
Hard ten / other eighteen
\end{minipage} & \begin{minipage}[b]{\linewidth}\raggedright
All 48‡
\end{minipage} \\
\midrule\noalign{}
\endhead
\bottomrule\noalign{}
\endlastfoot
Fast-WAM, 2 action steps − 10 & clean & −1.3 {[}−3.1, +0.4{]} & −2.2 {[}−3.7, −0.9{]} (18) & −2.2‡ / −2.2 & −1.8 {[}−3.0, −0.7{]} \\
 & randomized & −1.5 {[}−3.3, +0.4{]} & −2.8 {[}−4.6, −1.0{]} & −6.2 / −0.9 & −2.2 {[}−3.5, −1.0{]} \\
X-WAM, 2 action steps − 10 & clean & −2.1 {[}−4.2, −0.1{]} & −2.1 {[}−4.0, −0.3{]} & −4.0 / −1.1 & −2.1 {[}−3.5, −0.8{]} \\
 & randomized & −2.1 {[}−4.4, +0.1{]} & −2.5 {[}−4.4, −0.6{]} & −2.4 / −2.6 & −2.3 {[}−3.8, −0.9{]} \\
Motus, 2 joint steps − 10 & clean & −3.4 {[}−5.6, −1.2{]} & −2.6 {[}−4.5, −0.6{]} & −3.4 / −2.1 & −2.9 {[}−4.4, −1.5{]} \\
 & randomized & −2.1 {[}−4.1, −0.1{]} & −2.6 {[}−4.7, −0.6{]} & −3.6 / −2.1 & −2.4 {[}−3.9, −1.0{]} \\
LingBot-VA, 2 video steps − released & clean & 0.0 {[}−2.7, +2.7{]}‡ (500) & −1.4 {[}−2.8, −0.2{]} (18) & +3.4‡ / −1.4 & +0.2 {[}−1.3, +1.7{]} \\
 & randomized & −1.4 {[}−3.4, +0.6{]} & −2.4 {[}−4.3, −0.4{]} & −7.0 / +0.2 & −2.0 {[}−3.4, −0.6{]} \\
Fast-WAM, 1 action step − 10‡ & clean & −25.0 {[}−29.4, −20.6{]} (500) & −19.8 {[}−22.2, −17.4{]} & −37.6 / −9.9 & −21.2 {[}−23.3, −19.0{]} \\
 & randomized & −21.4 {[}−25.6, −17.3{]} (500) & −20.6 {[}−23.1, −18.1{]} & −37.2 / −11.3 & −20.8 {[}−23.0, −18.6{]} \\
Fast-WAM, start label 992 − 10 & clean & −3.2 {[}−5.1, −1.3{]} & −3.2 {[}−4.9, −1.5{]} & −4.8 / −2.3 & −3.2 {[}−4.5, −1.9{]} \\
 & randomized & −2.2 {[}−4.1, −0.4{]} & −3.9 {[}−5.9, −2.0{]} & −9.8 / −0.7 & −3.2 {[}−4.6, −1.9{]} \\
Fast-WAM, start label 992 − 1 step & clean & Table F2 & +16.6 {[}+14.2, +19.0{]} & +32.8 / +7.6 & --- \\
 & randomized & Table F2 & +16.6 {[}+14.2, +19.0{]} & +27.4 / +10.7 & --- \\
Fast-WAM, 2 action steps − RealtimeWAM student & clean & −1.4 {[}−3.0, +0.1{]} & −1.0 {[}−2.6, +0.6{]} & −0.8 / −1.1 & −1.2 {[}−2.3, −0.1{]} \\
 & randomized & --- & −1.9 {[}−3.6, −0.2{]} & −4.0 / −0.7 & --- \\
Fast-WAM, start label 992 − RealtimeWAM student & clean & −3.3 {[}−5.2, −1.5{]} & −2.0 {[}−3.7, −0.3{]}‡ & −3.4 / −1.2 & −2.5 {[}−3.8, −1.3{]} \\
 & randomized & --- & −3.0 {[}−4.8, −1.2{]}‡ & −7.6 / −0.4 & --- \\
LingBot-VA, re-noise-and-label − Flash-WAM student & randomized & +5.4 {[}+3.1, +7.8{]} & +4.1 {[}+2.0, +6.1{]} & +9.0 / +1.3 & +4.6 {[}+3.1, +6.2{]} \\
Flash-WAM student with re-noise-and-label − student & randomized & +5.9 {[}+3.6, +8.3{]} & +3.1 {[}+1.0, +5.1{]} & +6.0 / +1.4 & +4.3 {[}+2.7, +5.8{]} \\
Flash-WAM student with re-noise-and-label − LingBot-VA with re-noise-and-label & randomized & +0.5 {[}−1.5, +2.5{]}‡ & −1.0 {[}−2.9, +0.9{]}‡ & −3.0 / +0.1 & −0.4 {[}−1.8, +1.0{]} \\
Flash-WAM student − LingBot-VA released & clean & --- & −1.2 {[}−3.1, +0.7{]}‡ & +0.2 / −2.0 & --- \\
 & randomized & --- & −7.0 {[}−9.2, −4.8{]}‡ & −14.4 / −2.9 & --- \\
\end{longtable}

\textbf{Two steps} (registered). On the further tasks ``not worse by 5 points'' holds for all four models in both scene types, and in each of the eight tests the released configuration is also shown to be better, by 1.4 to 2.8 points; two steps fail 1.17 to 1.87 times as often as the released configuration. In randomized scenes the loss of Fast-WAM and of LingBot-VA falls on the ten hard tasks (−6.2 and −7.0 points, against −0.9 and +0.2 on the other eighteen); Motus and X-WAM lose about as much in both groups.

\textbf{One action step and the start label in Fast-WAM.} One step loses 19.8 and 20.6 points in clean and randomized scenes, and 37.6 and 37.2 on the hard ten (descriptive). The start label 992 is better than the released one step by 16.6 points in both scene types (registered). Against ten steps it is not worse by 5 points in clean scenes; in randomized scenes this reading does not hold (one-sided p = 0.14), and ten steps are shown to be better in both. The randomized gap lies on the hard ten (−9.8 points against −0.7), and there on two tasks: put\_\allowbreak{}bottles\_\allowbreak{}dustbin loses 50 points and open\_\allowbreak{}microwave 36 (50 pairs each), 43 of the 55 episodes lost on balance over the 28 tasks. The same two tasks lose 36 and 12 points in clean scenes (descriptive).

\textbf{Distilled students.} Fast-WAM's two action steps are not worse than the RealtimeWAM student by 5 points in both scene types (registered); the student is shown to be better in randomized scenes and not in clean scenes. The student is 1.2 and 0.9 points below ten steps in clean and randomized scenes (descriptive). In LingBot-VA's randomized scenes, re-noise-and-label is better than the Flash-WAM student, and the student with re-noise-and-label is better than the student (both registered; the first pairs across batches). Both gains are smaller than on the 20 main tasks and lie mostly on the hard ten. The student is 7.0 points below the released configuration in randomized scenes and 1.2 in clean scenes (descriptive).

\textbf{Reproducibility.} On the hard ten in clean scenes, Fast-WAM's new ten-step and two-step runs repeat the earlier batch on all 500 episodes each. X-WAM does not: 46 of its 500 ten-step episodes and 49 of its 500 two-step episodes change outcome between the two batches, and its two-step difference on these tasks is −4.0 points in this batch against −7.0 in the earlier one.

\section{Video-to-Action Conditioning}

\subsection{Randomized-scene decomposition and the probe at fixed states}\label{app:G}

\textbf{The first randomized-scene registration.} On frozen lists of the same 20 tasks in RoboTwin's randomized scenes, two action steps change Fast-WAM by −1.5 {[}−3.3, +0.4{]} (964 pairs, from an earlier registered run; not worse by 5 points) and X-WAM −2.1 {[}−4.4, +0.1{]} (999 pairs; lower by less than 5 points), as in clean scenes. LingBot-VA's few-step setting changes success by −12.3 {[}−15.1, −9.5{]} (880 pairs; deployed better), 8.7 points {[}5.3, 12.0{]} more than in clean scenes. The other 119 LingBot-VA pairs miss the first-frame check (at most 2 grey levels from the same line): they differ from their pair by a mean of 2.0--4.3 grey levels, consistent with video compression, and from every other line by more than 11. Counting these 119 episodes (the nearest-line rule), the few-step setting changes success by −13.1 {[}−15.8, −10.5{]} (999 pairs; 93.6\% → 80.5\%), the gap used in the main text, and exceeds the clean-scene cost by 9.5 points (−13.1 vs −3.6).

\textbf{The decomposition} (registered separately). Two further LingBot-VA settings on the same 1,000 randomized lines split the few-step setting's cost along one path: deployed → video 4 steps with guidance 5 and action 2 steps → guidance off → video 1 step; 999 lines are valid in all four settings. The randomized and clean differences along the path are (clean: the first 25 lines of each task's list; its guided four-video-step setting comes from an exploratory run): video 4 and action 2 steps, guidance kept, −1.5 {[}−3.6, +0.6{]} and −1.2 {[}−3.5, +1.1{]}; guidance off, +0.6 {[}−1.3, +2.6{]} and −1.2 {[}−3.9, +1.4{]}; one video step, −12.2 {[}−14.9, −9.6{]} and −1.6 {[}−4.4, +1.1{]}. The last change costs 10.6 points {[}6.8, 14.4{]} more in randomized than in clean scenes (registered); the first two changes do not cost measurably more. Four unguided video steps against deployed: Table D2 (descriptive).

\textbf{Two video steps} (registered). Two unguided video steps with two action steps, paired with the reused deployed, one-step and four-step runs on the 999 valid lines, score 92.2\%: they beat one step, +11.7 {[}+9.2, +14.3{]}, and against deployed they are −1.4 {[}−3.4, +0.6{]}, so not worse by 5 points, while ``deployed better'' is not established. They recover 96\% of the one-step loss relative to four steps (89\% of the gap to deployed).

\textbf{The probe at fixed states and noises} (registered, inference only). On the first five lines of each task's list in both scene types (199 episodes), LingBot-VA executes video 4 steps without guidance and action 2 steps, and at every chunk the server answers three further, unexecuted requests from the same state: one video step with the executed request's noise, four steps with another noise, and four steps with the same noise, which reproduced the executed request bit for bit in all 1,563 chunks. One instead of four video steps moves the planned arm positions by 2.6 mm (randomized) and 2.1 mm (clean) on average over a chunk, another noise by 2.8 and 3.0 mm. Registered tests: the one-step change is 1.23 times as large in randomized scenes (p = 0.00045; the other-noise change is not larger). A ratio that is one half when the one-step video equals the four-step mean and grows with its squared distance from that mean in units of the four-step variance is not larger (factor 0.86, p = 1): the distance is 0.36 of the variance in randomized and 0.51 in clean scenes, while the variance itself is 26\% larger in randomized scenes. At the chunks where one video step moves the actions most, the one-step frame blurs the arm into a translucent average or drops it (Figure D1).

\begin{figure}[!htbp]\centering \includegraphics[width=0.85\textwidth]{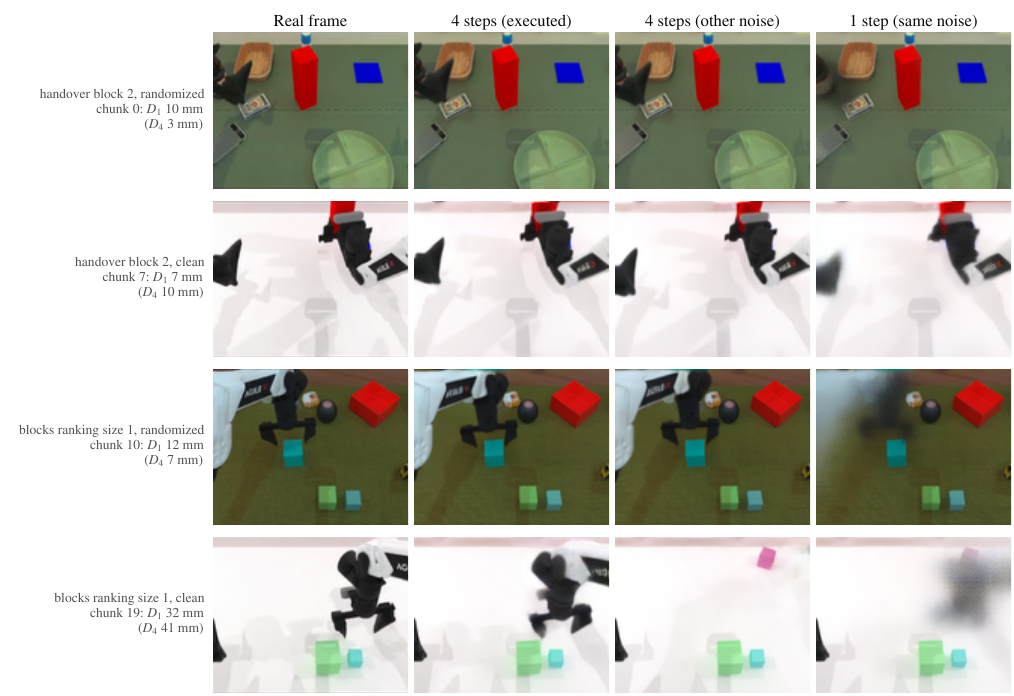}\par\vspace{4pt}\begin{minipage}{\textwidth}\small \textbf{Figure D1.} Inference-only probe at fixed states and noises, LingBot-VA: in each of the four episodes whose predicted frames were saved, the chunk where one instead of four video steps moves the planned arm positions most. Columns: the recorded frame at the end of the chunk (resized to the model's 256 × 320), the executed four-step prediction, a four-step prediction with another noise, and the one-step prediction with the executed noise; head camera. The row labels in the image, D1 and D4, give the one-step change and the other-noise change (means over the chunk). The bottom row is a branching point: another noise predicts a different future, and the one-step frame superimposes the two.\end{minipage}\end{figure}

\textbf{The first call of each episode.} At the first call of an episode the video cache holds no generated history. On lines 0--19 of the five tasks on which one video step lost most against four in the decomposition (100 paired lines), four unguided video steps at the first call and one at every later call score 69.0\%, against 56.0\% for one unguided video step at every call: +13.0 {[}+0.9, +24.5{]}. The registered reading is ``the first call contributes'' (the lower bound lies above 0); neither ``mainly the first call'' (lower bound at least 15 points and estimate at least 16) nor ``not the main cause'' (upper bound below 13.5) holds, so whether the first call is the main cause is not settled. This setting stays 11.0 points {[}−21.2, −0.6{]} below four unguided video steps at every call (80\%; across batches, descriptive).

\textbf{Open-loop probe of the three causes} (registered; LingBot-VA, randomized scenes, inference only). The closed-loop results cannot tell whether a setting's actions are already off at a given state or drift there over an episode. This probe holds the states fixed. The deployed setting runs lines 0--9 of the 20 tasks, and at the start of chunks 0, 2 and 4 of every episode (199 episodes, 570 valid states) each setting of Table D1 draws eight action chunks from that state, next to eight of the deployed setting. For a setting, e is the energy distance between its actions and the deployed ones, summed over the states and divided by the summed spread of the deployed samples: 0 means not distinguishable from deployed, 1 a distance of one deployed spread. Intervals come from a bootstrap over episodes within tasks, with one Holm correction over the six one-sided tests.

\textbf{Table D1.} Open-loop distance e to the deployed actions on the same 570 states {[}95\% interval{]}, next to each setting's closed-loop success in randomized scenes (the deployed-video row and the guided step: clean scenes).

\begin{longtable}[]{@{}
  >{\raggedright\arraybackslash}p{(\linewidth - 4\tabcolsep) * \real{0.4800}}
  >{\raggedright\arraybackslash}p{(\linewidth - 4\tabcolsep) * \real{0.2800}}
  >{\raggedright\arraybackslash}p{(\linewidth - 4\tabcolsep) * \real{0.2400}}@{}}
\toprule\noalign{}
\begin{minipage}[b]{\linewidth}\raggedright
Setting (two action steps)
\end{minipage} & \begin{minipage}[b]{\linewidth}\raggedright
e
\end{minipage} & \begin{minipage}[b]{\linewidth}\raggedright
Closed-loop success
\end{minipage} \\
\midrule\noalign{}
\endhead
\bottomrule\noalign{}
\endlastfoot
Deployed video (25 guided steps) & 0.148 {[}0.114, 0.187{]} & 93.2\% \\
Two unguided video steps & 0.540 {[}0.467, 0.621{]} & 92.2\% \\
One video step, re-noise-and-label & 0.761 {[}0.673, 0.860{]} & 91.3\% \\
One video step, labelled clean & 0.965 {[}0.850, 1.100{]} & 80.9\% \\
One guided video step, labelled clean & 1.093 {[}0.962, 1.256{]} & 69.8\% \\
One video step, label 0.625 without noise & 1.290 {[}1.121, 1.488{]} & 87.6\% \\
One video step, re-noised and labelled clean & 5.337 {[}4.666, 6.161{]} & 5.4\% \\
\end{longtable}

\emph{Registered readings.} All three hold. The hand-off labelled clean is farther from deployed than re-noise-and-label, by 0.204 {[}0.134, 0.283{]}, and than two video steps, by 0.425 {[}0.331, 0.530{]}; one guided step is farther than one unguided step, by 0.128 {[}0.024, 0.236{]}. The last is the weakest: a bootstrap that also resamples tasks gives {[}−0.035, +0.335{]}, and two of its four registered sensitivity readings do not separate the two settings.

\emph{Descriptive readings.} Of the seven pairs whose closed-loop order is established, six have the same order in e. One goes the other way: the label alone, without noise, is farther from deployed than the hand-off labelled clean (by 0.325 {[}0.222, 0.436{]}) and yet succeeds 6.7 points more often (Appendix~\ref{app:K.10}). The distance to the deployed actions therefore does not stand in for success. The differences sit at the first call of an episode: at chunk 0 the three registered differences are 0.827, 1.278 and 0.675; at chunk 2 they are −0.105 {[}−0.192, −0.031{]}, 0.059 and −0.004; at chunk 4, −0.034, 0.076 and −0.137 {[}−0.261, −0.036{]}. This agrees with the first-call arms above. The states are those that the deployed setting visits; the states that a one-step setting reaches in its own episodes may differ. Actions that follow a one-step video also vary less than the deployed ones: their summed variance is 0.36 to 0.40 of the deployed one, against 0.65 with the deployed video and two action steps.

\textbf{Fast-WAM in randomized scenes, further readings} (registered unless noted). Its two-step cost differs from the clean-scene cost by −0.2 points {[}−2.6, +2.3{]}. Of the 36 lines excluded in both groups, 35 opened with lighting different from the list recording; counting them in gives −1.6 {[}−3.4, +0.2{]} (check fixed before outcomes were seen).

\subsection{Re-noise-and-label: details}\label{app:K}

\apphead{app:K.1}{What the correction changes in the code.} In the one-step setting (one unguided video step, two action steps), before the forward pass that writes the video into the action pathway's cache, re-noise-and-label replaces the one-step prediction \(\hat x\) by 0.375 \(\hat x\) + 0.625 ε′ with freshly drawn Gaussian noise ε′ and gives that pass the timestep label 0.625 instead of the clean label 0. The action pathway reads the keys and values of every self-attention layer computed in that pass, not the cached latent itself (Appendix~\ref{app:M}). \apphead{app:K.2}{The σ = 0 special case.} At σ = 0 re-noise-and-label reduces to the released procedure.

\apphead{app:K.3}{When σ = 0.625 was fixed.} The value was fixed in the registration of the first randomized run, before any run with re-noising existed in randomized scenes. The registration gives two reasons. First, in the released training code the conditioning video is noise-augmented with probability one half, at levels between 0 and 0.833 that are labelled truthfully, so 0.625 lies inside the training range; it is also the median of these levels (among the noised half, P(σ ≤ s) = 2s / (5 − 4s): exactly 50\% at 0.625), which was worked out after the value was fixed. Second, our reconstruction of the LingBot-VA paper's few-step recipe stops at 0.625 and was not worse than the deployed setting in clean scenes (Appendix~\ref{app:I}). Neither reason shows that the action pathway has seen this input in training: there the whole conditioning video is noised together, so a clean history labelled 0 with the current chunk at 0.625 never occurs. For the 28 further tasks (\ref{app:K.7}) the value was fixed again after the noise sweep (\ref{app:K.9}) had been read: the sweep's best-scoring level was 0.833, and 0.625 was kept because the two were not distinguishable (+0.7 {[}−1.3, +2.7{]}).

\apphead{app:K.4}{The randomized registration (20 tasks).} Only the re-noise-and-label arm was run new; the other arms come from earlier batches. Each arm has 1,000 listed episodes (20 tasks × 50 lines of the frozen randomized list, paired by scene seed and instruction); one line fails at scene setup in every arm and is excluded, leaving 999 common lines with no timeouts. Two comparisons had decision rules fixed in advance, re-noise-and-label against the one-step setting and against deployed; Table D2 gives the results.

\textbf{Table D2.} LingBot-VA, randomized scenes, 20 tasks, the 999 lines valid in all four arms.

\begin{longtable}[]{@{}
  >{\raggedright\arraybackslash}p{(\linewidth - 6\tabcolsep) * \real{0.2500}}
  >{\raggedright\arraybackslash}p{(\linewidth - 6\tabcolsep) * \real{0.2500}}
  >{\raggedright\arraybackslash}p{(\linewidth - 6\tabcolsep) * \real{0.2500}}
  >{\raggedright\arraybackslash}p{(\linewidth - 6\tabcolsep) * \real{0.2500}}@{}}
\toprule\noalign{}
\begin{minipage}[b]{\linewidth}\raggedright
Comparison
\end{minipage} & \begin{minipage}[b]{\linewidth}\raggedright
Rates
\end{minipage} & \begin{minipage}[b]{\linewidth}\raggedright
Difference {[}95\% Newcombe{]}
\end{minipage} & \begin{minipage}[b]{\linewidth}\raggedright
Reading
\end{minipage} \\
\midrule\noalign{}
\endhead
\bottomrule\noalign{}
\endlastfoot
Re-noise-and-label − one-step setting & 91.1\% vs 80.5\% & \textbf{+10.6 {[}+7.9, +13.3{]}} & registered: clearly better \\
Re-noise-and-label − deployed & 91.1\% vs 93.6\% & \textbf{−2.5 {[}−4.7, −0.3{]}} & registered: lower than deployed, by less than 5 points \\
Re-noise-and-label − four unguided video steps & 91.1\% vs 92.7\% & −1.6 {[}−3.5, +0.3{]} & descriptive \\
Four unguided video steps − deployed & 92.7\% vs 93.6\% & −0.9 {[}−2.9, +1.1{]} & descriptive \\
One-step setting − deployed & 80.5\% vs 93.6\% & −13.1 {[}−15.8, −10.5{]} & descriptive \\
Two video steps − re-noise-and-label & 92.2\% vs 91.1\% & +1.1 {[}−0.9, +3.1{]} & descriptive, post hoc \\
\end{longtable}

\emph{Hardest-five-task reading.} The five tasks with the largest loss of one video step against four in the randomized decomposition were fixed before this registration was written: blocks\_\allowbreak{}ranking\_\allowbreak{}size, handover\_\allowbreak{}block, blocks\_\allowbreak{}ranking\_\allowbreak{}rgb, place\_\allowbreak{}dual\_\allowbreak{}shoes and move\_\allowbreak{}stapler\_\allowbreak{}pad. Pooled over their 250 common lines, re-noise-and-label scores 80.4\% against 52.0\% for one step and 88.0\% for deployed; against deployed, which played no part in the choice of the five, it is −7.6 {[}−13.8, −1.4{]}.

\apphead{app:K.5}{The clean registration (20 tasks).} Registered before running, with the one-step arm rerun in the same batch (1,000 episodes per arm) and the deployed arm reused from the step-sweep batch. All 1,000 lines are valid in the three arms, with no exclusions or timeouts. Re-noise-and-label minus one step is +0.6 {[}−1.3, +2.5{]} (92.9\% vs 92.3\%): not worse by 3 points (registered). Re-noise-and-label minus deployed is −0.6 {[}−2.6, +1.4{]} (92.9\% vs 93.5\%): not worse by 5 points (registered). In a separate registration on the ten hard tasks in clean scenes, re-noise-and-label was +1.7 {[}−1.3, +4.7{]} over one step.

\apphead{app:K.6}{Frame selection and real frames.} Every registration fixed its frame rule before unblinding: for each named direction of disagreement, take the task with the most such lines and, within it, the smallest such line; frames are descriptive. In randomized scenes the rule picks blocks\_\allowbreak{}ranking\_\allowbreak{}size line 1, whose frames are in Figure 2 of the main text: the one-step setting carries the large block out of view and fails at the 1,200-step limit, and re-noise-and-label succeeds.

\apphead{app:K.7}{The 28 further tasks.} RoboTwin 2.0 has 50 tasks; 30 are outside the 20 used above. Twenty-eight of them run in list mode, ten hard tasks and eighteen others. The remaining two (put\_\allowbreak{}object\_\allowbreak{}cabinet, place\_\allowbreak{}object\_\allowbreak{}scale) judge success by reading the expert demonstration's arm, which the list-mode clients refuse; they are not run. Randomized scenes cover all 28 tasks; clean scenes cover the eighteen others, because the ten hard tasks had already been run in clean scenes at σ = 0.625 in a separate registration. New lists of 50 lines per task and scene were frozen before that scene's main jobs ran. Rules mirrored the 20-task registrations.

\emph{Randomized results (1,400 pairs; all lines valid in all arms, no timeouts, no first-frame failures).} Success is 89.7\% deployed, 77.7\% one step and 86.8\% with re-noise-and-label. Re-noise-and-label minus one step is +9.07 {[}+6.93, +11.23{]}: clearly better (registered). Re-noise-and-label minus deployed is −2.93 {[}−4.91, −0.96{]}: lower than deployed but by less than 5 points (registered). The one-step loss is 12.0 points and re-noise-and-label recovers 9.1 of them.

\emph{Clean results (900 pairs).} Success is 98.3\% deployed, 96.2\% one step and 96.4\% with re-noise-and-label. Re-noise-and-label minus one step is +0.22 {[}−1.27, +1.72{]}: not worse by 3 points (registered). Re-noise-and-label minus deployed is −1.89 {[}−3.23, −0.70{]}: not worse by 5 points (registered); that deployed is better is descriptive only in this registration.

\apphead{app:K.8}{The σ = 0.833 arm on the 28 tasks.} A randomized arm at σ = 0.833 was added after the 0.625 results on these tasks had been read. It runs on the same frozen lists in a later batch, so level and batch are confounded. Result (1,400 pairs, all valid): 87.4\% against 86.8\%, +0.64 {[}−1.22, +2.51{]}: not distinguished from 0.625, and not better than it by 3 points or more (both registered). Descriptively, the 0.833 arm is +9.71 {[}+7.44, +12.00{]} from one step and −2.29 {[}−4.19, −0.40{]} from deployed.

\apphead{app:K.9}{The noise-level sweep (randomized, 20 tasks).} Three new levels (0.3, 0.5, 0.833) and a same-batch rerun of 0.625 were run as one batch, interleaved with the label/noise decomposition of \ref{app:K.10}; all nine arms used here share the same 999 valid lines, with no timeouts. By rules fixed in advance, each level is compared with the one-step arm and with deployed (both across batches) and with the same-batch 0.625 rerun.

\textbf{Table D3.} Re-noise-and-label at four noise levels, randomized scenes, 999 lines. One video step without guidance and two action steps in every row except deployed. ``Recovered'' is the share of the 13.1-point gap between the one-step setting and deployed that the level closes (ratio of point estimates).

\begin{longtable}[]{@{}
  >{\raggedright\arraybackslash}p{(\linewidth - 12\tabcolsep) * \real{0.1429}}
  >{\raggedright\arraybackslash}p{(\linewidth - 12\tabcolsep) * \real{0.1429}}
  >{\raggedright\arraybackslash}p{(\linewidth - 12\tabcolsep) * \real{0.1429}}
  >{\raggedright\arraybackslash}p{(\linewidth - 12\tabcolsep) * \real{0.1429}}
  >{\raggedright\arraybackslash}p{(\linewidth - 12\tabcolsep) * \real{0.1429}}
  >{\raggedright\arraybackslash}p{(\linewidth - 12\tabcolsep) * \real{0.1429}}
  >{\raggedright\arraybackslash}p{(\linewidth - 12\tabcolsep) * \real{0.1429}}@{}}
\toprule\noalign{}
\begin{minipage}[b]{\linewidth}\raggedright
Level σ
\end{minipage} & \begin{minipage}[b]{\linewidth}\raggedright
Success (Wilson 95\%)
\end{minipage} & \begin{minipage}[b]{\linewidth}\raggedright
− one step (across batches)
\end{minipage} & \begin{minipage}[b]{\linewidth}\raggedright
− deployed (across batches)
\end{minipage} & \begin{minipage}[b]{\linewidth}\raggedright
− 0.625 rerun (same batch)
\end{minipage} & \begin{minipage}[b]{\linewidth}\raggedright
Recovered
\end{minipage} & \begin{minipage}[b]{\linewidth}\raggedright
Registered readings
\end{minipage} \\
\midrule\noalign{}
\endhead
\bottomrule\noalign{}
\endlastfoot
0 (clean label; one-step setting) & 80.5\% {[}77.9, 82.8{]} & --- & −13.1 {[}−15.8, −10.5{]} & −10.8 {[}−13.4, −8.2{]} & --- & --- \\
0.3 & 87.6\% {[}85.4, 89.5{]} & \textbf{+7.1 {[}+4.6, +9.6{]}} & −6.0 {[}−8.4, −3.7{]} & −3.7 {[}−5.9, −1.6{]} & 54\% & see text \\
0.5 & 88.9\% {[}86.8, 90.7{]} & \textbf{+8.4 {[}+5.7, +11.1{]}} & −4.7 {[}−6.9, −2.5{]} & −2.4 {[}−4.5, −0.3{]} & 64\% & see text \\
0.625 (same-batch rerun) & 91.3\% {[}89.4, 92.9{]} & +10.8 {[}+8.2, +13.4{]} & --- & --- & 82\% & --- \\
0.833 & 92.0\% {[}90.1, 93.5{]} & \textbf{+11.5 {[}+8.7, +14.3{]}} & −1.6 {[}−3.7, +0.4{]} & +0.7 {[}−1.3, +2.7{]} & 88\% & see text \\
Reference: 0.625, first run & 91.1\% & +10.6 & −2.5 & --- & --- & (\ref{app:K.4}) \\
Reference: two / four unguided video steps & 92.2\% / 92.7\% & --- & --- & --- & --- & --- \\
Reference: deployed & 93.6\% & --- & --- & --- & --- & --- \\
\end{longtable}

\emph{Registered readings.} Each of the three new levels (0.3, 0.5, 0.833) is better than the one-step setting. Against deployed: at 0.3 and at 0.5 deployed is better and the 5-point margin is undetermined; 0.833 is not worse than deployed by 5 points, and ``deployed better'' is not established. Against the same-batch 0.625 rerun: 0.625 is higher than 0.3; 0.5 and 0.833 are not distinguishable from it. For 0.5 against 0.625 the interval excludes 0, but the tests fixed in advance disagree after correction, so the registered result is ``not distinguishable''.

\apphead{app:K.10}{Label / noise decomposition and truncated two-step equivalence.} A registered decomposition in randomized scenes (20 tasks, 999 common lines), all arms in one batch with the noise sweep, separates the added noise from the change of label. The truncated arm runs only the first Euler update of the two-step video schedule σ = (1, 0.8333) and writes the result into the cache labelled 0.8333: \(x_{0.833}\) = 0.8333 x₁ + 0.1667 \(\hat x\), where x₁ is the initial noise and \(\hat x\) = x₁ − v the one-step prediction. If \(\hat x\) does not depend on x₁ (Proposition 1), this has the same law as re-noise-and-label at 0.833 with fresh noise (0.167 \(\hat x\) + 0.833 ε′).

\textbf{Table D4.} Label / noise decomposition, randomized scenes, 999 lines, one batch (except deployed). One video step without guidance and two action steps unless stated.

\begin{longtable}[]{@{}
  >{\raggedright\arraybackslash}p{(\linewidth - 6\tabcolsep) * \real{0.3800}}
  >{\raggedright\arraybackslash}p{(\linewidth - 6\tabcolsep) * \real{0.3800}}
  >{\raggedright\arraybackslash}p{(\linewidth - 6\tabcolsep) * \real{0.1100}}
  >{\raggedright\arraybackslash}p{(\linewidth - 6\tabcolsep) * \real{0.1300}}@{}}
\toprule\noalign{}
\begin{minipage}[b]{\linewidth}\raggedright
Arm
\end{minipage} & \begin{minipage}[b]{\linewidth}\raggedright
Cached content
\end{minipage} & \begin{minipage}[b]{\linewidth}\raggedright
Label
\end{minipage} & \begin{minipage}[b]{\linewidth}\raggedright
Success
\end{minipage} \\
\midrule\noalign{}
\endhead
\bottomrule\noalign{}
\endlastfoot
One-step setting (same-batch rerun) & one-step prediction & 0 & 80.9\% \\
Re-noising alone & re-noised to 0.625 & 0 & \textbf{5.4\%} \\
Label alone (no noise added) & one-step prediction, unchanged & 0.625 & \textbf{87.6\%} \\
Re-noise-and-label, 0.625 (same batch) & re-noised to 0.625 & 0.625 & 91.3\% \\
Truncated two-step schedule & stopped at 0.833 with the original noise & 0.833 & 92.1\% \\
Re-noise-and-label, 0.833 (same batch) & re-noised to 0.833 with fresh noise & 0.833 & 92.0\% \\
Deployed (earlier batch) & --- & --- & 93.6\% \\
\end{longtable}

The label alone minus one step is +6.7 {[}+4.0, +9.4{]}, and re-noise-and-label minus the label alone is +3.7 {[}+1.5, +5.9{]}: the label carries most of the gain and the noise adds on top of it (both registered). The re-noising alone minus one step is −75.5 {[}−78.0, −72.6{]} (registered). Truncation minus re-noise-and-label at 0.833 is +0.1 {[}−2.0, +2.2{]}: equivalent within 3 points (registered). Truncation minus one step is +11.2 {[}+8.6, +13.9{]}: clearly better. Of the 12.7-point one-step loss in this batch, the label alone recovers 6.7 and label plus noise 10.4.

\emph{Reading.} The gain of the label does not require the label to be true: 0.625 on an un-noised estimate is as untrue as 0. What the evidence supports is therefore narrower than ``tell the action the truth'': do not declare the one-step video clean, label it with a non-zero level inside the training range, and add matching noise. As evidence that the one-step video does not depend on the initial noise the truncation equivalence is weak, because at 0.833 only a sixth of the cached chunk is the one-step frame.

\subsection{Content screening and another episode's prediction}\label{app:M}

\textbf{Does the action use the content of the one-step video?} At σ = 0.833 only 16.7\% of the cached latent is the one-step prediction; the rest is fresh noise. Two screenings on the five hardest tasks (\ref{app:K.4}) in randomized scenes replaced it and kept label and noise; the rule, fixed in advance, was a one-sided test at 0.05 against a limit of 10 points, with no multiplicity correction. In the first (Table D5; 250 paired lines per arm, one batch), the latest observation repeated along time and zeros are both −82.8 points from the control, one-sided 95\% bounds {[}−86.37, −78.40{]}: worse by more than 10 points. Re-noising also helps a four-step video (+4.8, one-sided bounds {[}+0.35, +9.28{]}; two-sided 95\% {[}−0.5, +10.2{]}). Neither replacement looks like a natural frame, so the second screening (first 20 lines of each task, 100 paired lines) wrote in another episode's one-step prediction, taken from the next line of the same task at the same chunk index: 16.0\% against 80.0\% with the episode's own, −64.0 points, one-sided 95\% bounds {[}−71.6, −54.0{]}, again worse by more than 10 points. The action therefore uses this episode's own one-step prediction, and at σ = 0.833 re-noise-and-label does not work by making the action ignore the video. It is not shown that the action reads the predicted motion: the current-frame content is outside the training distribution, and another episode's prediction is also inconsistent with this episode's history. Limit: both are screenings on five tasks selected where one video step loses most, with the control shared among comparisons.

\textbf{Table D5.} Content screening: five hardest tasks, randomized scenes, 250 lines per arm, one batch.

\begin{longtable}[]{@{}
  >{\raggedright\arraybackslash}p{(\linewidth - 8\tabcolsep) * \real{0.2900}}
  >{\raggedright\arraybackslash}p{(\linewidth - 8\tabcolsep) * \real{0.2700}}
  >{\raggedright\arraybackslash}p{(\linewidth - 8\tabcolsep) * \real{0.1000}}
  >{\raggedright\arraybackslash}p{(\linewidth - 8\tabcolsep) * \real{0.1200}}
  >{\raggedright\arraybackslash}p{(\linewidth - 8\tabcolsep) * \real{0.2200}}@{}}
\toprule\noalign{}
\begin{minipage}[b]{\linewidth}\raggedright
Arm
\end{minipage} & \begin{minipage}[b]{\linewidth}\raggedright
16.7\% content written into the cache
\end{minipage} & \begin{minipage}[b]{\linewidth}\raggedright
Label
\end{minipage} & \begin{minipage}[b]{\linewidth}\raggedright
Success
\end{minipage} & \begin{minipage}[b]{\linewidth}\raggedright
Mean steps per episode
\end{minipage} \\
\midrule\noalign{}
\endhead
\bottomrule\noalign{}
\endlastfoot
Control: re-noise-and-label at 0.833 & one-step prediction & 0.833 & \textbf{82.8\%} & 380 \\
Four video steps, re-noised & four-step prediction & 0.833 & 84.8\% & 366 \\
Four video steps, clean label & four-step prediction (not re-noised) & 0 & 80.0\% & 382 \\
Current-frame content & latest observation, repeated & 0.833 & \textbf{0.0\%} & 840 (all at the step limit) \\
Zero content & zeros & 0.833 & \textbf{0.0\%} & 840 (all at the step limit) \\
No video step (descriptive) & pure noise & 1.0 & 52.8\% & 563 \\
\end{longtable}

\subsection{Uncertainty probe}\label{app:Q}

\apphead{app:Q.1}{Question and design.} If one step from pure noise returns the conditional mean, reading it as a sample should cost more where the future is more uncertain (§5, Proposition 1). The registered probe runs LingBot-VA with four unguided video steps and two action steps and, at every chunk, draws at the same state five four-step videos with different initial noises (one is executed) and five one-step videos from the same five noises. Episodes: the 20 main tasks in both scene types, the 6th to 15th lines of each list (400 episodes, one excluded by rule), and the ten hard tasks in clean scenes, the first five lines (50 episodes). The spread U is the variance of the five four-step latents, averaged over elements and chunks and, in logarithm, per task and scene; the schedule ends with a jump from 0.625 to 0, so U contains only the uncertainty settled before 0.625. The one-step loss is four-step minus one-step success on the same lines, from earlier runs.

\apphead{app:Q.2}{Spread and one-step loss (registered).} The three tests are in Table D6. The outcomes were already known and only the predictor (U) was new: a retrospective test with a pre-set rule, not a blind one.

\textbf{Table D6.} Registered tests (the 20 main tasks). Bootstrap intervals resample tasks and are descriptive.

\begin{longtable}[]{@{}
  >{\raggedright\arraybackslash}p{(\linewidth - 8\tabcolsep) * \real{0.0900}}
  >{\raggedright\arraybackslash}p{(\linewidth - 8\tabcolsep) * \real{0.4400}}
  >{\raggedright\arraybackslash}p{(\linewidth - 8\tabcolsep) * \real{0.2200}}
  >{\raggedright\arraybackslash}p{(\linewidth - 8\tabcolsep) * \real{0.1100}}
  >{\raggedright\arraybackslash}p{(\linewidth - 8\tabcolsep) * \real{0.1400}}@{}}
\toprule\noalign{}
\begin{minipage}[b]{\linewidth}\raggedright
Test
\end{minipage} & \begin{minipage}[b]{\linewidth}\raggedright
Question
\end{minipage} & \begin{minipage}[b]{\linewidth}\raggedright
Statistic {[}bootstrap 95\%{]}
\end{minipage} & \begin{minipage}[b]{\linewidth}\raggedright
One-sided p
\end{minipage} & \begin{minipage}[b]{\linewidth}\raggedright
Reading
\end{minipage} \\
\midrule\noalign{}
\endhead
\bottomrule\noalign{}
\endlastfoot
First & Randomized scenes: do tasks with larger four-step spread lose more with one video step? & Spearman 0.516 {[}0.05, 0.83{]} & 0.011 & established \\
Second & Does it hold after partialling out arm motion measured by end-effector displacement? & partial Spearman 0.548 {[}0.07, 0.82{]} & 0.008 & established \\
Third & Do tasks whose spread grows more from clean to randomized scenes also lose more additional points? & Spearman −0.111 {[}−0.50, 0.30{]} & 0.68 & not established \\
\end{longtable}

\emph{Why the result is discounted: motion in the image predicts better.} The latent motion Mv of a chunk (mean-square change of the real chunk's latent relative to the last frame seen before it) correlates with the randomized one-step loss at 0.83, more than the spread (0.52) or the end-effector motion (0.68), and partialling Mv out leaves the spread only 0.19. Between the scene types the direction is reversed: the randomized spread is 1.46 times the clean spread on average, while Mv is about 17\% smaller, and the randomized loss is much larger (12.2 against 1.6 points). The two cannot be separated across tasks: E‖x − x\_\allowbreak{}prev‖² = ‖E x − x\_\allowbreak{}prev‖² + tr Var x, so image change contains the uncertainty term.

\apphead{app:Q.3}{Is the one-step output a mean?} It is nearly a fixed picture, but not the four-step mean (main tasks, 3,295 chunks; 95\% intervals from resampling episodes). Across initial noises its variance is 6--11\% of the variance between four-step samples; by the thresholds fixed in advance it is approximately independent of the initial noise (0.091 {[}0.083, 0.09998{]}, upper bound below 0.10; in clean scenes alone, 0.107 {[}0.097, 0.119{]}, above). The assumption of the truncation test (\ref{app:K.10}), that \(\hat x\) does not depend on the initial noise, holds approximately. The squared bias against the four-step mean is 0.288 {[}0.2629, 0.3168{]} times the four-step variance, about half a standard deviation and a part that re-noising cannot remove; whether the one-step output or the mean of four-step samples is off the conditional mean, this measure cannot say.

\apphead{app:Q.4}{A prediction fixed in advance for ten hard tasks (not established).} The order of the ten hard tasks by spread, written down before their one-step losses were unblinded (deployed setting against one unguided video step with two action steps; 100 paired lines per task), is not shown to predict those losses: Spearman −0.042 (task bootstrap {[}−0.67, 0.73{]}; one-sided permutation p 0.557). The power is about 0.35 (at a true correlation of 0.6), so the test says little.

\section{Guidance at one video step and zero video steps}\label{app:J}

Measurements in this appendix are descriptive unless marked registered.

\textbf{Guidance at one video step.} One guided LingBot-VA video step loses many points against the same step without guidance (§5; step sweep in Appendix~\ref{app:I}). In an inference-only probe on demonstration videos, the frame shift caused by guidance (guidance 5 vs 1, same noise) is at one step 2.4 times {[}2.2, 2.6{]} its four-step value. In closed loop the loss follows the dose (the guidance contrasts of the step sweep, Appendix~\ref{app:I}); weaker guidance thus avoids the loss, but that the frame shift itself causes it is not shown.

\emph{The guidance-shift probe, further registered readings.} The prediction that guidance moves the clean-sample estimate toward the true frame at lower noise fails in LingBot-VA. One guided step worsens the open-loop action error about 4 times as much as four guided steps; the registered rule, which required no harm at four steps, is not met because four steps also harm slightly (+0.00025 {[}0.00001, 0.00054{]}).

\textbf{Zero video steps.} Skipping video denoising, so that the video latents stay pure noise and enter LingBot-VA's cache with their true noise level while the actions (two steps) are conditioned on them, changes success by −11.0 {[}−14.7, −7.4{]} on the first 25 lines of the 20 tasks (500 pairs, descriptive; Appendix~\ref{app:I}) and −7.1 {[}−9.2, −5.0{]} over all 50 RoboTwin tasks, pooling three runs on different task sets. Twenty tasks lose nothing and 9 lose more than 20 points.

\subsection{Further detail: guidance at one step}\label{app:J.1}

In a registered decoding of the first predicted chunk at 20 states (one per task), a colour transform fitted to the whole image explains a median of 2\% of the guided-minus-unguided difference (8\% with one transform per camera; at no state 50\% or more), and neither guidance rescaling \citep{lin2024common} nor APG \citep{sadat2025apg} brings the decoded frame back towards the unguided one (median pull-back −0.026 and −0.033).

\begin{figure}[!htbp]\centering \includegraphics[width=0.85\textwidth]{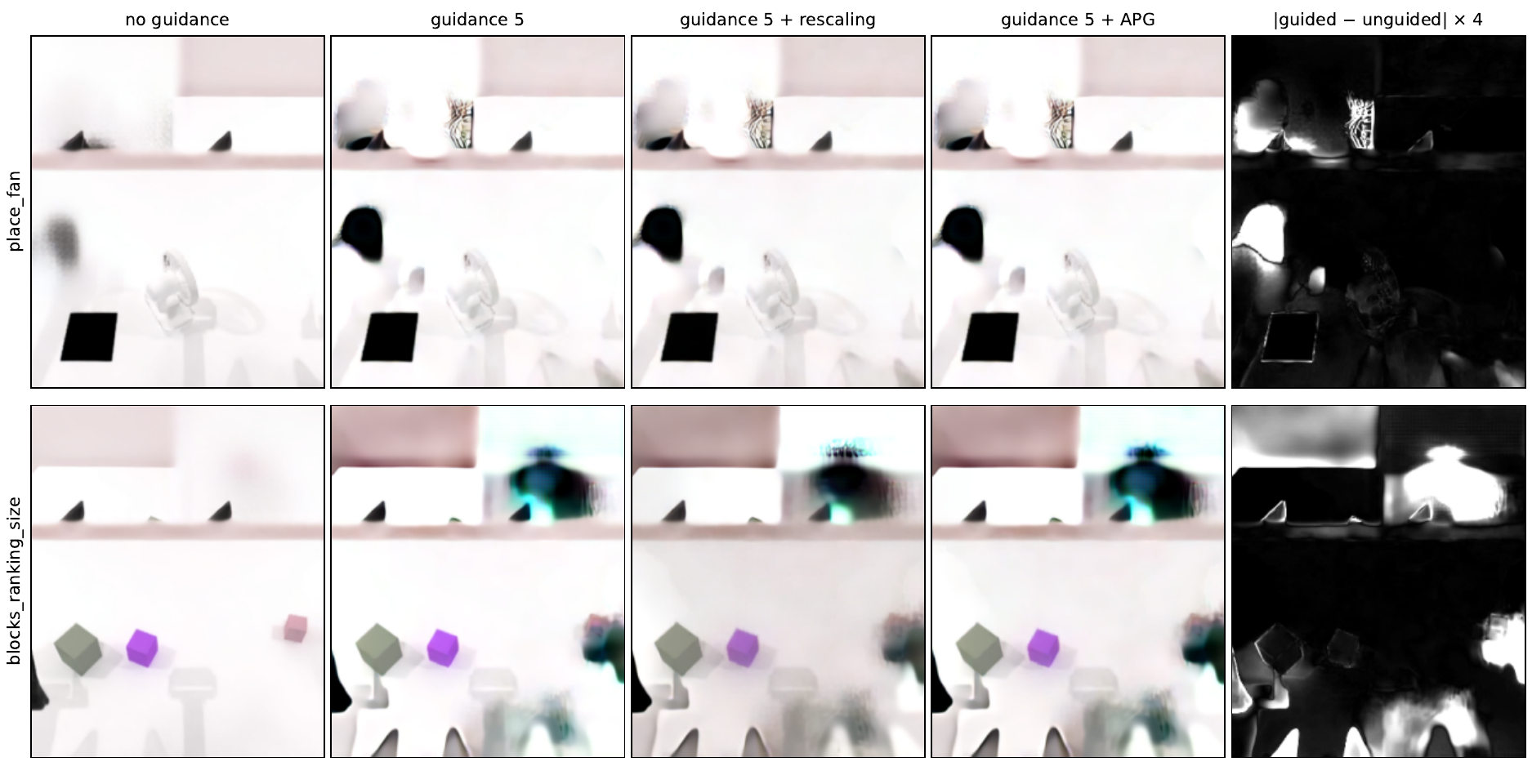}\par\vspace{4pt}\begin{minipage}{\textwidth}\small \textbf{Figure E1.} One LingBot-VA video step, decoded: last predicted frame of the first chunk (wrist cameras above, head camera below) at two of the 20 registered states, with the same initial noise in every column. Without guidance the gripper is a blur; guidance 5 draws it sharp and in another place (place\_\allowbreak{}fan) or draws an arm entering the scene (blocks\_\allowbreak{}ranking\_\allowbreak{}size); rescaling and APG leave the guided frame almost unchanged. Right: absolute difference between the guided and unguided frames, ×4.\end{minipage}\end{figure}

\section{One-step actions: the noise copy and the start label}\label{app:H}

\textbf{Table F1.} One-step actions: task success of the multi-step reference, one action step as released, the noise cancelled, the starting level adjusted, and a distilled student, on the number of episodes in brackets (batches and pairing: Appendix~\ref{app:A}). LingBot-VA, clean: one unguided video step in every setting; randomized: re-noise-and-label in every setting. Adjusting the starting level changes no computation: in Fast-WAM's clean scenes ten steps take 0.376 s of inference per second of robot motion, one step 0.098 s and RealtimeWAM 0.100 s.

{\footnotesize\noindent\begin{tabularx}{\textwidth}{Y{1.13}Y{1.27}Y{0.79}Y{0.89}Y{1.04}Y{0.88}}
\toprule
Model, scenes & Multi-step reference & One step & Noise cancelled & Starting level & Distilled student \\
\midrule
Fast-WAM, clean & ten steps 93.4\% (500); 94.3\% (1,000) & 68.4\% (500) & 85.0\% (500) & 992: 92.2\% (500); 91.1\% (1,000) & RealtimeWAM 94.4\% (1,000) \\
Fast-WAM, randomized & ten steps 93.4\% (499) & 71.9\% (499) & 83.2\% (499) & 992: 91.2\% (499) & not tested \\
Fast-WAM, LIBERO & ten steps 97.3\% (1,000) & 95.9\% (1,000) & not run & 992: 96.3\% (1,000) & RealtimeWAM 96.8\% (1,000) \\
LingBot-VA, clean & two action steps 90.4\% (1,000; 500) & 64.4\% (1,000) & 83.9\% (1,000); 84.8\% (500) & 0.95: 86.4\% (500) & --- \\
LingBot-VA, randomized, with re-noise-and-label & two action steps 91.8\% (999) & not run & 80.9\% (999) & 0.95: 86.8\% (499) & --- \\
\bottomrule
\end{tabularx}}

\textbf{Table F2.} One-step actions: paired differences in success points with 95\% Newcombe intervals, for the settings of Table F1. Each cell is the remedy of its row minus the setting of its column, on the lines the two share (500 or 1,000 in clean scenes, 499 or 999 in randomized scenes); the paragraphs below give the decisions of the rules fixed in advance. LingBot-VA's multi-step reference is two action steps. ---: not paired. Marks as in Appendix~\ref{app:A}.

\begin{longtable}[]{@{}
  >{\raggedright\arraybackslash}p{(\linewidth - 10\tabcolsep) * \real{0.1667}}
  >{\raggedright\arraybackslash}p{(\linewidth - 10\tabcolsep) * \real{0.1667}}
  >{\raggedright\arraybackslash}p{(\linewidth - 10\tabcolsep) * \real{0.1667}}
  >{\raggedright\arraybackslash}p{(\linewidth - 10\tabcolsep) * \real{0.1667}}
  >{\raggedright\arraybackslash}p{(\linewidth - 10\tabcolsep) * \real{0.1667}}
  >{\raggedright\arraybackslash}p{(\linewidth - 10\tabcolsep) * \real{0.1667}}@{}}
\toprule\noalign{}
\begin{minipage}[b]{\linewidth}\raggedright
Model, scenes
\end{minipage} & \begin{minipage}[b]{\linewidth}\raggedright
Remedy
\end{minipage} & \begin{minipage}[b]{\linewidth}\raggedright
Minus one step
\end{minipage} & \begin{minipage}[b]{\linewidth}\raggedright
Minus copy cancelled
\end{minipage} & \begin{minipage}[b]{\linewidth}\raggedright
Minus two action steps
\end{minipage} & \begin{minipage}[b]{\linewidth}\raggedright
Minus ten steps
\end{minipage} \\
\midrule\noalign{}
\endhead
\bottomrule\noalign{}
\endlastfoot
Fast-WAM, clean & copy cancelled & +16.6 {[}+12.3, +20.9{]}†‡ & & --- & −8.4 {[}−11.8, −5.2{]}†‡ \\
& start label 992 & +23.8 {[}+19.5, +28.1{]}† & +7.2 {[}+4.0, +10.6{]}†‡ & −1.9 {[}−3.7, −0.2{]}†‡ & −3.2 {[}−5.1, −1.3{]}† \\
Fast-WAM, randomized & copy cancelled & +11.2 {[}+7.0, +15.4{]} & & −8.8 {[}−12.2, −5.6{]}†‡ & −10.2 {[}−13.7, −6.8{]}‡ \\
& start label 992 & +19.2 {[}+15.2, +23.3{]}† & +8.0 {[}+4.6, +11.5{]}†‡ & −0.6 {[}−2.4, +1.2{]}† & −2.2 {[}−4.1, −0.4{]}† \\
LingBot-VA, clean & copy cancelled & +19.5 {[}+16.4, +22.5{]} & & −6.5 {[}−8.9, −4.1{]} & \\
& start label 0.95 & --- & +1.6 {[}−1.8, +5.0{]} & −4.0 {[}−7.3, −0.7{]} & \\
LingBot-VA, randomized, with re-noise-and-label & copy cancelled & not run & & −10.9 {[}−13.5, −8.4{]} & \\
& start label 0.95 & not run & +6.0 {[}+2.4, +9.7{]}† & −5.4 {[}−8.7, −2.2{]}† & \\
\end{longtable}

\begin{figure}[!htbp]\centering \includegraphics[width=0.55\textwidth]{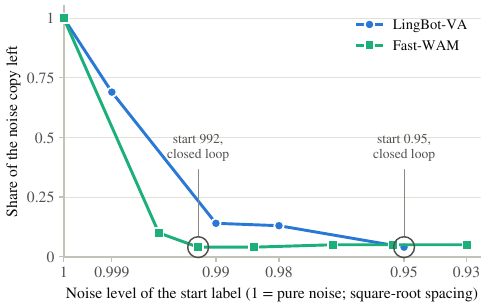}\par\vspace{4pt}\begin{minipage}{\textwidth}\small \textbf{Figure F1.} The copy of the input noise that a one-step action keeps, by the noise level of the label at which the step starts: the share of the copy left, relative to the released start at the pure-noise label (offline, clean scenes, 40 episodes per model; Tables F3, F4). Circled: the start labels run in closed loop, 992 in Fast-WAM and 0.95 in LingBot-VA (Table F1). The horizontal axis is spaced by the square root of the distance from the pure-noise label.\end{minipage}\end{figure}

\subsection{The noise copy in one-step actions and the start label}\label{app:H.1}

\textbf{Leak cancellation and zero initial noise in Fast-WAM} (registered). In randomized scenes (499 lines) cancelling the copy is +11.2 {[}+7.0, +15.4{]} from one step as deployed, and the test fixed in advance holds. Starting the single step from zero initial noise, which removes the copy by construction, failed as a remedy: in clean scenes (500 lines) it scores 73.8\%, +5.4 {[}+0.9, +9.9{]} over one step as deployed, and in randomized scenes 67.5\%, −4.4 {[}−9.0, +0.2{]} from one step.

\textbf{The leak and zero initial noise in LingBot-VA's action pathway} (registered). Offline, LingBot-VA's one-step action also contains a copy of its initial noise: the coefficient's median over the position channels is −0.0148 (Fast-WAM −0.0218), the copy explains about 85\% of the noise-dependent part of the one-step output, and at two action steps it nearly vanishes (coefficient −0.0004, 2\% explained). In closed loop (clean scenes, 1,000 pairs per arm, one batch; one unguided video step in every arm, re-noise-and-label not applied), the leak cancelled scores 83.9\% and zero initial noise 37.3\%. By the tests fixed in advance, one step loses against two steps, −26.0 {[}−29.0, −22.9{]}; cancelling the leak recovers 75\% {[}67\%, 84\%{]} of the loss; zero initial noise does not help, −27.1 {[}−30.2, −23.9{]} from one step.

\textbf{The start label of LingBot-VA's one-step action} (registered; offline, clean scenes). One action step computes x − σ v(x, t) from pure noise x = ε, at σ = 1 and timestep 1000 when deployed, so the output carries the copy c ε with c = 1 − σ b, where b is the network's gain on its input noise; at the calibrated gain b = 1/σ the copy vanishes. Relative to its mean, the weight of LingBot-VA's action loss is 0 at 1000, 0.005 at 999, 0.05 at 990, 0.10 at 980 and 0.24 at 950. We started the single step at lower labels of the training grid, with σ equal to the label over 1000 and the input still pure noise; at 980 and 950 also with the input scaled to σ ε. κ = 1 − c / c⁰ is the share of the way from the gain at 1000 (κ = 0; c⁰ is the copy that gain would leave at that label) to the calibrated gain (κ = 1).

By the categories fixed in advance (301 states of 40 episodes, hand-position channels), 950 is calibrated, κ = 1.00 {[}1.00, 1.01{]}, and 999 and 990 are part of the way (Table F4); no label below 0.95 was tested.

\textbf{The start label of Fast-WAM's one-step action} (registered; offline, clean scenes). The same test for Fast-WAM, whose action-loss weight is also exactly 0 at timestep 1000, with the ten-step output as the reference. Fast-WAM passes the timestep to the network in bf16, which near 1000 holds only multiples of 4, so a label of 999 reaches the network as 1000 and the tested labels are multiples of 4.

\textbf{Table F3.} Fast-WAM, start label of the one-step action (offline, clean scenes, 334 states of 40 episodes; the 12 arm-joint channels; 95\% intervals from 2,000 resamples of the episodes, widened for the 16 shared noises; σ′ = bf16(t/1000)).

\begin{longtable}[]{@{}
  >{\raggedright\arraybackslash}p{(\linewidth - 14\tabcolsep) * \real{0.1250}}
  >{\raggedright\arraybackslash}p{(\linewidth - 14\tabcolsep) * \real{0.1250}}
  >{\raggedright\arraybackslash}p{(\linewidth - 14\tabcolsep) * \real{0.1250}}
  >{\raggedright\arraybackslash}p{(\linewidth - 14\tabcolsep) * \real{0.1250}}
  >{\raggedright\arraybackslash}p{(\linewidth - 14\tabcolsep) * \real{0.1250}}
  >{\raggedright\arraybackslash}p{(\linewidth - 14\tabcolsep) * \real{0.1250}}
  >{\raggedright\arraybackslash}p{(\linewidth - 14\tabcolsep) * \real{0.1250}}
  >{\raggedright\arraybackslash}p{(\linewidth - 14\tabcolsep) * \real{0.1250}}@{}}
\toprule\noalign{}
\begin{minipage}[b]{\linewidth}\raggedright
Start label (σ′)
\end{minipage} & \begin{minipage}[b]{\linewidth}\raggedright
1000 (1)
\end{minipage} & \begin{minipage}[b]{\linewidth}\raggedright
996 (0.9961)
\end{minipage} & \begin{minipage}[b]{\linewidth}\raggedright
992 (0.9922)
\end{minipage} & \begin{minipage}[b]{\linewidth}\raggedright
984 (0.9844)
\end{minipage} & \begin{minipage}[b]{\linewidth}\raggedright
968 (0.9688)
\end{minipage} & \begin{minipage}[b]{\linewidth}\raggedright
952 (0.9531)
\end{minipage} & \begin{minipage}[b]{\linewidth}\raggedright
928 (0.9297)
\end{minipage} \\
\midrule\noalign{}
\endhead
\bottomrule\noalign{}
\endlastfoot
Copy coefficient c & −0.0216 {[}−0.0218, −0.0214{]} & −0.0021 {[}−0.0023, −0.0019{]} & −0.0008 {[}−0.0010, −0.0007{]} & −0.0008 {[}−0.0009, −0.0006{]} & −0.0011 {[}−0.0012, −0.0009{]} & −0.0010 {[}−0.0012, −0.0008{]} & −0.0010 {[}−0.0012, −0.0008{]} \\
Share of the copy left (size) & 1 & 0.10 & 0.04 & 0.04 & 0.05 & 0.05 & 0.05 \\
Network gain b on the input noise & 1.0216 & 1.0060 & 1.0087 & 1.0166 & 1.0333 & 1.0502 & 1.0767 \\
Calibrated gain 1/σ′ & 1 & 1.0039 & 1.0079 & 1.0159 & 1.0323 & 1.0492 & 1.0756 \\
κ (0: as at 1000; 1: calibrated) & --- & 0.881 {[}0.872, 0.890{]} & 0.938 {[}0.925, 0.950{]} & 0.864 {[}0.836, 0.891{]} & 1.102 {[}1.083, 1.121{]} & 1.038 {[}1.031, 1.045{]} & 1.020 {[}1.017, 1.024{]} \\
\end{longtable}

By the categories fixed in advance, every label from 996 down to 928 is calibrated. Fast-WAM's excess gain on its input noise, 2.2\% at 1000, is confined to the endpoint; the small copy that remains from 992 to 928, c between −0.0008 and −0.0011, is not explained.

\textbf{Table F4.} The start label of the one-step action in the two models (offline, clean scenes). Channels and units differ (LingBot-VA: hand position; Fast-WAM: 12 arm-joint targets, z-scored), so only the ratios (share left, κ) compare across rows of different models.

\begin{longtable}[]{@{}
  >{\raggedright\arraybackslash}p{(\linewidth - 4\tabcolsep) * \real{0.3333}}
  >{\raggedright\arraybackslash}p{(\linewidth - 4\tabcolsep) * \real{0.3333}}
  >{\raggedright\arraybackslash}p{(\linewidth - 4\tabcolsep) * \real{0.3333}}@{}}
\toprule\noalign{}
\begin{minipage}[b]{\linewidth}\raggedright
\end{minipage} & \begin{minipage}[b]{\linewidth}\raggedright
Fast-WAM
\end{minipage} & \begin{minipage}[b]{\linewidth}\raggedright
LingBot-VA
\end{minipage} \\
\midrule\noalign{}
\endhead
\bottomrule\noalign{}
\endlastfoot
Copy c and gain b at 1000 & −0.0216; 1.0216 & −0.0148; 1.0147 \\
Next label below 1000 & 996 (σ′ 0.9961): share left 0.10, κ 0.88, calibrated & 999 (σ 0.999): share left 0.69, κ 0.26, part of the way \\
About 1\% below & 992 (0.9922): 0.04, κ 0.94, calibrated & 990 (0.99): 0.14, κ 0.57, part of the way \\
About 2\% below & 984 (0.9844): 0.04, κ 0.86, calibrated & 980 (0.98): 0.13, κ 1.34, past calibrated \\
About 5\% below & 952 (0.9531): 0.05, κ 1.04, calibrated & 950 (0.95): 0.04, κ 1.00, calibrated \\
Action-loss weight about 1\% below 1000, relative to its mean & 0.04--0.05 at 992 (time shift 1 or 5) & 0.05 at 990 \\
\end{longtable}

At labels of similar loss weight, Fast-WAM's 992 and LingBot-VA's 990, Fast-WAM is already calibrated and LingBot-VA is not, so a small loss weight in that band does not on its own explain the difference; we tested no cause.

\textbf{Table F5.} Fast-WAM, offline distance of the one-step output from the mean of the ten-step outputs (12 arm-joint channels, z-scored units; root mean square over the executed steps per state, median over the 334 states). Offset: the mean over the 16 noises against the ten-step mean; noise-dependent part: each output against the 16-noise mean.

\begin{longtable}[]{@{}
  >{\raggedright\arraybackslash}p{(\linewidth - 14\tabcolsep) * \real{0.1250}}
  >{\raggedright\arraybackslash}p{(\linewidth - 14\tabcolsep) * \real{0.1250}}
  >{\raggedright\arraybackslash}p{(\linewidth - 14\tabcolsep) * \real{0.1250}}
  >{\raggedright\arraybackslash}p{(\linewidth - 14\tabcolsep) * \real{0.1250}}
  >{\raggedright\arraybackslash}p{(\linewidth - 14\tabcolsep) * \real{0.1250}}
  >{\raggedright\arraybackslash}p{(\linewidth - 14\tabcolsep) * \real{0.1250}}
  >{\raggedright\arraybackslash}p{(\linewidth - 14\tabcolsep) * \real{0.1250}}
  >{\raggedright\arraybackslash}p{(\linewidth - 14\tabcolsep) * \real{0.1250}}@{}}
\toprule\noalign{}
\begin{minipage}[b]{\linewidth}\raggedright
Start
\end{minipage} & \begin{minipage}[b]{\linewidth}\raggedright
1000 (deployed)
\end{minipage} & \begin{minipage}[b]{\linewidth}\raggedright
1000, copy cancelled
\end{minipage} & \begin{minipage}[b]{\linewidth}\raggedright
996
\end{minipage} & \begin{minipage}[b]{\linewidth}\raggedright
992
\end{minipage} & \begin{minipage}[b]{\linewidth}\raggedright
952
\end{minipage} & \begin{minipage}[b]{\linewidth}\raggedright
928
\end{minipage} & \begin{minipage}[b]{\linewidth}\raggedright
928, input scaled
\end{minipage} \\
\midrule\noalign{}
\endhead
\bottomrule\noalign{}
\endlastfoot
Distance & 0.0298 & 0.0204 & 0.0107 & 0.0101 & 0.0096 & 0.0095 & 0.0093 \\
Offset & 0.0199 & --- & 0.0080 & 0.0076 & 0.0071 & 0.0069 & 0.0069 \\
Noise-dependent part & 0.0221 & --- & 0.0071 & 0.0066 & 0.0065 & 0.0064 & 0.0060 \\
\end{longtable}

The last column is the candidate that the offline rule chose. The rule was fixed with the offline analyses: among the settings below label 1000 at which little of the copy is left (the upper end of the interval of its size relative to label 1000 is below 0.2), take the one whose one-step output lies closest, in median, to the mean of the multi-step outputs (two steps in LingBot-VA, ten in Fast-WAM).

\textbf{The start label in LingBot-VA's closed loop} (registered; clean scenes, one batch; the first 25 lines of each task, 500 pairs). Three arms ran, every arm with one unguided video step: one action step started at timestep 950 of the training grid (σ = 0.95) with the input noise scaled to 0.95 ε, the candidate that the offline rule had fixed before this run; one action step with the copy cancelled; and two action steps. By the rules fixed in advance, the start label is not shown better than cancelling the copy, and against two steps the result is undetermined (Table F2).

\textbf{The start label in Fast-WAM's closed loop} (registered; clean scenes). One new arm ran: a single action step labelled 992 instead of 1000, with the input still the pure noise of the released policy. It is paired line by line with arms of earlier batches (Appendix~\ref{app:O.4}; Table F6): ten steps, the RealtimeWAM student and two steps (93.0\%) on lines 0--49 of each task (1,000 pairs), the released one step and the cancelled copy (85.0\%) on lines 0--24 (500 pairs). The offline rule had fixed 928 with the input scaled as the candidate; the plan of this run states the deviation: 992 differs from the released one step in a single number, and offline 992 and the candidate lie 0.0008 apart in distance from the ten-step mean (Table F5), less than the ten-step outputs' own spread of 0.0043. By the rules fixed in advance, the start label is better than the released one step; against ten steps and against the student, −3.3 {[}−5.2, −1.5{]}, ``not worse by 5 points'' does not hold and the other arm is shown to be higher (Table F2). Descriptive: on the 500 pairs the start label recovers a share 0.95 {[}0.87, 1.05{]} of the released one step's 25.0-point loss against ten steps, and the cancelled copy 0.66 {[}0.55, 0.78{]}.

\textbf{The start label in Fast-WAM's closed loop, randomized scenes} (registered). The arm with the start label 992 was rerun in randomized scenes and is paired line by line with arms of earlier batches. On lines 0--49 of each task (999 pairs, because dump\_\allowbreak{}bin\_\allowbreak{}bigbin line 2 fails at scene set-up in every arm) the start label scores 91.2\%, ten steps 93.4\% and two steps 91.8\%; the released one step and the cancelled copy are paired on lines 0--24 (499 pairs). By the rules fixed in advance (Table F2), the start label is better than the released one step; against ten steps ``not worse by 5 points'' holds and ten steps are shown to be higher; against two steps it holds and no difference is shown. Descriptive: on the 499 pairs the start label recovers a share 0.90 {[}0.78, 1.02{]} of the released one step's 21.4-point loss against ten steps, and the cancelled copy 0.52 {[}0.37, 0.66{]}. Real frames of two episodes are in Figure F2.

\begin{figure}[!htbp]\centering \includegraphics[width=0.65\textwidth]{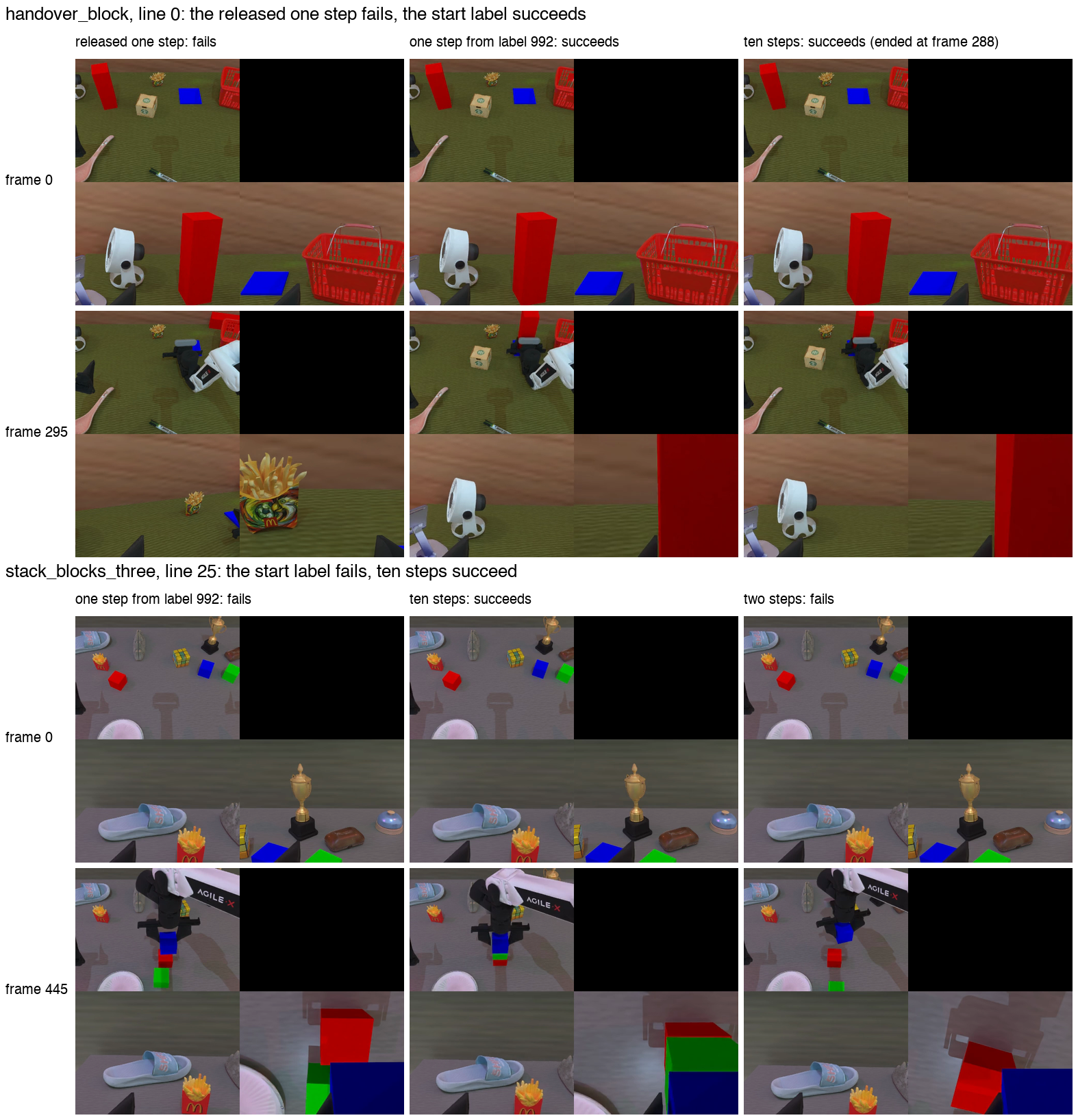}\par\vspace{4pt}\begin{minipage}{\textwidth}\small \textbf{Figure F2.} Fast-WAM, randomized scenes: real frames of one episode per task, the same line in every arm, picked by a rule written before the frames were viewed. Top: handover\_\allowbreak{}block line 0, where the released one step fails and the start label succeeds, at frame 0 and at frame 295, when the start label's episode ends (ten steps ended at frame 288; its last frame is shown). Bottom: stack\_\allowbreak{}blocks\_\allowbreak{}three line 25, where the start label fails and ten steps succeed (two steps fail; the released one step ran only lines 0--24), at frame 0 and at frame 445, when the ten-step episode ends. One frame per environment step.\end{minipage}\end{figure}

\textbf{The fully one-step LingBot-VA} (registered; randomized scenes, one batch). Five arms ran on lines 0--49 of the 20 tasks' frozen randomized lists (Table F7, Appendix~\ref{app:H.3}). By the tests fixed in advance, the fully one-step setting (re-noise-and-label at 0.625, one action step, leak cancelled) is more than 5 points worse than the best training-free setting so far, which has two action steps, −10.9 {[}−13.5, −8.4{]}, and better than the same setting without re-noise-and-label, +9.8 {[}+6.9, +12.7{]}. The average over 16 initial noises, each with its leak cancelled, divides the gap that cancellation leaves, 10.9 points {[}8.5, 13.3{]}: the offset is 5.2 (share 0.48 {[}0.30, 0.67{]}) and the residual noise-dependent part 5.7 {[}3.1, 8.3{]} (0.52 {[}0.33, 0.70{]}). Both differences pass their tests fixed in advance, the shares are descriptive, and the moving average of Table F7 recovers 0.23 {[}−0.02, 0.43{]} of the gap. The copy is about a fifth smaller here than in clean scenes without re-noise-and-label (pooled coefficient, median −0.0121 against −0.0150), so the frozen coefficients subtract about a fifth too much (descriptive).

\textbf{The fully one-step LingBot-VA with the start label instead of leak cancellation} (registered; randomized scenes; lines 0--24 of each task, 499 pairs). One new arm ran: one unguided video step, re-noise-and-label at 0.625 as in Table F7, and one action step started at timestep 950 with the input noise scaled to 0.95 ε, without cancelling the leak. It is paired line by line with arms of the fully one-step run, another batch; LingBot-VA's success in an unchanged setting moves by about 1 point between batches. The start label scores 86.8\%, the fully one-step setting 80.8\% and two action steps 92.2\%. By the rules fixed in advance, the start label beats leak cancellation, +6.0 {[}+2.4, +9.7{]}, and against two action steps the result is undetermined, −5.4 {[}−8.7, −2.2{]}.

\textbf{Re-noise-and-label at one action step in clean scenes} (registered; two new arms in one batch; lines 0--24 of each task, 500 pairs; every arm one unguided video step). With re-noise-and-label, one action step scores 74.8\% and, with the leak cancelled as well (the fully one-step setting), 87.4\%: +12.6 {[}+8.7, +16.5{]}, and the test holds. Across batches, re-noise-and-label adds +9.8 {[}+5.2, +14.3{]} to one action step without leak cancellation (the test holds) and +2.6 {[}−0.9, +6.2{]} to leak cancellation alone (undetermined). Real frames are in Figure F3.

\begin{figure}[!htbp]\centering \includegraphics[width=0.70\textwidth]{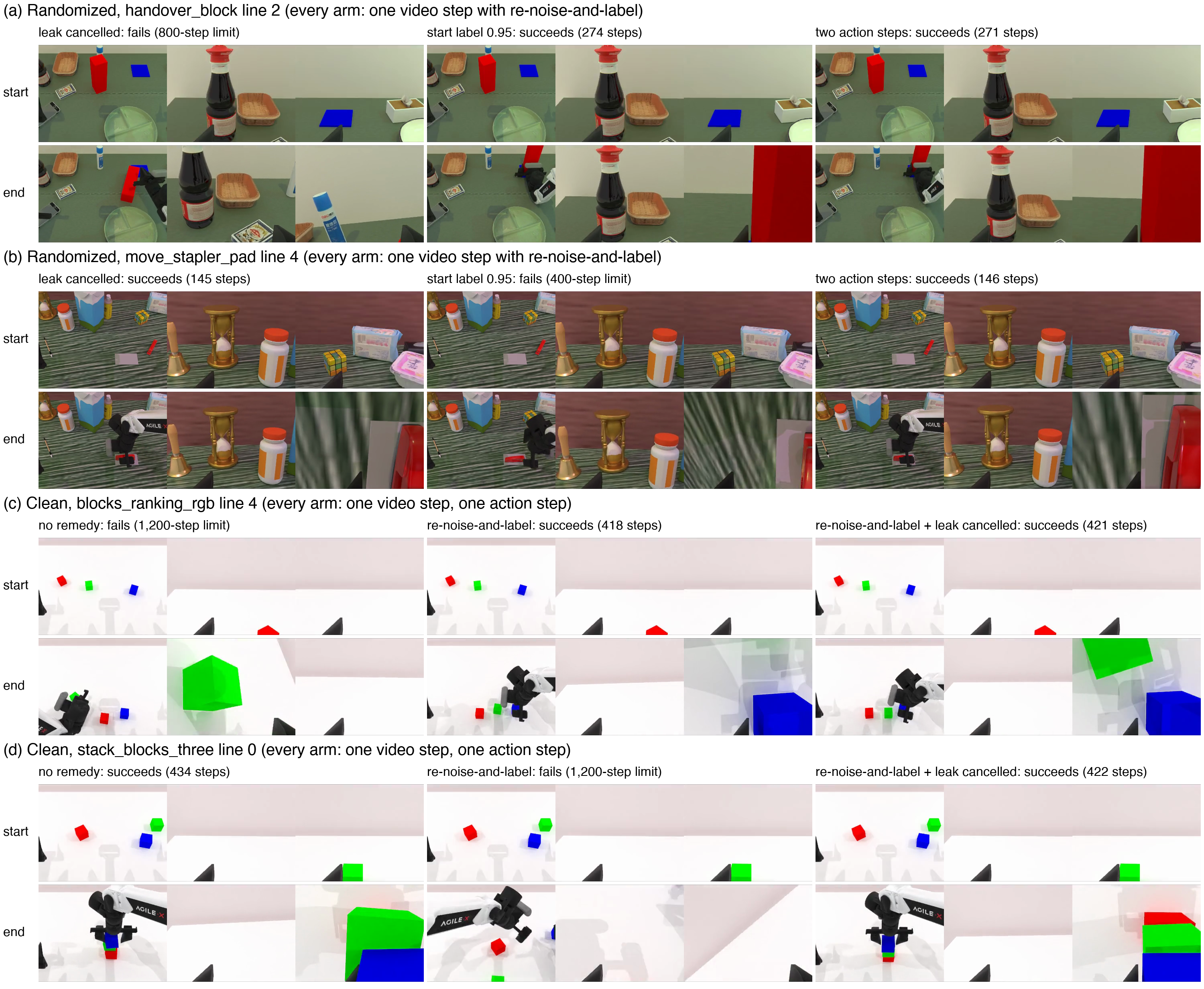}\par\vspace{4pt}\begin{minipage}{\textwidth}\small \textbf{Figure F3.} LingBot-VA, real frames of one episode per case, the same line in every arm, picked by a rule written before the frames were viewed. Each picture shows the head, left-wrist and right-wrist cameras; top row the first frame, bottom row each arm's last frame. (a) Randomized handover\_\allowbreak{}block line 2: leak cancelled fails; the start label and two action steps succeed. (b) Randomized move\_\allowbreak{}stapler\_\allowbreak{}pad line 4: leak cancelled and two action steps succeed; the start label fails. (c) Clean blocks\_\allowbreak{}ranking\_\allowbreak{}rgb line 4: one action step without re-noise-and-label fails; re-noise-and-label without and with cancellation succeeds. (d) Clean stack\_\allowbreak{}blocks\_\allowbreak{}three line 0: one action step without re-noise-and-label succeeds; re-noise-and-label without cancellation fails and with cancellation succeeds.\end{minipage}\end{figure}

\textbf{X-WAM has no comparable leak} (registered reading of an offline analysis). The ratio ρ of the per-step motion that a copy of the noise would add to the normal per-step motion is 0.0034 in X-WAM against 0.722 in Fast-WAM, below the 0.036 fixed in advance as the threshold for ``none'', and the coefficient's median is −0.0009 (Fast-WAM −0.0218).

\subsection{Further detail: one-step actions and their initial noise}\label{app:H.3}

Fast-WAM's one-step output decomposes into the ten-step result, a smooth bias b, and a noise-driven part; 88.5\% of the latter is a linear leak of the initial noise, \(A\varepsilon\) with \(A\approx-0.0218\,I\).

A registered closed-loop intervention, paired with the ten- and one-step settings on the same 500 lines, separates the two parts (Table F6). Its main reading, fixed in advance, divides the 25.0-point one-step loss between jitter and bias by averaging over the two orders in which they can be added to the ten-step setting: jitter's share is 0.65 {[}0.58, 0.74{]}, an interval above one half, so the loss is mainly jitter.

\textbf{Table F6.} Fast-WAM, clean scenes, 500 lines. Jitter: residual leaked noise relative to the one-step setting (1). Inference: seconds per call on one A100.

\begin{longtable}[]{@{}
  >{\raggedright\arraybackslash}p{(\linewidth - 10\tabcolsep) * \real{0.3300}}
  >{\raggedright\arraybackslash}p{(\linewidth - 10\tabcolsep) * \real{0.0900}}
  >{\raggedright\arraybackslash}p{(\linewidth - 10\tabcolsep) * \real{0.1000}}
  >{\raggedright\arraybackslash}p{(\linewidth - 10\tabcolsep) * \real{0.1100}}
  >{\raggedright\arraybackslash}p{(\linewidth - 10\tabcolsep) * \real{0.2500}}
  >{\raggedright\arraybackslash}p{(\linewidth - 10\tabcolsep) * \real{0.1200}}@{}}
\toprule\noalign{}
\begin{minipage}[b]{\linewidth}\raggedright
Arm
\end{minipage} & \begin{minipage}[b]{\linewidth}\raggedright
Bias
\end{minipage} & \begin{minipage}[b]{\linewidth}\raggedright
Jitter
\end{minipage} & \begin{minipage}[b]{\linewidth}\raggedright
Success
\end{minipage} & \begin{minipage}[b]{\linewidth}\raggedright
vs ten steps
\end{minipage} & \begin{minipage}[b]{\linewidth}\raggedright
Inference (s per call)
\end{minipage} \\
\midrule\noalign{}
\endhead
\bottomrule\noalign{}
\endlastfoot
Ten steps (deployed) & none & 0 & 93.4\% & --- & 0.50 \\
One step & yes & 1 & 68.4\% & −25.0 & 0.13 \\
Ten steps + the deployed one-step jitter & none & 1 & 79.6\% & −13.8 {[}−17.6, −10.1{]} & 1.18 \\
One step, 16 noises, leak removed, averaged & yes & ≈0.09 & 87.2\% & −6.2 {[}−9.3, −3.2{]} & 0.72 \\
One step, leak cancelled (\(+0.0218\,\varepsilon\)) & yes & ≈0.34 & 85.0\% & −8.4 {[}−11.8, −5.2{]} & 0.13 \\
One step, 5-step moving average of targets & yes & ≈0.45 & 84.2\% & −9.2 {[}−12.8, −5.8{]} & 0.13 \\
Ten steps, same moving average & none & 0 & 93.8\% & +0.4 {[}−1.8, +2.6{]} & 0.51 \\
\end{longtable}

\textbf{Table F7.} LingBot-VA, randomized scenes, one batch, 999 paired lines; every arm one unguided video step. Leak cancellation subtracts the clean-scene coefficients (one per channel, between −0.0137 and −0.0172), frozen before the run. Roughness: root mean square of the second difference of the executed hand-position targets, median over episodes. Inference: median seconds per video-and-action request on one A100 in one back-to-back timing run.

\begin{longtable}[]{@{}
  >{\raggedright\arraybackslash}p{(\linewidth - 14\tabcolsep) * \real{0.2400}}
  >{\raggedright\arraybackslash}p{(\linewidth - 14\tabcolsep) * \real{0.1050}}
  >{\raggedright\arraybackslash}p{(\linewidth - 14\tabcolsep) * \real{0.0900}}
  >{\raggedright\arraybackslash}p{(\linewidth - 14\tabcolsep) * \real{0.1050}}
  >{\raggedright\arraybackslash}p{(\linewidth - 14\tabcolsep) * \real{0.0900}}
  >{\raggedright\arraybackslash}p{(\linewidth - 14\tabcolsep) * \real{0.1500}}
  >{\raggedright\arraybackslash}p{(\linewidth - 14\tabcolsep) * \real{0.1200}}
  >{\raggedright\arraybackslash}p{(\linewidth - 14\tabcolsep) * \real{0.1000}}@{}}
\toprule\noalign{}
\begin{minipage}[b]{\linewidth}\raggedright
Arm
\end{minipage} & \begin{minipage}[b]{\linewidth}\raggedright
Re-noise-and-label
\end{minipage} & \begin{minipage}[b]{\linewidth}\raggedright
Action steps
\end{minipage} & \begin{minipage}[b]{\linewidth}\raggedright
Leak cancelled
\end{minipage} & \begin{minipage}[b]{\linewidth}\raggedright
Success
\end{minipage} & \begin{minipage}[b]{\linewidth}\raggedright
vs best (two action steps)
\end{minipage} & \begin{minipage}[b]{\linewidth}\raggedright
Roughness (mm)
\end{minipage} & \begin{minipage}[b]{\linewidth}\raggedright
Inference (s per request)
\end{minipage} \\
\midrule\noalign{}
\endhead
\bottomrule\noalign{}
\endlastfoot
Best training-free setting so far & yes & 2 & no & 91.8\% & --- & 1.69 & 0.226 \\
Fully one-step & yes & 1 & yes & 80.9\% & −10.9 {[}−13.5, −8.4{]} & 3.34 & 0.179 \\
Fully one-step without re-noise-and-label & no & 1 & yes & 71.1\% & −20.7 {[}−23.8, −17.7{]} & 3.45 & --- \\
Fully one-step + 5-step moving average of arm targets & yes & 1 & yes & 83.4\% & −8.4 {[}−10.9, −6.0{]} & 1.21 & --- \\
One step from 16 initial noises, each leak cancelled, averaged (not zero cost) & yes & 1 (×16) & yes & 86.6\% & −5.2 {[}−7.4, −3.0{]} & 1.55 & 0.873 \\
\end{longtable}

\section{Cross-Model Generalization}

\subsection{Re-noise-and-label in other models}\label{app:V}\label{app:V.1}

Table G1 lists every model and scene type in which we ran the one-step video with and without re-noise-and-label.

\textbf{Table G1.} Where re-noise-and-label is needed. One-step loss: the one-step video setting minus deployed, within one batch where available (Table A1, Appendix~\ref{app:A.4}); gain: re-noise-and-label minus the one-step setting; 95\% Newcombe intervals where computed. One-step setting: one unguided video step and two action steps, except the ten-action-step row, OpenWAM-α and LD4WAM (ten action steps kept), EasyWAM (eleven kept) and Motus, whose action reads the estimate as clean only in our construction. σ = 0.625, except OpenWAM-α and LD4WAM (0.834) and EasyWAM (5/6), each the median of its training conditioning levels (Appendices~\ref{app:R} and~\ref{app:S}).

\begin{longtable}[]{@{}
  >{\raggedright\arraybackslash}p{(\linewidth - 4\tabcolsep) * \real{0.3333}}
  >{\raggedright\arraybackslash}p{(\linewidth - 4\tabcolsep) * \real{0.3333}}
  >{\raggedright\arraybackslash}p{(\linewidth - 4\tabcolsep) * \real{0.3333}}@{}}
\toprule\noalign{}
\begin{minipage}[b]{\linewidth}\raggedright
Model, scenes (pairs)
\end{minipage} & \begin{minipage}[b]{\linewidth}\raggedright
One-step loss
\end{minipage} & \begin{minipage}[b]{\linewidth}\raggedright
Gain from re-noise-and-label {[}95\% interval{]}
\end{minipage} \\
\midrule\noalign{}
\endhead
\bottomrule\noalign{}
\endlastfoot
LingBot-VA, randomized, 20 tasks (999) & −13.1 {[}−15.8, −10.5{]} (93.6 → 80.5\%) & \textbf{+10.6 {[}+7.9, +13.3{]}†} \\
LingBot-VA, randomized, 28 further tasks (1,400) & −12.0 (89.7 → 77.7\%) & \textbf{+9.1 {[}+6.9, +11.2{]}} \\
LingBot-VA, randomized, 20 tasks, ten action steps (499) & −7.4 {[}−11.1, −3.8{]}† (92.2 → 84.8\%; registered 5-point test undetermined, below 0 descriptive) & \textbf{+7.0 {[}+3.5, +10.6{]}} \\
LingBot-VA, clean, 20 tasks & −3.6 {[}−5.6, −1.7{]} (94.7 → 91.1\%, 1,000 pairs); −1.0‡ (93.4 → 92.4\%, 500 pairs) & +0.6 {[}−1.3, +2.5{]} (1,000 pairs) \\
LingBot-VA, clean, 18 further tasks (900) & −2.1 (98.3 → 96.2\%) & +0.2 {[}−1.3, +1.7{]} \\
Flash-WAM student of LingBot-VA, randomized (999) & student −7.9 {[}−10.4, −5.5{]} (93.6 → 85.7\%) & \textbf{+5.9 {[}+3.6, +8.3{]}} \\
Motus, randomized, hand-off constructed by us (999) & −5.8 {[}−8.1, −3.5{]} (89.7 → 83.9\%) & \textbf{+4.0 {[}+1.8, +6.2{]}} \\
OpenWAM-α (IDM), randomized, 5 hard tasks (50) & +4.0 {[}−4.8, +13.6{]}‡ (86 → 90\%) & −8.0 {[}−21.0, +4.7{]}‡ \\
LD4WAM, OpenWAM-α's code with separately trained weights, randomized, the same 5 hard tasks (100) & +1.0 {[}−6.5, +8.6{]}‡ (90 → 91\%) & −3.0 {[}−10.1, +3.8{]}‡ \\
EasyWAM-MoT-IDM (Cosmos), LIBERO-Plus, 600 tasks over 7 perturbation types (600) & +1.8 {[}−0.5, +4.2{]}‡ (76.7 → 78.5\%) & +0.0 {[}−2.1, +2.1{]}‡ \\
\end{longtable}

\subsection{Motus}\label{app:N}

\apphead{app:N.1}{Model and sampler.} Motus (released RoboTwin 2.0 checkpoint, code commit 88f6fe3) reads the current frame at every call and predicts the next 16 joint-angle steps and future frames; it has no guidance to switch. One network denoises video and action jointly with flow matching, x\_\allowbreak{}t = (1 − t) \(x_0\) + t ε, returning a velocity v ≈ ε − \(x_0\); the sampler takes Euler steps, ten when deployed. Each call also decodes the predicted frames (0.29 s), which the action does not read. Identical inputs reproduce bit-identically (40 repeated and 150 replayed episodes).

\emph{How the joint sampler hands the action the video.} At every joint step the action attends to the partly denoised video with its true noise level. In training, the future video's noise level is drawn from the shifted schedule (about 0.005 to 1, about 75\% of draws at or above 0.625) independently of the action's level, the current frame is not noised, and the label is truthful. In the first call of every few-step variant, video and action inputs are noise with label 1 (ε for the video), so all variants obtain the same one-step estimate \(\hat x\) = ε − v and differ only in the video the second call reads (Table G2). For the returned action, Motus's own two-step sampler is re-noise-and-label at level 0.5 with the original noise, at the same cost.

\textbf{Table G2.} What the second network call of each two-call variant reads as video.

\begin{longtable}[]{@{}
  >{\raggedright\arraybackslash}p{(\linewidth - 6\tabcolsep) * \real{0.2500}}
  >{\raggedright\arraybackslash}p{(\linewidth - 6\tabcolsep) * \real{0.2500}}
  >{\raggedright\arraybackslash}p{(\linewidth - 6\tabcolsep) * \real{0.2500}}
  >{\raggedright\arraybackslash}p{(\linewidth - 6\tabcolsep) * \real{0.2500}}@{}}
\toprule\noalign{}
\begin{minipage}[b]{\linewidth}\raggedright
Variant
\end{minipage} & \begin{minipage}[b]{\linewidth}\raggedright
Video read at the second call
\end{minipage} & \begin{minipage}[b]{\linewidth}\raggedright
Label
\end{minipage} & \begin{minipage}[b]{\linewidth}\raggedright
Whose construction
\end{minipage} \\
\midrule\noalign{}
\endhead
\bottomrule\noalign{}
\endlastfoot
Two joint steps & ε − 0.5 v = 0.5 \(\hat x\) + 0.5 ε (original noise) & 0.5 & Motus's own sampler \\
One video step read as nearly clean & \(\hat x\) (video not updated again) & about 0.005, the lowest level seen in training & ours, constructed to reproduce the released LingBot-VA hand-off \\
Re-noise-and-label & 0.375 \(\hat x\) + 0.625 ε′ (fresh noise), current frame the clean observation & 0.625 & ours (the LingBot-VA recipe applied as is) \\
\end{longtable}

The nearly-clean variant reproduces the hand-off of LingBot-VA's released code only partially: Motus's action reads the pure-noise video (labelled 1) at its first step and the one-step estimate only at its second, whereas LingBot-VA's two action steps both read the cached video.

\apphead{app:N.2}{The step registration (the sampler's own few-step costs).} All settings ran on the paper's frozen lists (20 tasks × 50 lines; randomized 999 lines after the same scene-setup error as for LingBot-VA) with the same initial noise per call, so episodes pair line by line.

\textbf{Table G3.} Motus, step registration: success (successes / valid episodes) and paired differences against deployed, with the registered readings.

\begin{longtable}[]{@{}
  >{\raggedright\arraybackslash}p{(\linewidth - 8\tabcolsep) * \real{0.2000}}
  >{\raggedright\arraybackslash}p{(\linewidth - 8\tabcolsep) * \real{0.2000}}
  >{\raggedright\arraybackslash}p{(\linewidth - 8\tabcolsep) * \real{0.2000}}
  >{\raggedright\arraybackslash}p{(\linewidth - 8\tabcolsep) * \real{0.2000}}
  >{\raggedright\arraybackslash}p{(\linewidth - 8\tabcolsep) * \real{0.2000}}@{}}
\toprule\noalign{}
\begin{minipage}[b]{\linewidth}\raggedright
Setting (network calls per chunk)
\end{minipage} & \begin{minipage}[b]{\linewidth}\raggedright
Clean, 1,000 lines
\end{minipage} & \begin{minipage}[b]{\linewidth}\raggedright
Randomized, 999 lines
\end{minipage} & \begin{minipage}[b]{\linewidth}\raggedright
− deployed, clean
\end{minipage} & \begin{minipage}[b]{\linewidth}\raggedright
− deployed, randomized
\end{minipage} \\
\midrule\noalign{}
\endhead
\bottomrule\noalign{}
\endlastfoot
Ten joint steps, deployed (10) & 88.5\% (885) & 89.7\% (896) & --- & --- \\
Two joint steps (2) & 85.1\% (851) & 87.6\% (875) & −3.4 {[}−5.6, −1.2{]}: deployed better, 5-point margin undetermined & −2.1 {[}−4.1, −0.1{]}: lower by less than 5 points, deployed better \\
One video step, two action steps, estimate read as nearly clean (2) & 83.6\% (836) & 83.9\% (838) & −4.9 {[}−7.2, −2.6{]}: deployed better, margin undetermined & −5.8 {[}−8.1, −3.5{]}: deployed better, margin undetermined \\
\end{longtable}

Unlike LingBot-VA, Motus shows no randomized amplification. The randomized minus clean difference of the one-video-step loss against deployed is −0.9 {[}−4.1, +2.3{]} (not established); LingBot-VA's corresponding number, with the same first-frame rule, is −9.5, and Motus differs from it by +8.6 {[}+4.0, +13.2{]} (by the reading fixed in advance, the amplification depends on the model). Reducing only the video, from two joint steps to one video step, changes success by −3.7 in randomized and −1.5 in clean scenes (randomized minus clean −2.2 {[}−5.4, +1.0{]}, not established). Descriptively, on the first 25 lines of the clean lists (500 lines; success rates in Appendix~\ref{app:I}, Table C1), rerunning deployed with another batch of initial noise flips 52 of 500 episodes (10.4\%); the video kept as pure noise and labelled as pure noise, with two action steps, beats the one-step video read as nearly clean by +4.6 {[}+1.2, +8.1{]} (uncorrected) and is not distinguishable from two joint steps (+1.6 {[}−1.5, +4.7{]}); one joint step is −5.8 {[}−9.4, −2.2{]} from deployed and 4.0 points below two joint steps. In randomized scenes, two joint steps minus one video step is +3.7 {[}+1.5, +6.0{]}: Motus's own sampler recovers that much of the one-step loss.

\apphead{app:N.3}{The registered re-noise-and-label run (randomized).} Only the re-noise-and-label arm (1,000 episodes; recipe in Table G2) and a replication check were new; the other three arms were reused from the step registration, with the same initial noise at every call.

On 999 common lines, success is 87.9\% (878) with re-noise-and-label (reused arms: Table G3). By the rules fixed in advance, re-noise-and-label is equivalent to two joint steps within 3 points (+0.3 {[}−1.5, +2.2{]}), clearly better than the one-video-step variant (+4.0 {[}+1.8, +6.2{]}), and within 5 points of deployed (−1.8 {[}−3.8, +0.2{]}), with deployed slightly better (Holm p 0.036, 0.0376, 0.0443).

\emph{Reading.} The two differences between re-noise-and-label and two joint steps (level 0.625 against 0.5, fresh against original noise) are not separated and may cancel. Because re-noise-and-label costs exactly what two joint steps cost, it saves no computation and is not recommended over the model's own sampler; it is a mechanism test only.

\subsection{OpenWAM-α and LD4WAM screenings}\label{app:R}

\apphead{app:R.1}{OpenWAM-α} (screening; descriptive). In the IDM variant of OpenWAM-α, as in LingBot-VA, the released code hands the denoised video to the action at timestep 0, labelled clean, while training noises the conditioning video with probability 0.5 and labels it with its timestep, so re-noise-and-label is inside its training range. We ran the public repository (commit 1dcaeea, checkpoint \texttt{OpenWAM/robotwin\_\allowbreak{}dual\_\allowbreak{}system\_\allowbreak{}idm}), changing only the video schedule. Three arms, each with 10 action steps, ran in one batch, paired by task and seed: the released default (10 video steps), one video step labelled clean, and one video step with re-noise-and-label at σ = 0.8336, the median of the timesteps at which training noises the conditioning video, set before running. Episodes: randomized scenes, the five hardest tasks (Appendix~\ref{app:K.4}), the first 10 lines of our frozen lists, 50 per arm; no first-frame check. Success is 86\% default, 90\% one step and 82\% re-noise-and-label. One step minus default is +4.0 {[}−4.8, +13.6{]}, and on no task is one step below the default: by the rule fixed beforehand, which asked for an interval entirely below −5 points, one step does not clearly lose. Re-noise-and-label minus one step is −8.0 {[}−21.0, +4.7{]} and minus default −4.0 {[}−17.9, +9.9{]}: no gain is measurable.

\apphead{app:R.6}{LD4WAM} (screening; descriptive). LD4WAM \citep{ld4wam2026} is a sibling of OpenWAM-α: the same hand-off in the same code, with an added latent-action branch and separately trained weights (checkpoint \texttt{Jaber628/LD4WAM\_\allowbreak{}robotwin}). The same three arms ran without guidance in one batch, each with 10 action steps and σ = 0.8336 by the same median rule; in every arm the initial noise of each call is seeded from a hash of arm, task, seed, line and call instead of the released fixed seed. Episodes: the same five tasks, lines 0--19 of the same frozen lists, 100 per arm, all valid. Success is 90.0\% released, 91.0\% one step and 88.0\% re-noise-and-label. One step minus released is +1.0 {[}−6.5, +8.6{]}: the rule fixed before running (a full registration only for a difference of −5 points or lower with the 90\% interval below 0) stops the screening. Re-noise-and-label minus one step is −3.0 {[}−10.1, +3.8{]} and minus released −2.0 {[}−8.8, +4.6{]}. On the same 100 lines LingBot-VA, with one unguided video step labelled clean and ten action steps, succeeds on 63 against 83 for its deployed setting, −20.0 {[}−31.3, −8.0{]} (descriptive; the ten-action-step arm of Appendix~\ref{app:S.6} against the first randomized run, across batches).

\subsection{EasyWAM screening on LIBERO-Plus, LingBot-VA with ten action steps, and checks of what sets LingBot-VA apart}\label{app:S}

\apphead{app:S.1}{EasyWAM} (screening; descriptive). EasyWAM-MoT-IDM (code commit 94dbc31, checkpoint OpenMOSS-Team/EasyWAM-MoT-IDM-Cosmos25) is a further released model whose own inference code hands the video to the action labelled clean, with timestep 0; at one video step its schedule takes one large step from 0.995 to 0.0099 and a small one to 0. Three arms, each with 11 action steps, ran on the same 600 tasks of LIBERO-Plus \citep{liberoplus2025}, the perturbed version of LIBERO (one episode per task, stratified over the seven perturbation types among all 10,030 tasks of the four suites; all valid; A100 GPUs): the released setting (10 video steps), one video step labelled clean, and one video step with re-noise-and-label at s = 5/6. Success is 76.7\% released, 78.5\% one step and 78.5\% re-noise-and-label. One step minus released is +1.8 {[}−0.5, +4.2{]}: the rule fixed in advance asked for a 95\% Newcombe interval entirely below −5 points, so the screening stops. Re-noise-and-label minus one step is +0.0 {[}−2.1, +2.1{]}. With OpenWAM-α and LD4WAM (Appendix~\ref{app:R}), three of the four released models with this hand-off do not lose at one step on the tested episodes: a mislabelled hand-off is not sufficient for a one-step loss.

\apphead{app:S.6}{LingBot-VA with ten action steps} (registered; one batch except the deployed arm). LingBot-VA's one-step setting has two action steps, OpenWAM-α's ten and EasyWAM's eleven, so LingBot-VA's loss might need both the mislabelled video and very few action steps. Three arms with one unguided video step ran on randomized scenes, the 20 tasks, lines 0--24 of each frozen list: two action steps, ten action steps, and ten action steps with re-noise-and-label (σ = 0.625); the deployed episodes, paired line by line, come from the first randomized run. On the 499 valid lines of 500, success is 82.0\% with two action steps, 84.8\% with ten, 91.8\% with ten and re-noise-and-label, and 92.2\% deployed. Registered: ten minus two action steps, +2.8 {[}−0.6, +6.3{]}, not shown to be better; ten action steps with minus without re-noise-and-label, +7.0 {[}+3.5, +10.6{]}, holds; ten action steps minus deployed (across batches), −7.4 {[}−11.1, −3.8{]}, undetermined whether worse by 5 points or more. Descriptive: that last interval lies entirely below 0, so the few action steps do not account for the whole one-step loss; with re-noise-and-label, ten minus two action steps (across batches) is −1.0 {[}−3.9, +1.8{]}.

\apphead{app:S.7}{Four further checks of what sets LingBot-VA apart.} None of them found the cause. In training, all four models noise the conditioning video with probability 0.5, give its level to the network and pair label 0 only with clean video, so the account that LingBot-VA alone learned that label 0 means a fully clean video is not supported (released code; descriptive); its noise levels and its chunk-by-chunk architecture with a cache of the episode differ from the other three, but neither is linked to the one-step loss by evidence. An offline probe of the hand-off in LingBot-VA, LD4WAM and OpenWAM-α supported none of five accounts fixed in advance (registered); a registered test of how strongly the action pathway bends did not meet its precondition; and that the one-step video smears the actions in time is not supported by the criteria fixed in advance.

\section{Distillation and Retrained Models}

\subsection{Distillation re-tests, the re-test rule, and light models}\label{app:O}

\apphead{app:O.1}{The re-test rule.} Which trained few-step models to re-test was fixed before any re-test by two conditions, regardless of who might win: code and weights are public, and the step count is close to ours. Each re-test uses the model's strongest released way of running it, on the same seeds and instructions, paired episode by episode, and is reported whatever its direction.

\apphead{app:O.2}{The Flash-WAM student and its two ways of running.} The student is the publicly released Flash-WAM RoboTwin student of LingBot-VA (Hugging Face \texttt{NU-World-Model-Embodied-AI/FlashWAM-RoboTwin}, pinned revision 0c05b2fe); only its transformer differs from LingBot-VA's release. Guidance was distilled into the student, so it runs without guidance, with one video step and two action steps; its inference cost equals the one-step setting's. The release says to use the upstream LingBot-VA server and client, whose one video step is a plain Euler update, frame = noise − network output (the released recipe); this writes approximately 2.236 × the student's clean estimate − 0.447 × the initial noise into the cache with the clean label. As the paper describes it, the network output first passes through a consistency function (σ\_\allowbreak{}d = 0.5); run that way the student scores 64.5\% in clean scenes against 91.8\% with the released recipe (Table H1). The student's reported numbers (90.5 clean / 84.5 randomized, re-averaged over our 20 tasks) match the released recipe, so the released recipe is its strongest released way of running and the only one used for the main comparison.

\textbf{Table H1.} LingBot-VA base, clean scenes, 20 tasks, the earlier paired re-test: training-free settings against the Flash-WAM student. ``Seconds'' is server inference time per second of executed robot motion (one A100-SXM-64GB, uncompiled, one batch per setting).

\begin{longtable}[]{@{}
  >{\raggedright\arraybackslash}p{(\linewidth - 10\tabcolsep) * \real{0.2100}}
  >{\raggedright\arraybackslash}p{(\linewidth - 10\tabcolsep) * \real{0.1300}}
  >{\raggedright\arraybackslash}p{(\linewidth - 10\tabcolsep) * \real{0.0900}}
  >{\raggedright\arraybackslash}p{(\linewidth - 10\tabcolsep) * \real{0.2000}}
  >{\raggedright\arraybackslash}p{(\linewidth - 10\tabcolsep) * \real{0.1500}}
  >{\raggedright\arraybackslash}p{(\linewidth - 10\tabcolsep) * \real{0.2200}}@{}}
\toprule\noalign{}
\begin{minipage}[b]{\linewidth}\raggedright
Setting
\end{minipage} & \begin{minipage}[b]{\linewidth}\raggedright
Success
\end{minipage} & \begin{minipage}[b]{\linewidth}\raggedright
Seconds
\end{minipage} & \begin{minipage}[b]{\linewidth}\raggedright
Comparison
\end{minipage} & \begin{minipage}[b]{\linewidth}\raggedright
Difference {[}95\%{]}
\end{minipage} & \begin{minipage}[b]{\linewidth}\raggedright
Status
\end{minipage} \\
\midrule\noalign{}
\endhead
\bottomrule\noalign{}
\endlastfoot
Deployed (25 guided video steps, 50 action steps) & 94.7\% (947/1,000) & 2.24 & --- & --- & --- \\
One-step setting & 91.1\% (911/1,000) & 0.236 & one step − student as the paper describes & +26.6 {[}+23.6, +29.6{]} & registered; ``not worse by 5 points'' \\
Student, as the paper describes & 64.5\% (645/1,000) & 0.223 & --- & --- & registered arm; not its strongest way of running \\
Student, released recipe & 91.8\% (459/500) & 0.226 & one step − student (released) & −1.4 {[}−4.5, +1.6{]} & exploratory, not registered; first 25 lines \\
& & & deployed − student (released) & +2.6 {[}−0.2, +5.5{]} & exploratory \\
\end{longtable}

\apphead{app:O.3}{The randomized registration of the student.} Two new arms ran in one batch: the released student (released recipe) and the released student with re-noise-and-label (the same two switches as for LingBot-VA, the frame now coming from the student); deployed, one step, two video steps and re-noise-and-label are reused on the same 999 lines.

\textbf{Table H2.} LingBot-VA base, randomized scenes, 20 tasks, 999 lines valid in all six arms.

\begin{longtable}[]{@{}
  >{\raggedright\arraybackslash}p{(\linewidth - 6\tabcolsep) * \real{0.2500}}
  >{\raggedright\arraybackslash}p{(\linewidth - 6\tabcolsep) * \real{0.2500}}
  >{\raggedright\arraybackslash}p{(\linewidth - 6\tabcolsep) * \real{0.2500}}
  >{\raggedright\arraybackslash}p{(\linewidth - 6\tabcolsep) * \real{0.2500}}@{}}
\toprule\noalign{}
\begin{minipage}[b]{\linewidth}\raggedright
Comparison
\end{minipage} & \begin{minipage}[b]{\linewidth}\raggedright
Rates
\end{minipage} & \begin{minipage}[b]{\linewidth}\raggedright
Difference {[}95\% Newcombe{]}
\end{minipage} & \begin{minipage}[b]{\linewidth}\raggedright
Reading
\end{minipage} \\
\midrule\noalign{}
\endhead
\bottomrule\noalign{}
\endlastfoot
Student − re-noise-and-label & 85.7\% vs 91.1\% & \textbf{−5.4 {[}−7.8, −3.1{]}} & registered: re-noise-and-label clearly better than the student \\
Student − deployed & 85.7\% vs 93.6\% & \textbf{−7.9 {[}−10.4, −5.5{]}} & registered: the student is lower than deployed by more than 5 points \\
Student with re-noise-and-label − student & 91.6\% vs 85.7\% & \textbf{+5.9 {[}+3.6, +8.3{]}} & registered: re-noise-and-label clearly helps the student \\
Student − one step & 85.7\% vs 80.5\% & +5.2 {[}+2.5, +7.9{]} & descriptive \\
Student with re-noise-and-label − deployed & 91.6\% vs 93.6\% & −2.0 {[}−4.0, −0.0{]} & descriptive \\
Student with re-noise-and-label − one step & 91.6\% vs 80.5\% & +11.1 {[}+8.5, +13.8{]} & descriptive \\
Student with re-noise-and-label − two video steps & 91.6\% vs 92.2\% & −0.6 {[}−2.6, +1.4{]} & descriptive \\
\end{longtable}

The student with re-noise-and-label contains our correction and is not counted as the student's own strongest way of running; the main comparison is the student alone, which descriptively is −6.5 {[}−8.9, −4.2{]} from two video steps, while the student with re-noise-and-label is +0.5 {[}−1.5, +2.5{]} from re-noise-and-label alone.

\apphead{app:O.4}{Fast-WAM-based students.} The training-free setting is Fast-WAM's two action steps (93.0\% in clean scenes). In the earlier paired clean re-test (1,000 pairs each, registered): two action steps minus the RealtimeWAM student (one action step, 94.4\%) is −1.4 {[}−3.0, +0.1{]}, and minus OSWAM (91.9\%) +1.1 {[}−0.9, +3.1{]}; both ``not worse by 5 points''. OSWAM was run with its released configuration's defaults (two action steps, re-planning every 24 steps); it is a whole model retrained with ``imagination'' tokens from the same video base, not a step reduction of Fast-WAM weights. Speed per second of robot motion (uncompiled): two steps 0.131 s, RealtimeWAM 0.100 s (1.32 times faster than two steps), OSWAM 0.132 s. Matching RealtimeWAM's speed without training (executing a 32-step chunk before re-planning) gives −4.90 {[}−6.95, −2.93{]} against it (registered: the student is better). The students were not run in randomized scenes.

\apphead{app:O.5}{Models not re-tested.} AnyStep-WAM (reported 95.0 / 93.5), AnyStep-FastWAM (95.3 / 93.5), DirectWAM and WAM-OPD \citep{wamopd2026} have no released weights (WAM-OPD's code is public), and 1Step-WAM (92.7 / 92.7) has neither code nor weights. DIDO (reported 93.0 / 94.3 on our 20 tasks) takes ten action steps, not close to ours, and no public weights are recorded for it.

\apphead{app:O.6}{Separately trained light models.} These are not step reductions of the same base, so by the rule they are not re-test candidates. In their existing re-tests (descriptive), each was paired with Fast-WAM's two action steps on the first 25 lines of the 20 clean lists (500 pairs). Efficient-WAM executes one action step per three demonstration frames, so its speed is converted at 0.18 s of robot motion per step instead of 0.06 s; a conversion-free check (ratio of whole-episode inference time on lines both succeed; sum / median) is reported beside it. The light models share Fast-WAM's training data at about a third (Light-WAM, 2B) and a sixth (Efficient-WAM, about 1B) of its 6B parameters, so their rows compare released models, not methods.

\textbf{Table H3.} Separately trained light models against Fast-WAM's two training-free action steps (92.8\% on these 500 clean pairs). Speed is inference seconds per second of robot motion; ``times faster'' is relative to two action steps (0.131 s). Light-WAM and Faster-WAM train a whole model (Faster-WAM not by distillation); Efficient-WAM and Efficient-WAM-RT are distilled from Wan2.2-5B into a smaller model.

\begin{longtable}[]{@{}
  >{\raggedright\arraybackslash}p{(\linewidth - 14\tabcolsep) * \real{0.1250}}
  >{\raggedright\arraybackslash}p{(\linewidth - 14\tabcolsep) * \real{0.1250}}
  >{\raggedright\arraybackslash}p{(\linewidth - 14\tabcolsep) * \real{0.1250}}
  >{\raggedright\arraybackslash}p{(\linewidth - 14\tabcolsep) * \real{0.1250}}
  >{\raggedright\arraybackslash}p{(\linewidth - 14\tabcolsep) * \real{0.1250}}
  >{\raggedright\arraybackslash}p{(\linewidth - 14\tabcolsep) * \real{0.1250}}
  >{\raggedright\arraybackslash}p{(\linewidth - 14\tabcolsep) * \real{0.1250}}
  >{\raggedright\arraybackslash}p{(\linewidth - 14\tabcolsep) * \real{0.1250}}@{}}
\toprule\noalign{}
\begin{minipage}[b]{\linewidth}\raggedright
Model
\end{minipage} & \begin{minipage}[b]{\linewidth}\raggedright
Reported (clean / rand., our 20 tasks)
\end{minipage} & \begin{minipage}[b]{\linewidth}\raggedright
Re-tested success
\end{minipage} & \begin{minipage}[b]{\linewidth}\raggedright
Difference {[}95\%{]}
\end{minipage} & \begin{minipage}[b]{\linewidth}\raggedright
Seconds
\end{minipage} & \begin{minipage}[b]{\linewidth}\raggedright
Times faster
\end{minipage} & \begin{minipage}[b]{\linewidth}\raggedright
Conversion-free check (sum / median)
\end{minipage} & \begin{minipage}[b]{\linewidth}\raggedright
Reported training cost
\end{minipage} \\
\midrule\noalign{}
\endhead
\bottomrule\noalign{}
\endlastfoot
Light-WAM & 76.3 / 76.5 & 75.0\% & −17.8 {[}−21.8, −13.8{]} & 0.098 & 1.34 & 1.31 / 1.37 (353 lines) & 4 H100, 460,000 steps × batch 128 \\
Efficient-WAM & 86.7 / 85.7 & 87.0\% & −5.8 {[}−9.3, −2.4{]} & 0.092 & 1.42 & 1.12 / 1.37 (404 lines) & batch 128; rest not reported \\
Efficient-WAM-RT & 84.7 / 82.0 & 87.8\% & −5.0 {[}−8.4, −1.7{]} & 0.086 & 1.52 & 1.22 / 1.39 (409 lines) & as above \\
Faster-WAM (reference) & --- & 93.0\% & +0.2 {[}−2.4, +2.9{]} & 0.259 & about 0.51 (slower) & --- & 32 A800, 5 epochs, batch 1,024 \\
\end{longtable}

\subsection{Further detail: training-free settings against distilled students}\label{app:O.7}

\textbf{Table H4.} LingBot-VA base: a distilled student that is not re-tested. Inference: seconds per second of executed robot motion. The APM student was released on 17 November 2026, after the re-tests were fixed; when checked on 19 November, its authors marked the weights on Hugging Face ``uploading / incomplete''. Its reported numbers are its own averages over all 50 tasks, not re-averaged over our 20.

\begin{longtable}[]{@{}
  >{\raggedright\arraybackslash}p{(\linewidth - 12\tabcolsep) * \real{0.1429}}
  >{\raggedright\arraybackslash}p{(\linewidth - 12\tabcolsep) * \real{0.1429}}
  >{\raggedright\arraybackslash}p{(\linewidth - 12\tabcolsep) * \real{0.1429}}
  >{\raggedright\arraybackslash}p{(\linewidth - 12\tabcolsep) * \real{0.1429}}
  >{\raggedright\arraybackslash}p{(\linewidth - 12\tabcolsep) * \real{0.1429}}
  >{\raggedright\arraybackslash}p{(\linewidth - 12\tabcolsep) * \real{0.1429}}
  >{\raggedright\arraybackslash}p{(\linewidth - 12\tabcolsep) * \real{0.1429}}@{}}
\toprule\noalign{}
\begin{minipage}[b]{\linewidth}\raggedright
Trained model
\end{minipage} & \begin{minipage}[b]{\linewidth}\raggedright
Steps
\end{minipage} & \begin{minipage}[b]{\linewidth}\raggedright
Paired re-test (ours)
\end{minipage} & \begin{minipage}[b]{\linewidth}\raggedright
Reported (clean / rand.)
\end{minipage} & \begin{minipage}[b]{\linewidth}\raggedright
Inference per robot-second (it / training-free)
\end{minipage} & \begin{minipage}[b]{\linewidth}\raggedright
Reported training cost
\end{minipage} & \begin{minipage}[b]{\linewidth}\raggedright
Status
\end{minipage} \\
\midrule\noalign{}
\endhead
\bottomrule\noalign{}
\endlastfoot
APM student \citep{apm2026} & 1 / 2 / 4 steps, video and action on one shared clock & not re-tested (see caption) & 84.3 / 77.5; 90.4 / 87.1; 92.5 / 90.3 (50 tasks) & --- & not checked & reported only \\
\end{longtable}

\subsection{Published numbers: per-task re-averaging and reported training costs}\label{app:L}

Reported numbers differ from ours in seeds, hardware, code versions, task sets and episode counts; we use them only as context.

\textbf{Table H5.} Published step-reduction numbers for WAMs and our closest paired measurement (RoboTwin unless noted; chosen post hoc). Our LingBot-VA rates on 500 pairs (the first 25 lines of each task's list, first re-test batch) compare with 94.4\% deployed on the same pairs (rerun: 93.4\%); reported rates come from other task sets unless noted. ``Replicated'': same model and setting; otherwise our setting is a candidate explanation, not a verified one.

\begin{longtable}[]{@{}
  >{\raggedright\arraybackslash}p{(\linewidth - 10\tabcolsep) * \real{0.1667}}
  >{\raggedright\arraybackslash}p{(\linewidth - 10\tabcolsep) * \real{0.1667}}
  >{\raggedright\arraybackslash}p{(\linewidth - 10\tabcolsep) * \real{0.1667}}
  >{\raggedright\arraybackslash}p{(\linewidth - 10\tabcolsep) * \real{0.1667}}
  >{\raggedright\arraybackslash}p{(\linewidth - 10\tabcolsep) * \real{0.1667}}
  >{\raggedright\arraybackslash}p{(\linewidth - 10\tabcolsep) * \real{0.1667}}@{}}
\toprule\noalign{}
\begin{minipage}[b]{\linewidth}\raggedright
Report
\end{minipage} & \begin{minipage}[b]{\linewidth}\raggedright
Model and setting as reported
\end{minipage} & \begin{minipage}[b]{\linewidth}\raggedright
Reported
\end{minipage} & \begin{minipage}[b]{\linewidth}\raggedright
Guidance stated
\end{minipage} & \begin{minipage}[b]{\linewidth}\raggedright
Our closest paired number
\end{minipage} & \begin{minipage}[b]{\linewidth}\raggedright
Reading
\end{minipage} \\
\midrule\noalign{}
\endhead
\bottomrule\noalign{}
\endlastfoot
WAM-Cache \citep{wamcache2026} & Fast-WAM, action 10 → 2, both runs its own & −1.4 & no (default 1.0) & −1.3 {[}−3.1, +0.4{]} & replicated \\
AnyStep \citep{anystep2026} & Fast-WAM, action 10 → 2 & −7.7 & no & −1.3 {[}−3.1, +0.4{]} & ten-step number copied from the Fast-WAM paper; its own 8 → 2 (−5.8) not explained \\
AnyStep & LingBot-VA, K = 2 & 85.32 & no & guided video 2 + action 2: 92.4\% (rerun 92.0\%), −2.0 {[}−4.8, +0.7{]} & not reproduced (other task set, weights not released) \\
AnyStep & LingBot-VA, K = 1 & 73.77 & no & guided video 1 + action 1: 52.8\% & not reproduced (as above) \\
CoRe-WAM \citep{corewam2026} & LingBot-VA, one-step baseline & 54.50 & no (default 5) & guided video 1 + action 1: 52.8\% & similar level (different task set) \\
DirectWAM \citep{directwam2026} & LingBot-VA, video 1 + action 2 & 90.7 → 67.9 (−22.8) & no (default 5) & guided: −23.5 {[}−29.6, −17.6{]} (ten-task protocol, 238 pairs; Appendix~\ref{app:I}); unguided: −4.0 {[}−7.0, −1.1{]} (500 pairs); no video step: −11.0 {[}−14.7, −7.4{]} & closest to guided one step (unverified: weights not released, guidance not stated) \\
APM \citep{apm2026} & LingBot-VA without training, video and action 2 + 2 (4 + 4: 90.4 / 90.0; sampler not stated) & 88.3 / 86.0 (clean / rand., 50 tasks; teacher 92.93 / 91.55 as reported by LingBot-VA's authors) & yes: ``official'' parameters (video 5, action 1 in the released configuration; the number is printed only for its open-loop video test) & guided video 2 + action 2: 92.4\% (rerun 92.0\%), −2.0 {[}−4.8, +0.7{]}; unguided: −1.4 {[}−3.4, +0.6{]} (randomized, 999 pairs) & larger loss than ours (other task set, guidance on, not paired) \\
APM & LingBot-VA without training, video and action 1 + 1 & 57.0 / 50.7 & as above & guided video 1 + action 1: 52.8\% & similar level (different task set) \\
AnyStep, RealtimeWAM, 1Step-WAM, WAM-Cache, OSWAM \citep{anystep2026, realtimewam2026, onestepwam2026, wamcache2026, oswam2026} & Fast-WAM, action 1 step & 56.6--77.2 (≈91.8 at ten) & no (default 1.0) & −25.0 {[}−29.4, −20.6{]} (68.4\%) & level replicated (different task sets); not a guidance effect \\
DreamZero \citep{dreamzero2026} & own WAM, real robot, video and action jointly 4 → 1 & 83\% → 52\% task progress & default on & guided video 1 + action 1: 52.8\% & same direction (other model, real robot); both failure modes present \\
Reflex \citep{reflex2026} & X-WAM, action 10 → 1 & 90.8 → 86.4 (−4.4) & no & −6.0 {[}−8.4, −3.7{]} & replicated direction \\
\end{longtable}

\textbf{Published comparisons of how far the video is denoised} (§2; as reported, not re-tested). Faster-WAM, LIBERO-Plus: 73.57, 73.24, 72.38, 70.72, 68.33 at 1, 2, 3, 5, 10 steps, its 1 step a single pass on pure noise \citep{fasterwam2026}. DIDO, LIBERO / LIBERO-Plus: direct truncation to one step against the four-step model, 97.7 / 71.4 against 98.4 / 72.6; what the action reads at truncation, and its label, not stated \citep{dido2026}. SANTS, RoboTwin 2.0: adaptive 94.4, full denoising 89.8, fixed five steps 87.2 \citep{sants2026}. X-WAM, RoboCasa: 25 synchronous joint steps against asynchronous decoding, 66.3 against 67.2 \citep{xwam2026}. Each changes more than the number of video steps; none reports an interval.

\textbf{Re-averaging reported numbers over our 20 tasks.} Papers report RoboTwin 2.0 averages over all 50 tasks; our 20 tasks are easier than the full set (Appendix~\ref{app:A}). A reported number given for our 20 tasks is the paper's per-task table (100 episodes per task; DIDO 50) averaged over them; papers without a per-task table are cited by their 50-task averages, which are not comparable with ours.

\textbf{Reported against measured on the same 20 tasks} (unpaired; descriptive). Where we ran the same model, the two mostly differ by less than 1.5 points; the largest difference is Efficient-WAM-RT's 3.1 points (Appendix~\ref{app:O}).

\textbf{Reported training costs.} RealtimeWAM reports 30,000 iterations of consistency distillation (LoRA) on 16 H100 for 8 h 3 min, about 129 GPU hours \citep{realtimewam2026}; the Flash-WAM student, 4 H100 for about 24 h (96 GPU hours) per LIBERO suite plus teacher fine-tuning of about 96 GPU hours, with no separate RoboTwin figure \citep{flashwam2026}.

\section{All Paired Differences, Further Limitations and Related Work}\label{app:U}

\subsection{All paired differences}\label{app:U.2}

Figure I1 shows all paired differences of the paper, including re-noise-and-label against deployed on the 18 clean and the 28 randomized further tasks (Table 2) and the two 5-step smoothing rows (Appendix~\ref{app:H.3}).

\begin{figure}[!htbp]\centering \includegraphics[width=0.85\textwidth]{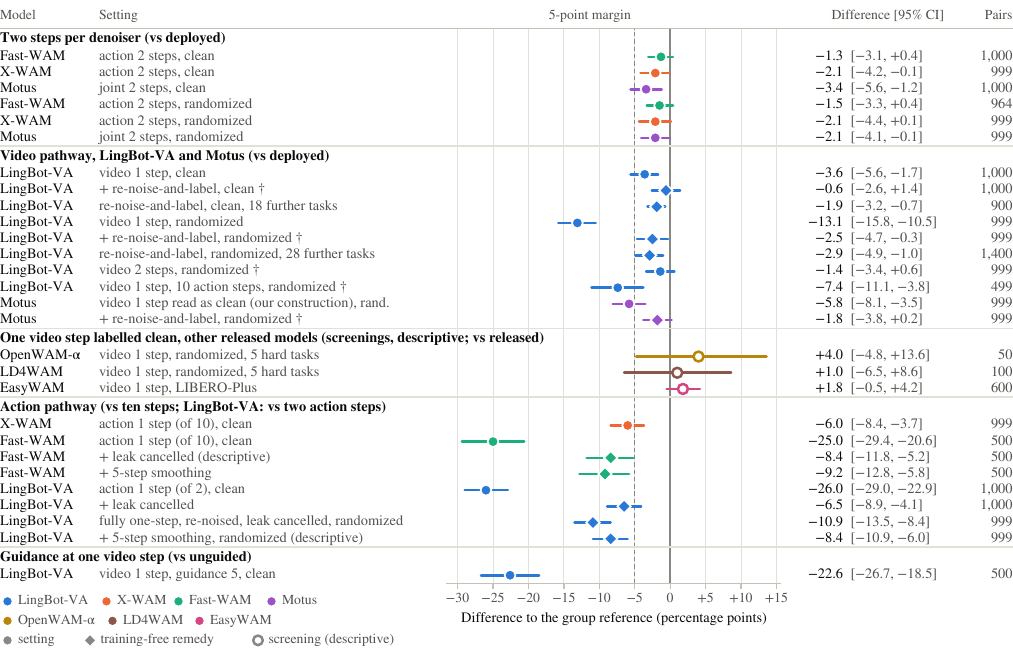}\par\vspace{4pt}\begin{minipage}{\textwidth}\small \textbf{Figure I1.} All paired success-rate differences (percentage points, 95\% intervals), each against the reference its group names; diamonds: training-free remedies; hollow circles: screenings (descriptive); †: the two arms come from different batches. The clean one-step row is against the deployed setting of its own batch (first re-test, 94.7\%), the clean re-noise-and-label row against that of the step-sweep batch (93.5\%; across batches; Table A1, Appendix~\ref{app:A.4}); Motus's one-step row is a variant we built in which the action reads a one-step video as nearly clean (Appendix~\ref{app:N}). LingBot-VA's clean action rows are against two action steps; the two fully one-step rows (randomized scenes, one batch; the first registered, the second, with smoothing, descriptive) are against one re-noised video step with two action steps (91.8\%), and both lie entirely beyond the 5-point margin.\end{minipage}\end{figure}

\subsection{Limitations not listed in the main text}\label{app:U.1}

Section 7 lists the main limitations. The following complete the list.

\emph{A partial account of the hand-off.} Proposition 1 holds for an exact velocity field; LingBot-VA's one-step video is near the mean of its four-step samples but not at it, and the uncertainty of the future is at most part of why randomized scenes amplify the loss (§5.1, Appendix~\ref{app:Q}). The randomized gain of re-noise-and-label replicates within one batch at +10.4, and the student comparison has no same-batch replication.

\begin{enumerate}
\def\labelenumi{(\arabic{enumi})}
\item
  The content controls are a screening on five selected tasks; they show that the action uses this episode's one-step prediction, not that it reads the predicted motion.
\item
  In the fully one-step LingBot-VA, with re-noise-and-label in randomized scenes, the leak coefficients, measured in clean scenes without the correction, are about a fifth too large, and refitted coefficients were not tested (Appendix~\ref{app:H}).
\item
  Distilled students we could not re-test enter only through reported numbers, unpaired, with protocol differences beyond sampling error.
\item
  Intervals that also resample tasks are 0.8--1.9 times as wide as the reported ones for the main comparisons (Appendix~\ref{app:A.1}); the main gains keep their sign, but the 28-task ``within 5 points of deployed'' reading does not hold (lower bound −5.7).
\item
  Inference times are descriptive: one timing run per setting without a measure of spread, corroborated in ordering by a second measurement on the registered runs.
\item
  Noise levels above 0.833, outside the training range, were not tested.
\end{enumerate}

\subsection{Related work on guidance, the first step and evaluation}\label{app:U.3}

Classifier-free guidance \citep{ho2022classifier} is harmful at the high-noise start of sampling, and applying it only in a limited interval avoids that \citep{kynkaanniemi2024guidance}; it biases early steps toward a weighted mean \citep{jin2026stagewise} and motivates rescaling and projection corrections \citep{lin2024common, sadat2025apg, cfgzero2025}. Low-frequency initial noise is read as signal \citep{lin2024common, everaert2024signal, wu2024freeinit}, and the first step carries much of a sample's diversity \citep{firststepbias2027} and of a video model's plan \citep{newman2026reason}. Non-reproducible RoboTwin outcomes \citep{sheng2026corrector}, physics-engine artefacts \citep{simuguard2026} and statistical practice for robot evaluation \citep{kressgazit2024robot, snyder2025step, agarwal2021precipice} motivate our protocol.

\end{document}